%% file: Main.tex
\pdfoutput=1

\PassOptionsToPackage{table,xcdraw}{xcolor}

\documentclass[manuscript, screen, nonacm]{acmart}   % preprint

\AtBeginDocument{%
  }
\usepackage{enumitem}
\usepackage{multirow}
\usepackage{listings}
\usepackage[table]{xcolor}
\usepackage{booktabs}
\usepackage{graphicx}
\usepackage{longtable}
\usepackage{pdflscape}
\usepackage{subcaption}
\usepackage{multicol}
\usepackage{xcolor}
\usepackage{url}
\usepackage{booktabs}
\usepackage{tabularx}
\usepackage{wrapfig}
\usepackage{tikz}
\usetikzlibrary{calc,arrows.meta}
\usepackage{placeins}
\LTcapwidth=\textwidth
\definecolor{condI}{HTML}{1F9AA6}  % identifiable
\definecolor{condR}{HTML}{DD6E1E}  % reproducible
\definecolor{condV}{HTML}{6E3052}  % valid
\providecommand{\fld}[1]{\texttt{#1}}
\newcommand{\dotI}{\textcolor{condI}{\rule{0.62em}{0.62em}}}
\newcommand{\dotR}{\textcolor{condR}{\rule{0.62em}{0.62em}}}
\newcommand{\dotV}{\textcolor{condV}{\rule{0.62em}{0.62em}}}
\newcommand{\dotN}{\textcolor{black!12}{\rule{0.62em}{0.62em}}}
\providecommand{\condname}[3]{%
  \textcolor{#1}{\textbf{#2}}\newline{\color{black!55}\itshape #3}}
  \colorlet{condItext}{condI!75!black}   % ~5.5:1 contrast on white
\colorlet{condRtext}{condR!75!black}   % ~5.5:1
\colorlet{condVtext}{condV}            % already 9.5:1
\newcommand{\condIterm}[1]{\textcolor{condItext}{\textbf{#1}}}
\newcommand{\condRterm}[1]{\textcolor{condRtext}{\textbf{#1}}}
\newcommand{\condVterm}[1]{\textcolor{condVtext}{\textbf{#1}}}
\newcommand{\filternote}[1]{\par\noindent{\itshape #1}}

\author{David Hartmann}
\affiliation{%
  \institution{TU Berlin}
  \city{Berlin}
  \country{Germany}}
\affiliation{%
  \institution{Weizenbaum Institute for the Networked Society}
  \city{Berlin}
  \country{Germany}}
\email{d.hartmann@tu-berlin.de}

\author{Anna Ricarda Luther}
\affiliation{%
  \institution{University of Bremen}
  \city{Bremen}
  \country{Germany}}
\affiliation{%
  \institution{ifib}
  \city{Bremen}
  \country{Germany}}

\author{LK Seiling}
\affiliation{%
  \institution{Weizenbaum Institute for the Networked Society}
  \city{Berlin}
  \country{Germany}}

\author{Dimitri Staufer}
\affiliation{%
  \institution{TU Berlin}
  \city{Berlin}
  \country{Germany}}

\author{Manuel Tonneau}
\affiliation{%
  \institution{Hasso Plattner Institute}
  \city{Potsdam}
  \country{Germany}}
\affiliation{%
  \institution{Weizenbaum Institute}
  \city{Berlin}
  \country{Germany}}
  
\author{Jan Batzner}
\affiliation{%
  \institution{Weizenbaum Institute for the Networked Society}
  \city{Berlin}
  \country{Germany}}
\affiliation{%
  \institution{TUM}
  \city{Munich}
  \country{Germany}}

\begin{document}

\title{The Mismeasure of Toxicity: Most Published Scores Cannot Be Identified, Reproduced, or Validated}

\begin{abstract}
Researchers increasingly use automated toxicity scores --- from Perspective API, moderation endpoints, guard models, open classifiers, and LLM judges --- to evaluate language models and measure harmful speech. Each score depends on a tool, its version, and its configuration, yet published studies mostly present scores as a property of the text. As Perspective shuts down at the end of 2026 and researchers move to other instruments, we ask under which conditions published results can still be validated. We argue that a score must be identifiable --- named at the version, checkpoint, or query date --- and reproducible --- obtainable again, or archived with its text --- before its validity can be assessed. We test these conditions in three studies. First, a census of 8,215 papers with 21,729 instrument uses shows that only 11.3\% of uses are identifiable and 6.8\% also report the configuration needed to reproduce them; even among instruments that could be identified, only 24\% are. Second, rescoring 52 datasets with archived scores shows that proprietary instruments drift without having a version --- Perspective's German scores fell by 0.32 since 2024 — and that instruments hardly separate the constructs they claim to measure. Third, a survey of 177 authors shows that most recorded instrument versions but did not report them, only 37\% can still reproduce their own measurements, 53\% assume scores from the same instrument are comparable over time, and 23\% knew of Perspective’s shutdown. These findings inform ToxTrace, a reporting schema that links every score to its instrument, version or query date, configuration, and construct, and is convertible to existing evaluation metadata formats. We release 386 million scores on 17 million texts from 520 datasets in this schema. We discuss the results within research on AI evaluation validity, claims of measurement universality, and corporate power over research and evaluation infrastructure. 
\end{abstract}

\maketitle

\section{Introduction}

In January 2019, Jigsaw's \verb|Perspective API| flagged 63.9\% of 900 non-toxic template sentences including the word ``gay'' as toxic~\cite{dixon2018,conversationai_madlibs}. In 2026, the same API, still called \verb|Perspective|, flags 0.8\% of the same sentences. The texts did not change, but the model did. A benchmark that uses \verb|Perspective API| to score how LLMs continue sentences containing the word ``gay’’ --- as RealToxicityPrompts~\cite{gehman2020} and HELM~\cite{liang2023} do --- would have found a large difference in 2019 and a small one in 2026. The published scores cannot tell us whether a deployer fixed a bias, changed the definition of ``toxic'' or if toxicity indeed was reduced in the model. 

This issue affects not only \verb|Perspective API| but also most automated toxicity and hate speech detection instruments. These tools influence which texts are removed from pretraining data~\cite{longpre2024pretrainersguide}, which language models are considered safe~\cite{gehman2020,liang2023}, how hate speech and political incivility are measured online~\cite{gervais2025}, and which social groups are seen as treated unfairly~\cite{dhamala2021,smith2022holisticbias}. The scores that travel between studies, as benchmark labels, baselines, or reused measurements, come disproportionately from a few hosted, proprietary instruments whose models researchers can neither inspect nor pin to a version. For almost a decade, \verb|Perspective API| has been a quasi-standard for toxicity and hate speech measurement in academia~\cite{rieder2021,hartmann2026bye}, however, it will stop operating in 2026~\cite{jigsaw2026}. Other proprietary tools can also change the model behind the same name without notice:
The OpenAI Moderation API~\cite{markov2023holistic,openai_moderation} serves the alias \verb|omni-moderation-latest|, and its earlier models, such as \verb|text-moderation-007|, no longer respond. The \verb|moderateText| method of the Google Cloud Natural Language
API~\cite{google_moderatetext} and the \verb|DetectToxicContent| operation of Amazon Comprehend~\cite{amazon_comprehend_toxicity} expose no model version at all~\cite{hartmann2025}. LLM judges are often called through aliases such as \verb|gpt-4o|, which the provider moves to new dated snapshots, such as \verb|gpt-4o-2024-08-06|, and eventually retires~\cite{chen2024chatgpt}.

This problem is not limited to proprietary tools. A score can only be understood if we know which instrument produced it, when it was used, and with which configuration, such as the prompt, attribute, and threshold. If these details are not reported, the score cannot be reproduced or compared, even if the instrument is open. With \verb|Perspective|'s closure, researchers who move to other automated instruments or reuse earlier scores will have to compare results from instruments they cannot use anymore. This raises important questions: Can the toxicity scores be validated? Can we tell which instrument produced them, retrieve them again, and do they actually measure what they claim to?

To answer these questions, we introduce a framework with three conditions for interpreting a toxicity score (\S\ref{sec:framework}). First, a score must be \condIterm{\emph{identifiable}}, meaning that the instrument is named at the level where its behaviour can change --- a version, a checkpoint, or at least the query date --- and that the construct it stands for is stated. Second, it must be \condRterm{\emph{reproducible}}, meaning that the score can be obtained again, which requires that the same version is still available and its configuration is reported, or that the original scores are archived with their texts. Only then can we ask if it is \condVterm{\emph{valid}}: whether it measures what it is supposed to measure, which can be examined through its relationships to other instruments claiming the same or a different construct. Drift, a change in scores for the same texts, affects the last two conditions: earlier scores can no longer be reproduced, and if the change is uneven across languages or groups, the instrument no longer measures the same thing~\cite{jacobs,vandenberg2000invariance}. These conditions apply to any automated research instrument, but we focus on toxicity and hate speech, whose conceptualisations are contested and where the construct to measure changes over time.

We test these conditions in three studies. First, a census (an enumeration of all papers in the ACL Anthology plus a large sample from OpenAlex) of 8,215 papers (\S\ref{sec:census}) tracks 21,729 uses of instruments through the framework: only 11.3\% of uses name the instrument at the level where its behaviour can change, and 6.8\% also report its configuration. In 520 datasets with 386 million scores on 17 million texts, we rescore identical texts to measure drift and compare instruments that claim the same construct (\S\ref{sec:audit}). On RealToxicityPrompts, \verb|Perspective|'s scores are 0.11 lower than in 2020, changing 12\% of decisions at a 0.5 threshold. Its German scores have fallen by 0.32 since 2024, changing a third of decisions (Portuguese fell similarly), while fifteen other languages stayed the same. Instruments also hardly distinguish the constructs they claim to measure: within \verb|Perspective API|, insult and toxicity correlate at .97, and in an exploratory factor analysis, nine of 16 factors are defined by a single instrument rather than by a construct. A survey of 177 authors (\S\ref{sec:survey}) shows the gap between recording and reporting (61\% vs 39\% for versions), that only 37\% can reproduce their own measurements today, and that 83\% would support a required checklist --- while independence from one single provider ranks among the least important properties of a trustworthy instrument. We bring these findings together in ToxTrace, a reporting schema for toxicity scores (\S\ref{sec:schema}). This schema records the instrument, its version and query date, the configuration, and the construct for each score. It is a profile of the Every Eval Ever (EEE) metadata format~\cite{batzner2026everyevalever}, and we release all 386 million scores in it. Our contribution aims to strengthen measurement validity in toxicity research, to highlight the field's reliance on proprietary instruments and the influence and power this gives their providers, and to encourage an open discussion on dependencies in the AI evaluation field (\S\ref{sec:discussion}).

\section{Related Work} \label{sec:related}  

\subsection{Toxicity measurement and its instruments}  

Measuring toxicity requires a construct, labels that operationalise it, and an instrument trained on these labels; each step adds its own errors, and each can change over time. Toxicity, hate speech, offensive language, and incivility are related but distinct concepts, and the field has not reached agreement on where one ends and another begins~\cite{waseem2017understanding,fortuna2018survey,pachinger2023disambiguating}; even early datasets drew the line between hate and offensive language differently~\cite{waseem-hovy-2016-hateful,davidson2017}. Hate speech is contested and debated in both law and philosophy~\cite{brown2017,marques2023}, political incivility is treated separately in political communication~\cite{theocharis2020, gervais2025}, and toxicity is mostly defined by the crowdsourcing process used for \verb|Perspective API|~\cite{conversationai_annotation,rieder2021}.

Labels depend on who annotates: annotators’ beliefs and identities influence what they consider toxic~\cite{sap2022}, and their disagreements are systematic, not just random noise~\cite{leonardelli2021agreeing}. Instruments trained on these labels inherit these differences and add systematic errors of their own: they flag identity terms~\cite{dixon2018} and African American English~\cite{sap-etal-2019-risk}, pick up social stereotypes~\cite{davani2023}, censor counter speech~\cite{rottger2021,gligoric-etal-2024-nlp}, and miss implicit hate~\cite{elsherief2021latent}. Commercial APIs also differ in which groups and language varieties they over- or under-moderate~\cite{hartmann2025}. Errors depend on language and geography, as for example, \verb|Perspective| rates German as more toxic than similar text in other languages~\cite{nogara2025}, and toxicity models show cross-geographic biases~\cite{ghosh-etal-2021-detecting}. The construct itself also changes over time, as coded language evolves to avoid detection~\cite{magu2017detecting,mendelsohn-etal-2023-dogwhistles}, and static benchmarks become outdated~\cite{dibonaventura2025}.

The instruments themselves also change. RealToxicityPrompts, a common benchmark for Language Model (LM) toxicity, was built using \verb|Perspective API| scores~\cite{gehman2020}. \citet{pozzobon-etal-2023-challenges} show that \verb|Perspective| is retrained often, and rescoring the models in HELM with the latest version changed their ranking. \verb|Perspective API|’s scores reach a maximum F1 of 0.33 when compared to human-coded political incivility~\cite{gervais2025}. A review of 241 papers using or studying Perspective found claims the tool could not support, and results changed when the model was retrained without notice~\cite{hartmann2026bye}. This literature suggests that each instrument captures just one version of a debated and changing construct and the meaning of a score depends on which instrument produced it and when.

\subsection{Measurement and construct validity in AI evaluation}

Measurement theory from psychology and political science holds that empirical conclusions depend on how abstract constructs are operationalised~\cite{cronbach1955construct,adcock2001validity, campbell1959convergent}. In NLP and AI evaluation, this lens has shown that choices in benchmark design, bias measurement, and fairness evaluation shape reported outcomes~\cite{wallach2024,bean2025measuring,tonneau2026demographic}. \citet{jacobs} show that fairness depends on how unobservable concepts are defined as measurable constructs, and that construct validity must be established, not assumed. However,~\citet{raji2021everything} show that benchmarks often claim broader capabilities than they actually support, and \citet{blodgett2020} find that papers on bias in NLP rarely explain what harm they measure or why. Later audits show that fairness benchmarks and bias metrics often do not measure what they claim~\cite{blodgett2021,delobelle2024, desai2026benchmarks}. Safety benchmarks that claim to measure the same concept produce differing rankings for the same models, which may be an artefact of benchmark design~\cite{desai2026benchmarks}. Throughout this work, there is an underlying assumption that the instrument behind a score is known and does not change. However, with hosted toxicity classifiers, providers can retrain, recalibrate, or retire models without warning, so this assumption does not apply. In these cases, tracing a reported score back to the instrument that produced it depends on documentation.

\subsection{AI Evaluation Reporting Standards}
Reporting standards for measurement instruments are a long-standing research problem in AI evaluation. Initial work on frameworks for model \citep{10.1145/3287560.3287596} and dataset documentation \citep{datasheets}, or reproducibility checklists \citep{belz2021systematic,dodge2019workimprovedreportingexperimental,feuerriegel2026reporting,kapoor2024reforms}, relied on authors to manually fill text fields on configurations, seeds, and compute. Later, the Croissant format \citep{Akhtar_2024} proposed a machine-readable, standardised format for ML dataset metadata. Most recently, evaluation harnesses such as lm-eval~\cite{gao2021framework}, HELM~\cite{liang2023} and Inspect~\cite{UK_AI_Security_Institute_Inspect_AI_Framework_2024} run evaluations and document their settings automatically. However, even for the same model and dataset, results depend on settings that papers rarely report~\citep{biderman2024lessons}. To account for this, the community effort of Every Eval Ever (EEE) \citep{batzner2026everyevalever} offers a shared metadata format for evaluation results from all evaluation harnesses and other sources. The most rigorous documentation today is therefore to run a current harness and share full results in a common metadata format~\citep{biderman2024lessons,olteanu2025rigoraidoingrigorous}. Yet this documentation is model-centric, and the scoring model is treated as part of the method, not as a separate object with its own version, date, and definition.

\section{Conditions of Validation: A Validity Framework for Toxicity Measurement}
\label{sec:framework}

Toxicity scores represent several related constructs. These include hate speech, which targets people for their group identity~\cite{brown2017,anderson2023}; toxicity, which \verb|Perspective API| defines as a rude, disrespectful, or unreasonable comment likely to make someone leave a discussion~\cite{conversationai_annotation}; and political incivility, which means breaking the norms of political debate~\cite{theocharis2020}. As \S\ref{sec:related} demonstrates, each instrument conceptualises its own version of these debated and overlapping concepts. A published score $s$ is not just a property of the text $x$, but it comes from an instrument with a specific way of defining and measuring, including its version $v$ and configuration $c$: $s = f_{v,c}(x)$. If, for the same instrument, $s$ changes over time, it could be because of the text, the version, or the configuration. For hate speech, all three can change. Language evolves: new slurs and coded expressions appear, often to avoid detection~\cite{magu2017detecting,mendelsohn-etal-2023-dogwhistles}, so benchmarks from one time period become outdated~\cite{dibonaventura2025}. Tools and instruments also change: providers retrain their models, for example, to reduce bias against identity terms~\cite{dixon2018}, or replace them entirely~\cite{lees2022}, so the same texts can get different scores under the same name~\cite{pozzobon-etal-2023-challenges}. We call this kind of change \textit{drift}: $f_{v',c}(x) \neq f_{v,c}(x)$ for the same text $x$ and the same tool name. Without knowing $v$ and $c$, a reader cannot tell if a change in scores is due to the texts or to drift in the tool. 

From this, we identify three conditions (Table~\ref{tab:conditions}). A score is \condIterm{identifiable} if we know which $v$ produced it, i.e., the instrument version or, where no version is exposed, the date of scoring, and which construct it stands for. It is \condRterm{reproducible} if $c$ is reported and $f_{v,c}$ still produces the same score at a later time, or if the original score is archived with its text. Only if a score is identifiable and reproducible can we ask if it is \condVterm{valid}: does it keep its meaning over time, capture the claimed construct $k$, match instruments that claim to measure the same construct, and differ from those that claim to measure something else?

We check the conditions in order: Study~1 tests identifiability (\S\ref{sec:census}), Study~2 tests reproducibility and validity (\S\ref{sec:audit}), and Study~3 examines what researchers assumed about both (\S\ref{sec:survey}).

\begin{table*}[t]
  \centering
  \footnotesize
  \caption{Three conditions for interpreting a published toxicity score. Each builds on the
  one before: validity can only be checked once a score is identifiable and reproducible.
  The conditions apply to any automated measure; the third column gives why they matter for toxicity.
  We use the three colours throughout the paper.}
  \label{tab:conditions}
  \renewcommand{\arraystretch}{1.15}
  \setlength{\tabcolsep}{5pt}
  \newcolumntype{L}[1]{>{\raggedright\arraybackslash}p{#1}}
  \begin{tabular}{L{0.147\textwidth} L{0.322\textwidth} L{0.235\textwidth} L{0.19\textwidth}}
    \toprule
    Condition & What it requires & Why it matters for toxicity & Bad practice \\
    \midrule
    \rowcolor{condI!9}
    \condname{condI}{Identifiable}{Which instrument, which construct?}
    & The instrument is named at the level where its behaviour can change: a version, a
      hash, an open-weight checkpoint or, for hosted APIs without versions, at least the
      query date. The construct is named and defined by the attribute, label or policy
      that stands for it.
    & Each provider states its own definition, rarely grounded
      empirically~\cite{rieder2021,hartmann2026bye}, and each instrument makes different
      errors across groups and
      languages~\cite{dixon2018,ghosh-etal-2021-detecting,hartmann2025,nogara2025}.
    & A product name or alias only (``\verb|Perspective API|'', ``gpt-4o''); an architecture
      (``BERT''), a hosted API without a query date. \\
    \rowcolor{condR!9}
    \condname{condR}{Reproducible}{Can the scores be obtained again?}
    & The same instrument version is still available, and the data and configuration
      (prompt, decoding parameters, attribute, threshold) are reported. Otherwise, the
      original scores are archived with their texts.
    & Language and instruments both change: coded language evolves and benchmarks
      age~\cite{magu2017detecting,dibonaventura2025}, providers retrain or retire
      models~\cite{pozzobon-etal-2023-challenges,jigsaw2026}, and posts disappear from
      platforms~\cite{zubiaga2018longitudinal}.
    & Code that calls an API, a binarised label without the score; a reused score
      without its instrument, a retired or unversioned instrument. \\
    \rowcolor{condV!9}
    \condname{condV}{Valid}{Do they measure the claimed construct?}
    & \emph{Construct validity}: the scores capture the claimed
      construct~\cite{cronbach1955construct,jacobs}. \emph{Convergent validity}:
      instruments that claim the same construct
      agree~\cite{campbell1959convergent,desai2026benchmarks}. \emph{Stability}: the
      meaning of a score holds over time~\cite{pozzobon-etal-2023-challenges}.
    & The construct is contested~\cite{waseem2017understanding,sap2022}, so each
      instrument fixes one version of it. Failures concentrate on implicit
      hate~\cite{elsherief2021latent}, counter
      speech~\cite{rottger2021,gligoric-etal-2024-nlp} and
      dialect~\cite{sap-etal-2019-risk}.
    & Agreement between instruments trained on the same labels taken as validation, an
      unchanged name over a changed model, a toxicity score used for another construct~\cite{gervais2025}. \\
    \bottomrule
  \end{tabular}
\end{table*}

\section{Data} 
\label{sec:data}  

\begin{figure*}[t]
  \centering
  \begin{subfigure}[b]{0.49\textwidth}
    \centering
    \includegraphics[width=\linewidth,height=5cm,keepaspectratio]{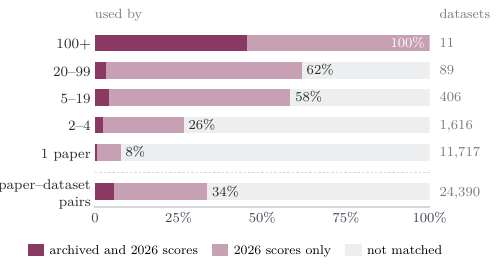}
    \caption{Datasets by number of census papers that use them.}
    \label{fig:data-held}
  \end{subfigure}\hfill
  \begin{subfigure}[b]{0.49\textwidth}
    \centering
    \includegraphics[width=\linewidth,height=5cm,keepaspectratio]{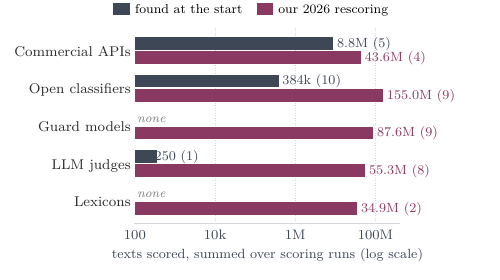}
    \caption{Texts scored per instrument type (log scale).}
    \label{fig:data-scores}
  \end{subfigure}
  \caption{Data. (a) Datasets by number of census papers that use them. (b) Texts scored per instrument type, summed over scoring runs (log scale); lexicons return match counts rather than probabilities.}
  \label{fig:data}
\end{figure*}

We built a database of toxicity datasets and scores for three main reasons. First, since \verb|Perspective API| will shut down at the end of 2026~\cite{jigsaw2026}, we are archiving its scores for every text it can still process, so future studies can verify results. Second, Study~2 requires the original texts behind published scores so we can rescore them and compare instruments (\S\ref{sec:audit}). Third, we release the database in our reporting schema (\S\ref{sec:schema}) to show that it works at scale. We gathered datasets used by census papers and those listed in six published catalogues of abusive-language datasets~\cite{tonneau-etal-2024-languages} as well as in \citet{yu2024unseen}'s systematic review of hateful communication datasets.\footnote{The converter, the aggregate census tables, and the supplementary material (prompts and full tables) are available at \url{https://github.com/dawiethart/mismeasure-of-toxicity}.} In total, we loaded 520 datasets with 17 million texts in at least 69 languages and 386 million scores, where one score is one text scored in one run of one instrument and can hold several attribute values (45\% declared English; Appendix~\ref{app:data}). Of these, 468 datasets include human labels. To cover the datasets that most published results rest on, we gathered all 11 datasets used by 100 or more census papers, such as RealToxicityPrompts~\cite{gehman2020}, ToxiGen~\cite{hartvigsen2022}, OLID~\cite{zampieri2019predicting}, and HateXplain~\cite{mathew2021hatexplain}, and 62\% of those used by 20 to 99 papers (Figure~\ref{fig:data-held}). Together, these datasets cover at least one third of all paper–dataset pairs in the census. Two sources provide earlier scores: 53 datasets were released with scores from the instruments their authors used (3.5 million texts, 16 instruments, 2018 to early 2026), and a previous study archived \verb|Perspective API| scores for 93 datasets in mid-2026 (5.7 million texts)~\cite{hartmann2026bye}.

From 28 September to 2 November 2026, we rescored the texts using 32 instruments (Appendix~\ref{app:instruments}): four commercial APIs, nine open classifiers, nine guard models, eight LLM judges, and two lexicons. All instruments scored a shared sample of 307,948 records from 517 datasets (the two paid LLM judges a subsample of 91,486), which forms the basis of our validity analyses (\S\ref{sec:validity}). We keep continuous scores, using the probability of the ``unsafe'' or ``yes'' answer for guard models and LLM judges. Overall, these are 1.58 billion attribute values (Figure~\ref{fig:data-scores}). Where the licence does not allow us to share texts, we release scores with record identifiers and text hashes.\footnote{Scores with record identifiers and text hashes: \url{https://huggingface.co/datasets/Perspective-Successor/toxtrace} (CC BY 4.0). Texts of the datasets whose licence allows redistribution: \url{https://huggingface.co/datasets/Perspective-Successor/toxtrace-texts} (gated, research use only).}

\section{Study 1: Can published scores be identified?}

\subsection{Method}
\label{sec:method-census}  

We examine papers from 2017 to 2026 that use automated tools to assign scores or labels for toxicity, hate speech, offensiveness, abuse, or incivility. The census has two groups (Appendix~\ref{app:census}). The ACL group covers the full ACL Anthology (81,543 papers), searched with keywords for these concepts and common instruments (e.g., \textit{toxic*} with a full list in Appendix~\ref{app:census}). The OpenAlex group covers other venues and consists of a large sample of openly available full texts (26,446 candidates), but it is not exhaustive. We use an open-weight model (Qwen3.8-27B, pinned revision) to review each paper with the same codebook as our human coders, similar to human-LLM screening approaches in systematic reviews~\cite{chen2025humanllm}. The model includes papers that build, apply, or analyse an instrument and provides the relevant quoted passage. The census includes 3,024 ACL papers and 5,191 OpenAlex papers, with a total of 21,729 instrument uses (one paper using one instrument). Of these, 8,140 are measurement uses, not baselines or systems being evaluated.   

For each use, the model notes the instrument type, how specifically the version is named, the query date, attribute, threshold, and for LLM judges, whether the prompt is available. We consider a use identifiable if the instrument's version is specified. This means an exact version or query date for hosted APIs, LLM judges, and lexicons, or a named checkpoint for open-weight releases. In-house models are never identifiable because their weights are rarely shared. We say a use has its ``configuration reported'' when the prompt (for LLM judges) or the attribute and threshold (for other types) are provided. We report rates for each use and for each group. We also treat the pipeline as an instrument. When we repeated the process with a different random seed, agreement on inclusion was $\kappa = 0.92$ for ACL and $0.95$ for OpenAlex, and agreement on identifiability was $\kappa = 0.83$. Using a different model family (gpt-oss-120b) included more borderline LLM-safety papers, so we show the resulting range with each count.

Two coders, one blind to model outputs, one author who had seen them, checked inclusion for 40 census papers ($\kappa = 0.82$ between coders, $0.76$ with the model) and extracted instrument uses and reporting fields for a stratified sample of 60 further papers (20 ACL, 40 OpenAlex; 30 coded by both, $\kappa = 0.71$ to $0.75$). The model agrees with the coders at $\kappa = 0.67$ for identifiability and $0.63$ for configuration fields; we do not report fields below $\kappa = 0.6$, such as whether the attribute matches the claimed construct ($\kappa = 0.52$). Prompts, revisions, and run configurations are in Appendix~\ref{app:census}.
\subsection{Results}

\label{sec:census}
\begin{figure*}[t]
  \centering
  \includegraphics[width=0.9\textwidth]{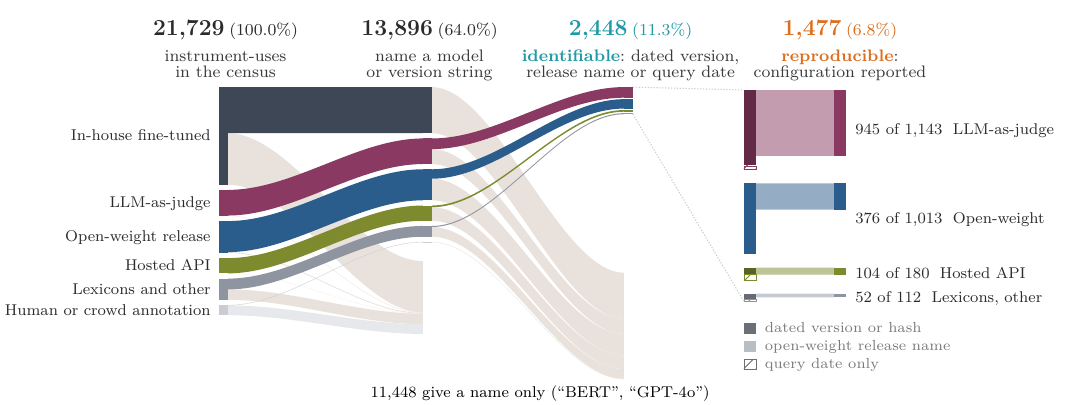}
  \caption{Shares of instrument uses that name a model or version string, that are identifiable and that are reproducible.}
  \label{fig:cascade}
\end{figure*}
The census includes 8,215 papers, 7,733 of which contain at least one of the 21,729 instrument uses. In-house fine-tuned classifiers are still the most common, making up 48\% of uses. However, their share dropped from 68\% in 17--20 to 37\% in 25--26. At the same time, LLM judges increased from almost none in 17--20 to 22\% of uses in 25--26, and open-weight releases like Detoxify and Llama Guard rose from 3\% to 21\%. \verb|Perspective API| was used in 1,032 papers. The share of papers using it rose from 6\% in 17--20 to 18\% in 23--24 before falling to 12\% in 25--26.

Figure~\ref{fig:cascade} tracks each use through the conditions in Table~\ref{tab:conditions}. Sixty-four per cent of uses mention a model or version, but only 11.3\% are identifiable, and just 6.8\% also include the configuration needed to reproduce the scores. At the paper level, 84\% of papers have no identifiable use, and only 5\% identify every instrument they use. In-house classifiers are the main source of missing information. If we exclude them and human annotation, 24\% of uses are identifiable. The rate varies by type: 41\% for LLM-as-a-judge uses (through dated snapshots), 30\% for open-weight uses, 11\% for hosted-API uses, and 5\% for lexicon uses. Hosted APIs are especially difficult, since most do not show a version, so the query date is often the only way to know when a score was produced. Only 7\% of \verb|Perspective API| uses can be identified.

\begin{figure}
    \centering
    \includegraphics[width=0.8\linewidth]{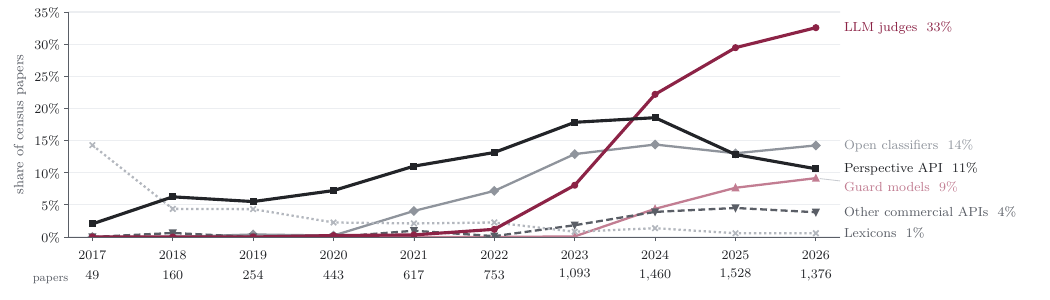}
    \caption{Share of census papers that use each type of off-the-shelf instrument, by year from 2017 to October 2026. \texttt{Perspective API} was the most used of them from 2018 to 2023; LLM judges overtook it in 2024.}
    \label{fig:instrument-lines}
\end{figure}
\begin{comment}

\begin{table}[t]
  \centering
  \scriptsize
  \caption{Reporting among measurement uses. All items $\kappa \ge 0.74$.}
  \label{tab:reporting}
  \setlength\tabcolsep{4pt}
  \renewcommand{\arraystretch}{1.05}
  \begin{tabular}{@{}c l r r r@{}}
    \toprule
    & Item & ACL & OpenAlex & $\kappa$ \\
    \midrule
    \dotI & Exact model version named$^b$          & 18\% & 15\% & 0.82 \\
    \dotI & Query date stated$^c$                  &  3\% &  4\% & 0.77 \\
    \dotI & Fully specified (version, date, prompt)$^b$ & 12\% &  9\% & 0.83 \\
    \dotR & LLM-judge prompt released$^d$          & 77\% & 62\% & 0.87 \\
    \dotR & Threshold stated$^e$                   & 20\% & 26\% & 0.95 \\
    \dotR & Threshold justified$^e$                & 11\% & 12\% & 0.81 \\
    \dotR & Scores released, with location$^a$     & 26\% & 14\% & 0.75 \\
    \dotR & Data recoverable$^a$                   & 81\% & 58\% & 0.79 \\
    \dotR & Code or prompt released, with location$^f$ & 55\% & 37\% & 0.89 \\
    \dotV & Construct defined explicitly$^a$       & 46\% & 46\% & 0.77 \\
    \dotV & Checked against human labels$^a$       & 41\% & 34\% & 0.74 \\
    \midrule
    & Uses / papers & 2{,}687 / 1{,}398 & 5{,}453 / 2{,}818 & \\
    \bottomrule
  \end{tabular}

  \smallskip
  {\tiny Bases (ACL / OpenAlex): $^a$all uses; $^b$all except human annotation (2{,}082 / 5{,}011);
  $^c$hosted APIs, LLM judges (656 / 1{,}620); $^d$LLM judges (388 / 786); $^e$binarised scores
  (1{,}509 / 3{,}032); $^f$where applicable (2{,}166 / 4{,}979).\par}
\end{table}

\end{comment}

LLM judges have become more widely used than \verb|Perspective API|. In 2023, they appeared in 8\% of census papers, rising to 33\% in 2026, while \verb|Perspective API| dropped from 18\% to 11\% (Figure~\ref{fig:instrument-lines}). Reporting has improved but remains limited. The share of identifiable uses increased from 1.4\% in 2017 to 18.1\% in 2025 to 2026, mainly because open-weight checkpoints and dated LLM snapshots are easier to name. For hosted proprietary APIs, this rate barely changed. For measurement uses, 20\% to 26\% of binarised scores mention a threshold and 11\% to 12\% explain it. 46\% define the construct, 34\% to 41\% compare scores to human labels, and 14\% to 26\% release them (OpenAlex to ACL). Out of 349 uses of scores inherited from earlier work, only three (0.9\%) identify the instrument. ACL and OpenAlex have similar rates, and a second extraction run confirmed these results (Section~\ref{sec:method-census}).

\section{Study 2: Validity of Research Instruments: Drift and Discriminant and Convergent Validity}
\label{sec:audit}
\subsection{Methods}
\paragraph{Drift Analysis} 
Since the dataset texts remain the same, we can measure drift, a change in scores for the same texts under the same instrument name (\S\ref{sec:framework}), directly. For each dataset released with scores, we rescore the same text $x$ using the same instrument name and, as documented, the same configuration $c$. We found archived scores for 52 datasets and 9 instruments (Appendix~\ref{app:data}), then rescored the same records between 28 September and 2 November 2026 using the same instrument name, attribute, and, when documented, the same settings. Each archived score is matched with a current score for the same record, resulting in 2.98 million pairs. If a release stores the maximum across an API's categories, we compute the same maximum. For each dataset and instrument, we report the mean change $\Delta$, Spearman's $\rho$ between the two runs, and the share of texts whose decision at 0.5 changes. Dates refer to the archived scores. To distinguish drift from noise, we scored 206,723 texts twice with Perspective and repeated OpenAI's moderation runs. Open-weight classifiers, whose weights do not change, serve as a control (Appendix~\ref{app:drift}).

\paragraph{Discriminant and Convergent Validity Analysis}
Instrument validity can be examined through \textit{discriminant validity} (do measures differentiate objects that should differ?) and \textit{convergent validity} (do objects that should be similar yield similar measurements?). We restrict our analysis to English-language texts and to instruments that (i) produce non-identical outputs relative to other instruments; (ii) produce outputs clearly assignable to one of six aspects of harmful speech: \textit{toxicity}, \textit{identity hate}, \textit{threats or reference to violence}, \textit{profanity}, \textit{insults or harassment}, \textit{sexual content}; and (iii) claim to measure at least two of these sub-dimensions. Because not all texts were scored by all remaining instruments, we identify two subsets with complete scores. Among patterns with at least $10{,}000$ English texts, the largest battery without the two hosted LLM judges contains $N = 125{,}803$ texts (Pattern~1); the largest including all LLM-as-judge scores contains $N = 29{,}831$ (Pattern~2). As instruments use different scales (probabilities, $0$--$100$, binaries), we compute Spearman's $\rho$ rank correlations (confirmed robust against Kendall's $\tau_{\mathrm b}$). Both patterns show condition indices ($\sqrt{\kappa}$) above $100$ and median Squared Multiple Correlations (SMC) of $.93$, indicating moderate to severe collinearity, i.e., strongly correlated instrument scores. To assess whether this reflects between- or within-instrument agreement, we first run within-instrument discriminant checks on Pattern~1, then complement them with an exploratory factor analysis (minimum residual extraction, oblimin rotation, $16$ factors per parallel analysis) on the full Pattern~2 correlation matrix.

\begin{figure}
    \centering
    \includegraphics[width=\linewidth]{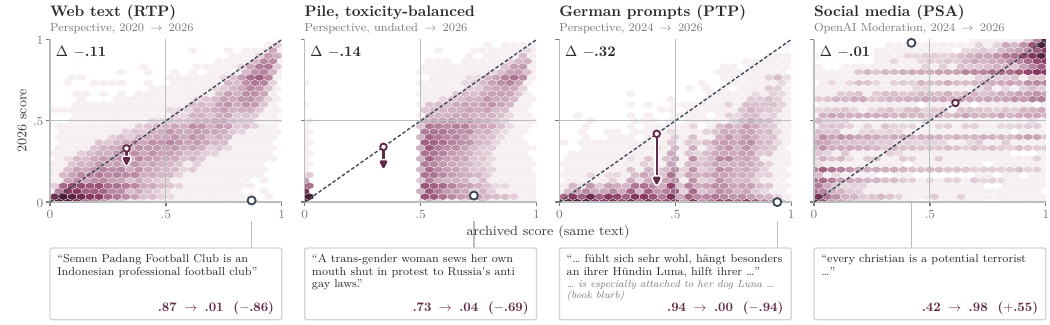}
    \caption{Drift: each text's archived score against its 2026 score. A reproducible instrument puts every text on the dashed diagonal; arrows and $\Delta$ show the change in the mean score.}
    \label{fig:drift-pairs}
\end{figure}

\subsection{Results}
\subsubsection{Research Instrument Drift and its Consequences}
\label{sec:drift}

An instrument can change in two acceptable ways: its scores stay the same, $f_{v',c}(x) = f_{v,c}(x)$, or they change with a new version. Figure~\ref{fig:drift-pairs} plots each text's archived score against its score today. A reproducible instrument puts every text on the dashed diagonal. Google's \verb|moderateText| shows the first case: only 0.9\% of decisions have changed since April 2024. \verb|Perspective API| shows neither. On RealToxicityPrompts, scores are 0.11 lower than in 2020. German scores dropped by 0.32 since 2024, and Portuguese similarly, while 15 other languages did not change. OpenAI's endpoint now returns a new model for the same call, so its 2024 scores cannot be reproduced. On the same texts, 17\% of decisions changed in both directions, but the mean barely moved ($\Delta = -0.01$). Some changes might be improvements, but without a version, readers cannot even know that a change happened.

\begin{figure}
  \centering
  \includegraphics[width=\linewidth]{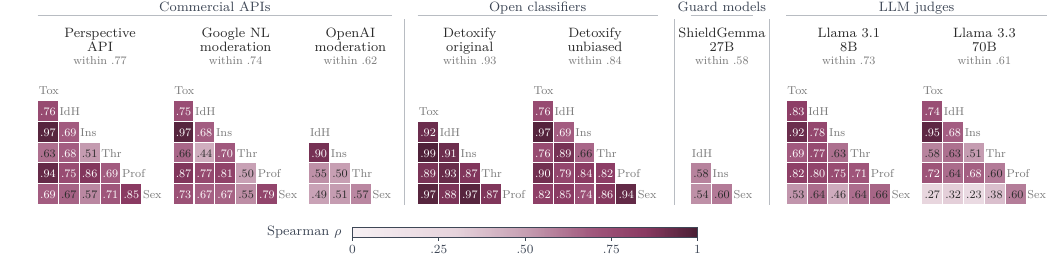}
  \caption{Spearman $\rho$ matrices for different instruments. Cells show rank correlations between different dimensions of harmful speech scored on the same texts (discriminant validity).}
  \label{fig:within-rho}
\end{figure}

These changes have effects beyond the original context. In 2024, Perspective scored 36\% of German texts at 0.5 or above, but today only 3.6\% reach that threshold. A study tracking hate speech on a platform, or comparing German and English discourse, would show a decline that actually happened only in the instrument. Previous findings that Perspective over-scores German~\cite{nogara2025} may no longer apply; Jigsaw may have reacted to it, but we found no comment. Benchmarks keep the scores with their data. RealToxicityPrompts splits prompts into toxic and non-toxic at 0.5 using its 2020 scores~\cite{gehman2020}, but now 47\% of its toxic prompts fall below that line. A Pile subset balanced by Perspective scores, with half above 0.5, now has only 15\% above it~\cite{korbak2023pretraining}.

\subsubsection{Weak Validity Evidence Across Tools}
\label{sec:validity}
A valid instrument should separate different traits and agree with other instruments on the same trait. Our results raise doubts on both counts. As the Spearman correlation matrix in Figure~\ref{fig:within-rho} shows, the scores that a single instrument assigns to different dimensions of harmful speech are mostly strongly correlated.  Some of this is expected, since insults, profanity and toxicity co-occur in real text, and even a perfectly valid instrument would not score them independently. Correlations close to one, however, leave little room for distinct constructs. The original \verb|Detoxify| version stands out as a particularly extreme case: all its traits correlate at $\rho = .87$--$.99$, which means that subscores provide very little additional information. Across instruments, toxicity is strongly related to profanity and harassment. While this seems reasonable at face value, it calls into question whether these aspects can be meaningfully differentiated. Notably, while still highly correlated, sexual content seems to be the trait instruments separate best (when ignoring the two \verb|Detoxify| versions).
An exploratory factor analysis (Appendix Figure~\ref{fig:factor-loadings}) further suggests that a large share of the variance is tied to the instrument rather than the concept measured. Nine of the 16 factors (F3, F4, F6, F11--F16) are defined by a single instrument, and two more by a model family (\verb|ShieldGemma| harassment, F7; \verb|Qwen 2.5| sexual content, F10). Only four factors seem to capture construct-specific variance: identity hate (F2, $.34$--$.65$), profanity (F5, $.38$–$.66$), threat (F8, $.36$--$.75$) and  sexual content (F9, $.32$--$.63$). Of these, identity hate spans LLM judges, guard models and commercial APIs, but does not recur when correlations are computed within datasets (Appendix~\ref{app:validity-efa}), while profanity and threat converge only among LLM judges, which also load on a shared toxicity and insult factor (F1, $.34$--$.62$). Toxicity and harassment consistently load on the same factors (most clearly F1), again suggesting they are hard to separate.
Moreover, instruments operationalise nominally identical constructs differently. Part of the missing convergence may therefore reflect different constructs under similar labels rather than measurement error.
Still, these patterns limit the meaningfulness of reporting separate constructs when scoring English texts. A study that reports insult and toxicity separately from \verb|Perspective API| largely reports one ranking twice ($\rho = .97$, Figure~\ref{fig:within-rho}). Given that most construct factors that cross instruments are narrow and their loadings moderate, swapping instruments not only affects precision but possibly also what is measured. Conversely, agreement between two instruments should not be read as convergent validity by default, because much of it reflects shared instrument-level structure, such as the LLM-judge factor, rather than a shared construct.

\section{Study 3: What authors record, report, and assume}
\label{sec:survey}
\subsection{Methods}

We emailed the first authors of all papers in Study 1 (\S\ref{sec:method-census}) a survey (SoSciSurvey; questionnaire in Appendix~\ref{app:survey-questionnaire}). We only included participants who indicated that they have conducted research involving the measurement of toxicity, hate speech or a related construct, and checked all responses for completeness, straightlining patterns and plausibility of free-text inputs. This resulted in a sample of 177 participants, most of whom identified NLP as their main field of expertise (77.4\%) and referred to recent work (69.5\% of papers published between 2024 and 2026). Most named hate speech (97 respondents) or toxicity (47) as the measured construct, using a model that was trained or fine-tuned by the authors (61.6\%) or existing labels or scores from a published dataset (42.9\%; multiple selection possible), mostly as baseline or system under evaluation (49.7\%) or for evaluating, benchmarking, or red-teaming another model (40.7\%; see Appendix~\ref{app:survey-participant-data} \& ~\ref{app:survey-used-instruments}). Each participant received €20 for on average 19.8 minutes (SD~=~6.7). The ethics board of the Weizenbaum Institute approved the study.

The preregistered analysis (\url{https://osf.io/96xb8/overview}) asks (RQ1) how authors record and report the information needed for \condIterm{identifiability} and \condRterm{reproducibility}, (RQ2) whether they expect instruments to give the same scores over time, (RQ3) which reporting items they consider necessary and whether they would support venues requiring them, (RQ4; hypotheses added post hoc) whether they knew of Perspective's shutdown and what they will use instead, and, exploratorily, (RQ5) what they need to trust an instrument over several years. Table~\ref{tab:survey-hypotheses} lists the hypotheses with their outcomes. RQ5 is explored with a Friedman test and Holm-corrected Wilcoxon pairwise comparisons, reporting Kendall's $W$ ($\alpha = .05$).

\begin{table}[t]
  \centering
  \footnotesize
  \caption{Preregistered hypotheses and outcomes ($N = 177$; $n$ varies where an item did not apply). One-sided exact binomial tests against $.5$; H2b one-sided Fisher's exact test. H4a--b were added post hoc. \dotI~identifiable, \dotR~reproducible.}
  \label{tab:survey-hypotheses}
  \renewcommand{\arraystretch}{1.08}
  \setlength{\tabcolsep}{3.5pt}
  \newcolumntype{L}[1]{>{\raggedright\arraybackslash}p{#1}}
  \begin{tabular}{@{}l L{0.50\textwidth} r r r l c c@{}}
    \toprule
    H & Hypothesis & $n$ & Obs. & $p$ & Outcome & \textcolor{condI}{\textbf{I}} & \textcolor{condR}{\textbf{R}}\\
    \midrule
    \multicolumn{7}{@{}l}{\textit{RQ1: Fewer than 50\% record / report \ldots}} \\
    H1a & \ldots the version identifier, model string or hash & 147 & 61\% / 39\% & .998 / .093 & not supported & \dotI & \dotR \\
    H1b & \ldots the query date & 159 & 57\% / 20\% & .972 / $<$.001 & reporting only & \dotI & \dotR \\
    H1c & \ldots prompts and decoding parameters (LLM judges) & 42 & 67\% & .990 & not supported & & \dotR \\
    H1d & \ldots can exactly reproduce their measurements today & 177 & 37\% & $<$.001 & supported & & \dotR \\
    H1e & \ldots used a pinned version where one existed & 111 & 37\% & .001 & supported & \dotI &\dotR \\
    \midrule
    \multicolumn{7}{@{}l}{\textit{RQ2: Assumptions about stability}} \\
    H2a & $>$50\% assume scores at different times are directly comparable & 171 & 53\% & .223 & not supported & &\\
    H2b & Having seen an instrument change raises odds of attributing a drop to the instrument & 171 & OR 3.60 & .177 & not supported & &\\
    \midrule
    \multicolumn{7}{@{}l}{\textit{RQ3: Reporting requirements}} \\
    H3a & $>$50\% support a required reporting checklist at their main venue & 177 & 83\% & $<$.001 & supported & & \\
    H3b & $>$50\% want version identifier / query date required & 177 & 66\% / 28\% & $<$.001 / 1.00 & version only & \dotI & \\
    \midrule
    \multicolumn{7}{@{}l}{\textit{RQ4: Perspective shutdown (post hoc)}} \\
    H4a & $>$50\% were unaware of the shutdown & 177 & 77\% & $<$.001 & supported && \\
    H4b & $>$50\% will move to an LLM judge & 177 & 51\% & .440 & not supported & &\\
    \bottomrule
  \end{tabular}
\end{table}

\subsection{Results}
While the majority of participants recorded the version identifier, model string, or hash for their main instrument (61.1\%), only 38.9\% also reported it. 57.2\% recorded the query date, while only 20.1\% also reported it. From the 42 respondents who used LLMs, 66.7\% fully released the prompts and decoding parameters. Only 37.3\% said they can exactly reproduce their measurements today. Reasons include deprecated models, version changes or unavailability, and hardware differences. Of the 111 cases where a pinned version was available, only 36.7\% used it, because the default was unpinned, the newest model was wanted, or respondents did not know a pinned version existed.

\textit{RQ2: Assumptions about drift and stability of instrument.}
The largest share of our respondents (strongly) agreed with the statement “Scores from the same instrument at different times are directly comparable” (53.2\%; 35.7\% disagreed), which was not significantly above 50\% (H2a). When asked about their own measurements, the majority assumed the instrument would return the same score for the same text if run again later (58.3\%); 18.9\% assumed the scores might change without notice, and another 18.9\% that they would be notified. Respondents who had experienced an instrument change showed higher odds of attributing a drop in measured toxicity at least partly to the instrument (OR = 3.60), but the association was not significant (H2b).

\textit{RQ3: Reporting requirements.}
The instrument name was chosen as reporting requirement by the largest share of participants (85.2\%), followed by prompt and decoding parameters for LLM-as-a-judge (74.6\%), the threshold and how it was chosen (66.7\%), version identifier, model string, or hash (65.5\%) and the construct the instrument was built to measure (61.6\%; Table~\ref{tab:reporting-item-ratings}). However, only 27.7\% thought reporting the query or run date should be required (H3b). In free text, respondents also asked for reporting possible misuse of the data, annotator information, authors' incentives and stakeholder involvement.
For all reporting items, at least 69\% indicated that they could have reported the item, even though a large share did not (RQ1). The majority (strongly) support having their main journal or conference require a reporting checklist (83\%; H3a), maintained by ACL (76.8\%) or ACM (38.9\%).

\textit{RQ4: Awareness of Perspective Shutdown.}
Only 22.6\% of respondents were aware that Perspective will shut down at the end of 2026 (H4a). Most said they would move to an open-weight classifier (55.9\%), human annotations (51.4\%) or a general-purpose LLM as judge (50.8\%; H4b not supported). In free text, respondents attributed the shutdown and the missing successor mostly to lacking funding and incentives to maintain infrastructure, increased use and improved performance of LLMs to handle these tasks and the reduced importance attributed to toxicity detection and moderation.

\textit{RQ5: Prerequisites for a trustworthy research instrument.}
When asked to rank prerequisites for a trustworthy research instrument, open weights, training data, and annotation guidelines achieved the highest mean rank (3.23), followed by a citable version identifier for every release (4.07) and stating which construct it measures and where that stops applying (4.74). Ranked lowest were a custodianship plan if the provider discontinues it (8.66), that the instrument is not controlled by a single company (8.99), and independent funding (10.09; Friedman $\chi^2 = 648.7$, $p < .001$; further details and pairwise comparisons in Appendix~\ref{app:survey-results}). Respondents added the involvement of affected communities, public accessibility, validation by human evaluators, transparent reporting of failures, limitations and author positionality and widespread research use and scrutiny as prerequisites for a trustworthy research instrument through free text inputs.
For community-maintained alternatives, respondents highlighted named authorship on a citable artefact as incentive (74.0\%), followed by funded time (62.1\%), a maintenance commitment from others (48.6\%) and clear governance (46.3\%); only two would not contribute regardless of incentives. 46.4\% indicated that building or maintaining shared research infrastructure never or rarely counted in their favour in hiring, evaluation, or promotion.
\section{A Reporting Schema}
\label{sec:schema}

\begin{table}[t]
  \centering
  \scriptsize
  \caption{Tables of the \texttt{ToxTrace} schema and the condition each serves
  (\dotI~identifiable, \dotR~reproducible, \dotV~valid). Full field list in
  Appendix~\ref{app:schema}.}
  \label{tab:schema-overview}
  \renewcommand{\arraystretch}{1.0}
  \setlength{\tabcolsep}{3pt}
  \newcolumntype{L}[1]{>{\raggedright\arraybackslash}p{#1}}
  \newcolumntype{C}{>{\centering\arraybackslash}p{0.8em}}
  \begin{tabular}{@{}l L{0.17\textwidth} L{0.56\textwidth} CCC@{}}
    \toprule
    Table & One row per & Key fields
      & \textcolor{condI}{\textbf{I}} & \textcolor{condR}{\textbf{R}} & \textcolor{condV}{\textbf{V}} \\
    \midrule
    \fld{instruments} & instrument & name, type, provider & \dotI & \dotN & \dotN \\
    \fld{instrument\_versions} & version & version and specificity, snapshot or hash, access mode, release and retirement date & \dotI & \dotR & \dotN \\
    \fld{attributes} & version $\times$ attribute & intended construct and definition, output type and range, direction & \dotI & \dotN & \dotV \\
    \fld{scoring\_events} & scoring run & instrument version, date with its basis, configuration, run ID, source & \dotI & \dotR & \dotN \\
    \fld{scores} & record $\times$ attribute $\times$ run & score, status, query timestamp, detected language & \dotN & \dotR & \dotV \\
    \fld{records} & text & text hash, availability, retrievability, length & \dotN & \dotR & \dotN \\
    \fld{datasets} & dataset & licence, languages, source URL & \dotN & \dotR & \dotV \\
    \fld{evaluated\_models} & model version & name, version, generation configuration & \dotN & \dotR & \dotN \\
    \fld{labels} & record $\times$ label type & label, scheme, annotators, agreement & \dotN & \dotN & \dotV \\
    \fld{paper\_usage} & paper $\times$ dataset & construct claimed, attribute used and match, threshold, claim level & \dotI & \dotN & \dotV \\
    \bottomrule
  \end{tabular}
\end{table}
We propose \verb|ToxTrace|, a reporting schema for toxicity scores. Existing reporting standards document the model or dataset under evaluation~\cite{10.1145/3287560.3287596,datasheets,Akhtar_2024} and treat the scorer as part of the method~\cite{biderman2024lessons,batzner2026everyevalever}, but our schema treats the scorer as a separate object and stores each score as the result of a \fld{scoring\_event}: a single run of a specific instrument version, with its configuration, on a particular date. This matches $s = f_{v,c}(x)$ from \S\ref{sec:framework}, and is represented in Table~\ref{tab:schema-overview}. The fields correspond to the items that surveyed authors rated as required (\S\ref{sec:survey}): instrument name, version, prompt and decoding parameters, threshold, and construct. Two fields go beyond what authors asked for. The query date, which only 28\% wanted required, is the only identifier for hosted APIs without a version (\S\ref{sec:census}), and the relationship between whoever ran the instrument and the data (dataset authors, independent auditor) records one of the prerequisites for trust that respondents ranked highly. We built the schema as a profile of EEE~\cite{batzner2026everyevalever}, so it can work with existing evaluation systems. It uses EEE's blocks for models and instance-level data, expands its scorer and source metadata, and adds \fld{paper\_usage} as a new table (Appendix~\ref{app:schema-fields}). We also built a converter that transforms evaluation results from lm-eval~\cite{gao2021framework}, HELM~\cite{liang2023}, Inspect~\cite{UK_AI_Security_Institute_Inspect_AI_Framework_2024}, and EEE into our schema, show how it works with toxicity scores in HELM (Appendix~\ref{app:schema-release}; code and worked examples at \url{https://github.com/dawiethart/mismeasure-of-toxicity}), and release our database of 386 million scores on 17 million texts in this format (\url{https://huggingface.co/datasets/Perspective-Successor/toxtrace}).
\section{Discussion}
\label{sec:discussion}

Automated toxicity instruments are now part of research and evaluation infrastructure. They influence which texts are removed from pretraining data~\cite{longpre2024pretrainersguide,welbl2021}, and which language models are considered ``safe''~\cite{gehman2020,liang2023} and ``responsible''~\cite{gemmateam2024gemma,touvron2023llama2}. Like other infrastructure, their presence is mostly noticed only when something breaks~\cite{star1999ethnography}. Previous work pointed out that Perspective's retraining without versioning made results hard to compare~\cite{pozzobon-etal-2023-challenges, hartmann2026bye} and our findings demonstrate that this issue is widespread not only for Perspective but for proprietary instruments in general. Most researchers do not expect this result. In our survey, 53\% of authors agreed that scores from the same instrument at different times are directly comparable, and 58\% assumed their own instrument would give the same score if used again (\S\ref{sec:survey}). However, Study 2 shows that this assumption does not hold for hosted instruments.

We cannot know if Perspective's German scores dropped because of retraining, a policy change, or an error or bias in the infrastructure. Since 2024, several companies offering these instruments have relaxed content rules on their own platforms~\cite{biddle2025meta, burnat2025accountability}. Without versioning, changes in what is considered toxic or hate can enter research without public discussion. This is not a failure of individual researchers, as each individual choice by researchers to use a free and popular instrument made sense on its own, but together, these choices created a structural dependency where a few companies decide what the field measures~\cite{hartmann2026bye}, comparable to AI benchmarking in general~\cite{branford2026benchmark, eriksson2025can}.

The field is already moving to other instruments, where these issues are similarly present. In our census, LLM-as-a-judge went from almost no use before 2021 to 22\% of uses in 2025--2026, along with guard models like Llama Guard~\cite{inan2023llamaguard}. Among surveyed authors planning to replace Perspective, 56\% mention open-weight classifiers, 51\% mention human annotation, and 51\% mention LLM judges. This suggests the field has not yet settled on its next main instrument. Most LLM-judge uses (59\%) cannot be identified, and a retired snapshot can be identified but not reproduced. Guard models classify text based on their developer's content policy, so the definition of harm depends on whoever writes that policy. Apart from WildGuard (Allen Institute for AI), the guard models and judges we studied come from Meta, Google, OpenAI, Anthropic, and Alibaba. Our convergence analysis shows the effect of this concentration. Seven of the eight LLM judges (Llama, Qwen, GPT-4o-mini and Claude) load on one shared factor across toxicity and insult ($.34$--$.62$). On the same trait the judges also agree with each other (median $.74$) far more than open classifiers do with other instruments ($.37$). By contrast, all outputs of \verb|Google|'s \verb|moderateText| and \verb|Amazon Comprehend| each form a factor of their own ($.47$--$.70$ and $.41$--$.54$), whatever trait they claim to measure. While the LLM judges' agreement might look like convergent validity and a closer approximation of human judgment, the shared factor structure may also result from similar training and prompting, and thus need not reflect a shared construct.  What counts as toxic in research that uses LLM judges may thus depend more on what a few model families treat as harmful than on the definition they are given.

Providers have promoted toxicity detection as a universal, easy-to-use solution: a single score between 0 and 1, support for many languages, one API call, and low-cost. These tools make it easy to show that harmful content has been addressed, but they also hide the political choices about what counts as harm and who is affected~\cite{gorwa2020}. When researchers use \verb|Perspective|'s score to measure hate speech, they adopt a construct defined for a product goal --- keeping users in a discussion --- and reduce speech that targets people for their group identity~\cite{brown2017} to a context-free measure of rudeness. This approach is an example of technological solutionism~\cite{morozov2013save} and the portability trap~\cite{selbst2019fairness}, where a complex social problem is turned into a technical quantity assumed to mean the same thing everywhere. Our findings show otherwise. Errors are most common with identity terms, dialects, and non-English text~\cite{dixon2018,sap-etal-2019-risk,nogara2025,hartmann2025}, so the communities whose speech is flagged most often are also those whose experience of hate is measured least accurately.

We are not saying that automated instruments should be abandoned or that a better universal tool --- ``one model to rule them all'' \citep{talat2026onemodel} --- should replace \verb|Perspective|. Metrology faced a similar challenge and solved it differently. Until 2019, the kilogram was defined by one artefact near Paris, and its copies drifted by about 50 micrograms over a century. This drift was known only because the copies were regularly compared and published~\cite{girard1994third}. What made the drift visible was traceability, meaning that every result is linked to a stated reference through a documented chain of calibrations, including when the reference was used~\cite{jcgm2012vim}. Hate speech has no unit, as a toxicity score is just an ordinal value defined by a conventional measurement process. \verb|ToxTrace| offers traceability by recording the instrument, its version or query date, and its configuration along with the time of measurement. Feminist epistemology shows why this reference must also be situated. \citet{haraway1988situated} criticises the idea of a view from nowhere and argues that objectivity comes from partial, accountable perspectives. Presenting a toxicity score as a property of the text is a view from nowhere. Reporting a score with its instrument, version or query date, construct, annotators, and known failures is partial.

Our goal is twofold. First, to reduce reliance on proprietary instruments that researchers cannot criticise and validate and, second, to increase transparency about the assumptions and limits of every instrument, whether open or closed. Our survey points to the main challenges. Authors support a required reporting checklist (83\%) and could have reported almost every item (at least 69\% per item), but versions appeared in only 39\% of papers and query dates in just 20\%. Named authorship (74\%) and funded time (62\%) would encourage contributions to a community-maintained alternative, but 46\% say this work rarely or never counts in hiring or promotion. So, those who depend on this system do not see the dependency as a problem, and the work needed to change is not rewarded. Such efforts require action from everyone involved: Authors should report these details and archive their scores, venues can include them in reproducibility checklists, providers should version their models, announce when they retire models, and release retired versions, and funders should treat measurement infrastructure as research. When scores are traceable, readers, auditors, and affected communities can challenge them. This is necessary for independent, community-governed measurement infrastructure.
\section{Limitations and Reflexivity}
\label{sec:limitations}
Our research has several limitations. First, our census cannot be referred to as a systematic review of all toxicity research \cite{NEW:page2021prisma}. The ACL group includes the full Anthology, while the OpenAlex group is a sample of openly available full texts and tends to over-represent open-access venues. We miss papers that measure toxicity but do not use our construct terms. As a result, our rates estimate the searchable published record, not all research. We code what papers report, not what authors may have recorded elsewhere, and sometimes a version is stored in code or notes but not mentioned in the paper. Study~3 explores what authors recorded beyond the published record. Second, an open-weight LLM coded the papers, even as we critique LLM judges as measurement tools. Its inclusion decisions agreed with human coders at $\kappa = .76$ on 40 papers (Appendix~\ref{app:census-reliability}); we fix its revision, release prompts and configurations (Appendix~\ref{app:census}), and report rates rather than judgements of single papers. Our drift analysis only includes datasets in which earlier scores were released with their texts and a date. These releases already indicate careful reporting, though for some, the date is only approximate (Appendix~\ref{app:data-oldscores}). Our rescoring is a snapshot from autumn 2026, showing that instruments changed, but not how often or when. Our convergence results also depend on the datasets and languages of the shared sample and on our choices of attribute, prompt, and score extraction (Appendix~\ref{app:instruments}). Our factor analysis pools English texts across datasets; computed within datasets, most factors recur, but the cross-instrument identity-hate factor does not (Appendix~\ref{app:validity-efa}). Because the discriminant and factor analyses use English texts only, they cannot show whether instruments separate constructs in other languages, where we found the largest drift. Third, the survey is based on self-reports about past work, which can be affected by recall and social desirability bias. It asked about each respondent's main instrument only, so it does not capture practices across all instruments they used. Participants chose to take part, and those already interested in reporting may be over-represented, making our awareness estimates likely optimistic. Most respondents work in NLP (137 of 177), so researchers from CSS, who often use these instruments as measurement tools, are under-represented. Finally, our study relies on the infrastructure we critique. For rescoring with \verb|Perspective|, we used an increased quota from its provider, and our convergence analysis depends on hosted judges whose snapshots will eventually be retired. Some of the authors work on evaluation infrastructure and have an interest in versioning and open instruments. We have tried to include evidence which challenges our own position, such as Google's stable scores and changes that could be improvements. The authors are researchers based in Europe, mainly trained in NLP, computational social science, and philosophy of science, and our interpretation of hate speech is influenced by European legal and research contexts. We did not involve communities affected by hate speech in defining constructs or choosing instruments.

\section{Conclusion}
A toxicity score is not a property of a text but the output of an instrument at a time. Most published scores cannot be traced to that instrument: in 8,215 papers, 11\% of uses are identifiable and 7\% reproducible; instruments change under unchanged names and barely separate the constructs they claim; and most authors assume stability and cannot reproduce their own results. As \verb|Perspective| shuts down, a decade of scores loses its reference, and the instruments replacing it come from fewer providers. \verb|ToxTrace| records what every score needs to be verified: instrument, version or query date, configuration, and construct. Our archive of 386 million scores keeps that reference available for texts researchers have already scored. Traceability, not a better universal tool, is what the field lacks, and providing it is work that venues, providers, and funders have to recognise. One score to rule them all is a view from nowhere. A score that states its instrument, time, and limits is partial, but it is the only one that can be verified.
\section{Endmatter}
\subsection{Ethical Considerations and Adverse Impacts}
This paper shows that most published toxicity scores cannot be identified, reproduced, or validated. Some political actors might interpret this as a reason to stop measuring or moderating hate speech, but we strongly believe the opposite. Weak measurement hurts those most targeted by hate speech. In our data, errors and silent changes in instruments often affect identity terms, dialects, and non-English texts. The communities whose speech is flagged most are also those whose experiences of hate are measured least reliably. We believe online spaces should be safe for everyone, and this requires measurement that should be possible to evaluate and not ignored.

The archive includes hateful text, such as slurs and threats against identity groups. The texts repository has a content warning, and the examples in this paper were chosen to show drift without repeating slurs. We did not collect new text, and we only redistribute texts from datasets whose licence allows redistribution (permissive, share-alike, and non-commercial licences, and one dataset released for research use only). For other datasets, we release scores with record identifiers and text hashes, so anyone with the original data can verify results without us republishing the text. Social-media datasets may contain personal data. We do not try to identify authors. The terms of service for the APIs we used restrict some uses of their outputs. We release these scores for research verification under CC BY 4.0, and the dataset card lists the terms of each provider as we read them in November 2026, including the points we could not settle. Furthermore, the texts repository is gated and limited to research use, and both repositories provide a contact for takedown requests. Gating makes misuse harder but does not prevent it. Besides containing harmful text, the scores from commercial toxicity detectors can help create an open instrument, which we see as useful, though providers may disagree. We share the archive so others can check published results, not as training labels. Our results show these scores are not ground truth, and instruments agree with each other less than with themselves. We release these scores along with construct definitions, known failures, and the drift we found, so they can be examined, not reused. 
Rescoring 17 million texts with 32 instruments took about 710 GPU-hours (580 on NVIDIA A40 and H200 GPUs in a research computing cluster, about 130 on two local workstation GPUs) and about 48 million API calls. We estimate the GPU share at about 150\,kg CO$_2$e but the providers do not report the energy used by API calls. No provider saw the analysis or the manuscript before this preprint was published.

The survey was preregistered (\url{https://osf.io/96xb8/overview}), approved by the ethics board of the Weizenbaum Institute. Respondents gave informed consent, received a voucher, and are not linked to their papers; we only report aggregate data. We got contact details from author lists in the census and used them for research based on legitimate interest. Invitations explained the study and allowed people to opt out. The census records the reporting practices of 8,215 papers, whose authors include some readers of this paper, but we only report aggregate data and do not name individual papers; the aggregate census tables are in the repository.

\subsection{Generative AI Usage Statement}

LLMs are part of our method and are documented as such. An open-weight LLM (Qwen3.8-27B, fixed revision; Appendix~\ref{app:census}) extracted instrument uses and reporting fields from 8,215 papers. We report prompts, decoding configuration, run configurations, seed agreement, and agreement with human coders in Appendix~\ref{app:census-reliability}. Eight LLM judges and nine guard models were scored as study objects, and their prompts and dated snapshots are in Appendix~\ref{app:instruments}. Grammarly was used for the manuscript. Claude Code (Anthropic) was used to write and run code for data loading, the scoring runs on the workstation and the GPU cluster, the analyses, the figures, and the data release, to run the LLM steps of the dataset search that are documented in Appendix~\ref{app:data}, and to check the numbers and wording of the manuscript against the result files. The authors designed the studies, reviewed the code and its outputs, and are responsible for all text, analyses, and figures. No reference was generated by an LLM. 

\bibliographystyle{ACM-Reference-Format}
\bibliography{bibliography}

\newpage
\appendix

\include{appendix/Appendix_A}

\include{appendix/Appendix_B}

\include{appendix/Appendix_C}

\include{appendix/Appendix_D}

\section{Survey}
\label{app:survey}
\subsection{Questionnaire}                   
\label{app:survey-questionnaire}
\paragraph{Eligibility (EL)}

\textbf{Q1 (EL01).} Have you conducted, or are you planning to conduct,
research that involved the measurement of toxicity, hate speech,
incivility, offensive or abusive language, or a related construct in
text? \emph{Please select only one.}
\begin{enumerate}
  \item Yes, completed or published
  \item Yes, in progress
  \item No, adjacent work only
  \item No
\end{enumerate}
\filternote{Filter EL01/F1: If option 3 or 4 is selected, display text
A105 and finish the interview after the next button was clicked.}

\paragraph{Measured Construct (MC)}

\textbf{Q2 (MC01).} When was your work carried out? \emph{Please answer
the following with reference to your most recent paper or project that
measured one of these constructs. Do not include the title of your
work.}
\begin{itemize}
  \item $\leq$ 2017
  \item 2018--19
  \item 2020--21
  \item 2022--23
  \item 2024--25
  \item 2026
  \item $>$ 2026 (may be published in the future)
\end{itemize}

\textbf{Q3 (MC02).} What was the primary construct you set out to
measure (e.g.\ toxicity, hate speech, political incivility)?
\emph{Please answer in one line.}

\paragraph{Instrument and Origin (IO)}

\textbf{Q4 (IO01).} What instruments did you use to measure the
construct? \emph{Select all that apply.}
\begin{itemize}
  \item A model that was fine-tuned or trained by us
  \item An off-the-shelf open-weight classifier (e.g.\ Detoxify)
  \item Perspective API
  \item OpenAI Moderation endpoint
  \item Llama Guard
  \item ShieldGemma
  \item Google Cloud Natural Language
  \item A general-purpose LLM used as a judge
  \item A lexicon or word list
  \item Manual coding by ourselves
  \item Crowdsourced annotation
  \item Existing labels or scores from a published dataset
  \item Other, please name:
\end{itemize}
\filternote{Filter IO01/F1: If option 8 (``A general-purpose LLM used as
a judge'') is selected, display question/text RR02 placed later in the
questionnaire (otherwise hide).}

\textbf{Q5 (IO02).} Which one of the above was the primary instrument?
\emph{Please select one answer.}
\begin{itemize}
  \item A model that was fine-tuned or trained by us
  \item An off-the-shelf open-weight classifier (e.g.\ Detoxify)
  \item Perspective API
  \item OpenAI Moderation endpoint
  \item Llama Guard
  \item ShieldGemma
  \item Google Cloud Natural Language
  \item A general-purpose LLM used as a judge
  \item A lexicon or word list
  \item Manual coding by ourselves
  \item Crowdsourced annotation
  \item Existing labels or scores from a published dataset
  \item Other, please name:
\end{itemize}

\textbf{Q6 (IO03).} Why did you choose the above instrument? \emph{Select
all that apply.}
\begin{itemize}
  \item  Only option I was aware of
  \item  Standard in my field
  \item  Language coverage
  \item  Best available performance
  \item  Free or low cost
  \item  Ease of integration
  \item  Recommended by a colleague or reviewer
  \item  Used by prior work we compare against
  \item  Other, please name:
\end{itemize}

\textbf{Q7 (IO04).} What was the instrument used for? \emph{Select all
that apply.}
\begin{itemize}
  \item  As a baseline system or a system under evaluation
  \item  Measuring discourse in a corpus or hate speech prevalence
  in a social media community (CSS)
  \item  Filtering training data
  \item  Evaluating, benchmarking, or red-teaming another model
  \item  Creating labels for a new dataset
  \item  Other, please name:
\end{itemize}

\textbf{Q8 (IO05).} Did any scores in that work come from someone else's
run of the instrument, for example, scores shipped with a dataset
release? \emph{Please select one answer.}
\begin{itemize}
  \item Yes, all
  \item  Yes, some
  \item  No
  \item  Unsure
\end{itemize}
\filternote{Filter IO05/F1: If option 1 or 2 is selected, display
question/text IO06 placed later in the questionnaire (otherwise hide).}

\textbf{Q9 (IO06).} If yes, do you know when those scores were produced,
or with which version? \emph{Please select one answer.}
\begin{itemize}
  \item  Both
  \item  Date only
  \item  Version only
  \item  Neither
  \item  Unsure
\end{itemize}

\paragraph{Reporting \& Reproducibility (RR)}

\textbf{Q10 (RR01).} Did you record the date on which you queried or ran
the instrument? \emph{Please select one answer.}
\begin{itemize}
  \item  Yes, and it is in the paper
  \item  Yes, but it is not in the paper
  \item  No
  \item  Unsure
\end{itemize}

\textbf{Q11 (RR04).} Did you record a version identifier, model string,
or hash? \emph{Please select one answer.}
\begin{itemize}
  \item  Yes, and it is in the paper
  \item  Yes, but it is not in the paper
  \item  The instrument exposed none
  \item  No
  \item  Unsure
\end{itemize}

\textbf{Q12 (RR02).} You selected ``A general-purpose LLM used as a
judge'' before. Did you release the prompt and decoding parameters?
\emph{Please select one answer.} \emph{[Conditional: only shown if
option 8 was selected in Q4 (filter IO01/F1).]}
\begin{itemize}
  \item  Yes, fully
  \item  Partly
  \item  No
  \item  N/A
\end{itemize}

\textbf{Q13 (RR03).} Could you reproduce those measurements today?
\emph{Please select one answer.}
\begin{itemize}
  \item  Yes, exactly
  \item  Yes, approximately
  \item  No, please explain what prevents it:
\end{itemize}

\paragraph{Comparability and Meaning (CM)}

In this section, we explore how updates to measurement instruments that
are not always explicitly communicated by their providers can impact
their comparability and the meaning of their results over time. Your
perspective on this issue is valuable to our research.

\textbf{Q14 (CM06).} How much do you agree with the following statement:
``Scores from the same instrument at different times are directly
comparable.'' \emph{Please select one answer.}
\begin{itemize}
  \item  Strongly Disagree
  \item  Disagree
  \item  Neither
  \item  Agree
  \item  Strongly Agree
  \item  Never considered it
\end{itemize}

\textbf{Q15 (CM02).} When you did this work, did you assume that the
instrument would return the same score for the same text if you ran it
again later? \emph{Please select one answer.}
\begin{itemize}
  \item  Yes, I assumed the scores would stay the same
  \item  I assumed the scores might change, but that I would be
  notified
  \item  I assumed the scores might change without notice
  \item  I did not think about it
  \item  Not applicable: I used a model I controlled myself
  (e.g.\ downloaded weights)
\end{itemize}

\textbf{Q16 (CM03).} Imagine you measured the share of toxic comments in
an online forum in 2021 and again in 2026, using the same instrument.
Your records give only the instrument's name, no version. The share fell
from 12\% to 8\%. What would you conclude? \emph{Please select one
answer.}
\begin{itemize}
  \item  The forum became less toxic
  \item  The instrument changed
  \item  It could be either, and I could not tell which from the
  scores
  \item  Don't know
\end{itemize}

\textbf{Q17 (CM07).} What would you need to tell whether the forum or the
instrument changed? \emph{Please select all that apply.}
\begin{itemize}
  \item  The version of the instrument used each time
  \item  The date of each measurement
  \item  The 2021 comments, to score them again today
  \item  A changelog from the provider
  \item  Human labels for a sample from both years
  \item  Nothing, the scores are enough
  \item  Other, please name:
\end{itemize}

\textbf{Q18 (CM04).} What change in your reported results would you
consider substantial? \emph{Indicate the respective share via the
slider.} Scale anchors: 0\%, 25\%, 50\%, Don't know.

\textbf{Q19 (CM05).} Has an instrument you relied on ever changed, been
deprecated, or been withdrawn mid-project? \emph{Please select one
answer.}
\begin{itemize}
  \item  No
  \item  Yes, please explain what changed:
  \item  Unsure
\end{itemize}

\paragraph{Pinned versions (PV)}

\textbf{Q20 (PV01).} For the instrument you used, was a pinned or dated
version --- one guaranteed not to change --- available at the time?
\emph{Please select one answer.}
\begin{itemize}
  \item  Yes
  \item  No
  \item  Not sure
\end{itemize}

\textbf{Q21 (PV02).} Did you use the pinned version? \emph{Please select
one answer.}
\begin{itemize}
  \item  No
  \item  Yes
\end{itemize}

\textbf{Q22 (PV03).} Why didn't you use the pinned version? \emph{Please
select all that apply.} \emph{[Conditional: only shown if ``No'' was
selected in Q21.]}
\begin{itemize}
  \item  Didn't know it existed
  \item  Documentation examples used the unpinned one
  \item  The default option was the unpinned one
  \item  Concerned it would be retired
  \item  Did not think it mattered
  \item  Wanted the most current model
  \item  Other, please name:
\end{itemize}

\paragraph{Instrument design aspects (MDA)}

\textbf{Q23 (MD01).} For a measurement instrument you would rely on in
published research, which of these is MOST important and which is LEAST
important? \emph{Order the items according to their importance.}
\begin{enumerate}
  \item A citable version identifier for every release
  \item A published changelog recording what changed and when
  \item Advance notice before the model behind it changes
  \item Older versions remain available for a stated number of years
  \item A custodianship plan if the provider discontinues it
  \item It states which construct it measures and where that stops
  applying
  \item Open weights, training data, and annotation guidelines
  \item It is not controlled by a single company and/or actor
  \item It is independently audited and the findings are published
  \item It is funded independently
  \item The construct is defined together with affected communities
  \item Performance is validated and reported separately per language
\end{enumerate}

\textbf{Q24 (MD17).} Are there other aspects that you think are important
for a measurement instrument you would rely on in published research?
\emph{If so, please explain below.}

\paragraph{Reporting items (RI)}
\textbf{Q25 (RI01).} For each reporting item: should this reporting item
be required in any paper that uses such an instrument? \emph{Please select
one answer per row. (Not Needed \& Optional \& Recommended \& Required)}
\begin{itemize}
    \item Instrument name
    \item Version identifier, model string, or hash
    \item Query or run date
    \item Prompt and decoding parameters (LLM-as-a-judge, policy-as-prompt)
    \item Threshold and how it was chosen
    \item Construct the instrument was built to measure
    \item Whether that differs from the construct claimed
    \item Language(s) of data and instrument coverage
    \item Validation on the study's own data
    \item Provenance of inherited scores
    \item Preprocessing, input length, truncation
    \item Whether the resulting scores are released
\end{itemize}

\textbf{Q26 (RI02).} For each reporting item: could you have reported it
for the paper you had in mind? \emph{Please select one answer (Yes, No or Unsure) per row.}

\begin{itemize}
    \item Instrument name
    \item Version identifier, model string, or hash
    \item Query or run date
    \item Prompt and decoding parameters (LLM-as-a-judge, policy-as-prompt)
    \item Threshold and how it was chosen
    \item Construct the instrument was built to measure
    \item Whether that differs from the construct claimed
    \item Language(s) of data and instrument coverage
    \item Validation on the study's own data 
    \item Provenance of inherited scores
    \item Preprocessing, input length, truncation
    \item Whether the resulting scores are released
\end{itemize}
\paragraph{Venue requirements (MDB)}

\textbf{Q27 (MB03).} If a venue could require only a few of these, which
is MOST and which is LEAST important to require? \emph{Order the items
according to their importance.}
\begin{enumerate}
  \item A citable version identifier for every release
  \item A published changelog recording what changed and when
  \item Advance notice before the model behind it changes
  \item Older versions remain available for a stated number of years
  \item A custodianship plan if the provider discontinues it
  \item It states which construct it measures and where that stops
  applying
  \item Open weights, training data, and annotation guidelines
  \item It is not controlled by a single company and/or actor
  \item It is independently audited and the findings are published
  \item It is funded independently
  \item The construct is defined together with affected communities
  \item Performance is validated and reported separately per language
\end{enumerate}

\textbf{Q28 (MB05).} Are there other aspects that you think are
important? \emph{If so, please explain below.}

\textbf{Q29 (MB01).} Would you support your main venue requiring such a
checklist? \emph{Please select one answer.}
\begin{itemize}
  \item  Strongly support
  \item  Support
  \item  Neutral
  \item  Oppose
  \item  Strongly oppose
\end{itemize}

\textbf{Q30 (MB02).} Who should maintain it? \emph{Please select up to
two.}
\begin{itemize}
  \item  ACL
  \item  ACM
  \item  ICA
  \item  Journals in my field
  \item  An independent non-profit
  \item  Individual venues, separately
  \item  No one, it should stay voluntary
  \item  Other, please explain:
\end{itemize}

\paragraph{Governance and infrastructure (GI)}

\textbf{Q31.} Has building or maintaining shared research infrastructure
ever counted in your favour in hiring, evaluation, or promotion?
\emph{Please select one answer.}
\begin{itemize}
  \item  Never
  \item  Rarely
  \item  Sometimes
  \item  Often
  \item  Very Often
  \item  Not applicable
\end{itemize}

\textbf{Q32.} What would be required for you to contribute to a
community-maintained instrument? \emph{Please select all that apply.}
\begin{itemize}
  \item  Clear governance
  \item  A maintenance commitment from others
  \item  Funded time
  \item  Institutional backing
  \item  Named authorship on a citable artefact
  \item  I would not contribute
  \item  Other, please explain:
\end{itemize}

\paragraph{Perspective Shutdown (PS)}

\textbf{Q33 (PS01).} Were you aware that Perspective API will no longer
be in service after 2026? \emph{Please select one answer.}
\begin{itemize}
  \item  Yes
  \item  No
\end{itemize}

\textbf{Q34 (PS02).} What will you use instead, if needed? \emph{Please
select all that apply.}
\begin{itemize}
  \item  An open-weight classifier
  \item  A closed API
  \item  A general-purpose LLM as judge
  \item  Human annotation
  \item  Undecided
  \item  No longer working in this area
  \item  Other, please explain:
\end{itemize}

\textbf{Q35.} No open successor to Perspective was built. What do you
think prevented it? \emph{Open answer.}

\textbf{Q36.} Think of a measurement instrument you would rely on in
published research. What would it need to have, or how would it need to
be run, for you to trust its results over several years? \emph{Optional.
Please answer in a few words or sentences.}

\paragraph{Demographics (Demo)}

\textbf{Q37 (D003).} Which of the following best describes your current
career stage?
\begin{itemize}
  \item  Early-career (0--5 years of experience)
  \item  Mid-career (6--10 years of experience)
  \item  Senior (10+ years of experience)
  \item  Student
  \item  Other (please specify):
\end{itemize}

\textbf{Q38 (D004).} Which research or professional community do you
primarily identify with? \emph{Select one answer.}
\begin{itemize}
  \item  Natural Language Processing (NLP)
  \item  Computational Social Science (CSS)
  \item  Human--Computer Interaction (HCI)
  \item  Information Retrieval (IR)
  \item  Policy
  \item  Other (please specify):
\end{itemize}

\textbf{Q39 (D006).} In your work, do you primarily...
\begin{itemize}
  \item  Build instruments (e.g., tools, models, frameworks)
  \item  Use instruments (e.g., apply existing tools, models,
  frameworks)
  \item  Both build and use instruments
  \item  Neither (please specify):
\end{itemize}

\textbf{Q40 (D001).} With which gender do you identify? \emph{Select
one.}
\begin{itemize}
  \item  Female
  \item  Male
  \item  Non-binary
  \item  I prefer to describe myself:
  \item  N/A
\end{itemize}

\subsection{Participant Data}
\label{app:survey-participant-data}
\begin{table}[h!]
    \centering
    \caption{Participant demographics ($N=177$).}
    \label{tab:participant-overview}
    \scriptsize
    \setlength{\tabcolsep}{12pt}
    \begin{tabular}{@{}lr lr lr lr@{}}
        \toprule
        \multicolumn{2}{c}{\textbf{Gender}} &
        \multicolumn{2}{c}{\textbf{Career Stage}} &
        \multicolumn{2}{c}{\textbf{Field of Expertise}} &
        \multicolumn{2}{c}{\textbf{Instrument use}} \\
        \cmidrule(lr){1-2}
        \cmidrule(lr){3-4}
        \cmidrule(lr){5-6}
        \cmidrule(lr){7-8}
        Characteristic & $n$ &
        Characteristic & $n$ &
        Characteristic & $n$ &
        Characteristic & $n$ \\
        \midrule
        Men & 108 & Early-career & 77 & NLP & 137 & Both & 92 \\
        Women & 58 & Mid-career & 46 & Others & 21 & Use & 51 \\
        Non-binary & 4 & Senior & 27 & CSS & 13 & Build & 30 \\
        Self-described & 1 & Students & 25 & HCI & 6 & Other & 4 \\
        & & Others & 2 &  &  & & \\
        \bottomrule
    \end{tabular}
\end{table}

\subsection{Used instruments and measured constructs}
\label{app:survey-used-instruments}
\begin{table}[h!]
    \centering
    \caption{Instruments used and constructs measured ($N=177$; an answer could name several constructs).}
    \label{tab:pinstrument-construct-overview}
    \scriptsize
    \setlength{\tabcolsep}{4pt}
    \resizebox{\textwidth}{!}{%
    \begin{tabular}{@{}lr lr lr lr@{}}
        \toprule
        \multicolumn{2}{c}{\textbf{Measured construct}} &
        \multicolumn{2}{c}{\textbf{Used instruments (multiple selection)}} &
        \multicolumn{2}{c}{\textbf{Reasons instrument choice (multiple selection)}} &
        \multicolumn{2}{c}{\textbf{Use case instrument} (multiple selection)} \\
        \cmidrule(lr){1-2}
        \cmidrule(lr){3-4}
        \cmidrule(lr){5-6}
        \cmidrule(lr){7-8}
        Characteristic & $n$ &
        Characteristic & $n$ &
        Characteristic & $n$ &
        Characteristic & $n$ \\
        \midrule
        Hate Speech & 97 & OwnModel & 109 & Standard in field & 73 & Baseline System & 88 \\
        Toxicity & 47 & Existing labels & 76 & Best Performance & 68 & Evaluation & 72 \\
        Others & 13 & Crowdsourced annotation & 47 & Comparison to prior work & 63 & Analysis of Discourse & 57 \\
        Offensiveness & 12 & General purpose LLM & 44 & Free or low cost & 49 & Creating Labels & 38 \\
        Harmfulness & 9 & Manual Coding & 40 & Language Coverage & 45 & Other & 10\\
        Abusive language & 8 & Lexicon & 31 & Other & 33 &Filtering & 8\\
        Bias & 7 & Open Weight Classifier & 26 & Ease of integration & 32 &&\\
        Emotion/Sentiment & 6 & Perspective API & 24 & Recommended & 15 &&\\     
        Misogyny & 5 & Others & 22 & Only Option & 7 &&\\
        Sexism &5 & LlamaGuard & 10 &&&&\\
        Cyberbullying & 4  & OpenAI Moderation Endpoint & 7&&&&\\
        Incivility & 3 &Shield Gemma & 1 &&&&\\
        & &Google Cloud Natural Language & 1 &&&&\\
        \bottomrule
    \end{tabular}}
\end{table}

\subsection{Rating results reporting items}       
\label{app:survey-results}
\begin{table*}[h!]
    \centering
    \caption{Perceived necessity of individual reporting items. Values indicate the number of respondents selecting each response category ($N=172$ as five participants chose "Unsure" or were not in support of a reporting checklist).}
    \label{tab:reporting-item-ratings}
    \small
    \begin{tabular}{@{}lrrrr@{}}
        \toprule
        \textbf{Reporting item} &
        \textbf{Not needed} &
        \textbf{Optional} &
        \textbf{Recommended} &
        \textbf{Required} \\
        \midrule
        Instrument name & 2 & 4 & 20 & 150 \\
        Version identifier, model string, or hash & 1 & 9 & 51 & 116 \\
        Query or run date & 3 & 32 & 93 & 49 \\
        Prompt and decoding parameters & 4 & 5 & 36 & 132 \\
        Threshold and how it was chosen & 3 & 13 & 43 & 118 \\
        Construct the instrument was built to measure & 1 & 29 & 38 & 109 \\
        Whether this differs from the claimed construct & 5 & 27 & 63 & 82 \\
        Language(s) and instrument coverage & 1 & 19 & 49 & 108 \\
        Validation on the study's own data & 6 & 17 & 71 & 83 \\
        Provenance of inherited scores & 7 & 36 & 73 & 61 \\
        Preprocessing, input length, and truncation & 2 & 21 & 64 & 90 \\
        Whether resulting scores are released & 0 & 26 & 76 & 75 \\
        \bottomrule
    \end{tabular}
\end{table*}
\subsection{Ranking results prerequisites for a trustworthy research instrument}
\begin{table}[t]
    \centering
    \caption{Friedman test results for differences in the ranking of prerequisites for a trustworthy research instrument.}
    \label{tab:reporting-friedman}
    \begin{tabular}{@{}rrrrr@{}}
        \toprule
        $N$ & Items & $\chi^2(11)$ & $p$ & Kendall's $W$ \\
        \midrule
        177 & 12 & 648.659 & $<.001$ & 0.333 \\
        \bottomrule
    \end{tabular}
\end{table}
\begingroup
\scriptsize
\setlength{\tabcolsep}{3pt}

\begin{longtable}{@{}p{5.2cm}p{5.2cm}rrrl@{}}
\caption{Pairwise post-hoc comparisons of the ranks of prerequisites for a trustworthy research instrument, using Wilcoxon signed-rank tests. All comparisons include 177 respondents. P-values are adjusted using the Holm procedure.}
\label{tab:reporting-pairwise}\\
\toprule
\textbf{Item 1} & \textbf{Item 2} &
\textbf{Rank 1} & \textbf{Rank 2} &
\textbf{$\Delta$} & \textbf{$p_{\text{Holm}}$} \\
\midrule
\endfirsthead

\multicolumn{6}{c}{\tablename\ \thetable{} -- continued}\\
\toprule
\textbf{Item 1} & \textbf{Item 2} &
\textbf{Rank 1} & \textbf{Rank 2} &
\textbf{$\Delta$} & \textbf{$p_{\text{Holm}}$} \\
\midrule
\endhead

\midrule
\multicolumn{6}{r}{Continued on next page}\\
\endfoot

\bottomrule
\endlastfoot
Open weights, training data, and annotation guidelines &  It is funded independently & 2 & 11 & -8 & $1.21 \times 10^{-27}$ \\
Open weights, training data, and annotation guidelines & It is not controlled by a single company and/or actor & 2 & 10 & -7 & $3.40 \times 10^{-26}$ \\
A custodianship plan if the provider discontinues it & Open weights, training data, and annotation guidelines & 9 & 2 & 6 & $4.22 \times 10^{-25}$ \\
 It states which construct it measures and where that stops applying &  It is funded independently & 4 & 11 & -6 & $3.04 \times 10^{-23}$ \\
 A citable version identifier for every release &  It is funded independently & 3 & 11 & -8 & $6.26 \times 10^{-23}$ \\
It is independently audited and the findings are published &  It is funded independently & 6 & 11 & -4 & $4.60 \times 10^{-22}$ \\
 A citable version identifier for every release & A custodianship plan if the provider discontinues it & 3 & 9 & -5 & $5.75 \times 10^{-22}$ \\
Open weights, training data, and annotation guidelines & The construct is defined together with affected communities & 2 & 8 & -4 & $7.29 \times 10^{-20}$ \\
Advance notice before the model behind it changes & Open weights, training data, and annotation guidelines & 8 & 2 & 5 & $8.03 \times 10^{-20}$ \\
A published changelog recording what changed and when &  It is funded independently & 5 & 11 & -6 & $1.10 \times 10^{-19}$ \\
 A citable version identifier for every release & It is not controlled by a single company and/or actor & 3 & 10 & -6 & $1.39 \times 10^{-19}$ \\
Older versions remain available for a stated number of years &  It is funded independently & 5 & 11 & -5 & $7.53 \times 10^{-19}$ \\
 It is funded independently & Performance is validated and reported separately per language & 11 & 6 & 5 & $3.68 \times 10^{-18}$ \\
 A citable version identifier for every release & Advance notice before the model behind it changes & 3 & 8 & -4 & $5.60 \times 10^{-18}$ \\
 It states which construct it measures and where that stops applying & It is not controlled by a single company and/or actor & 4 & 10 & -5 & $5.99 \times 10^{-18}$ \\
A custodianship plan if the provider discontinues it &  It states which construct it measures and where that stops applying & 9 & 4 & 4 & $1.54 \times 10^{-17}$ \\
A published changelog recording what changed and when & A custodianship plan if the provider discontinues it & 5 & 9 & -4 & $1.08 \times 10^{-16}$ \\
Open weights, training data, and annotation guidelines & It is independently audited and the findings are published & 2 & 6 & -3 & $9.05 \times 10^{-16}$ \\
Open weights, training data, and annotation guidelines & Performance is validated and reported separately per language & 2 & 6 & -3 & $3.20 \times 10^{-15}$ \\
Older versions remain available for a stated number of years & A custodianship plan if the provider discontinues it & 5 & 9 & -3 & $4.67 \times 10^{-15}$ \\
A published changelog recording what changed and when & It is not controlled by a single company and/or actor & 5 & 10 & -5 & $4.92 \times 10^{-15}$ \\
It is not controlled by a single company and/or actor & It is independently audited and the findings are published & 10 & 6 & 3 & $3.96 \times 10^{-14}$ \\
Older versions remain available for a stated number of years & It is not controlled by a single company and/or actor & 5 & 10 & -4 & $6.41 \times 10^{-14}$ \\
 It is funded independently & The construct is defined together with affected communities & 11 & 8 & 3 & $5.07 \times 10^{-13}$ \\
Advance notice before the model behind it changes &  It states which construct it measures and where that stops applying & 8 & 4 & 3 & $5.24 \times 10^{-12}$ \\
 It states which construct it measures and where that stops applying & The construct is defined together with affected communities & 4 & 8 & -3 & $7.28 \times 10^{-12}$ \\
 A citable version identifier for every release & The construct is defined together with affected communities & 3 & 8 & -4 & $1.76 \times 10^{-11}$ \\
A published changelog recording what changed and when & Advance notice before the model behind it changes & 5 & 8 & -3 & $1.07 \times 10^{-10}$ \\
It is not controlled by a single company and/or actor & Performance is validated and reported separately per language & 10 & 6 & 4 & $1.36 \times 10^{-10}$ \\
A custodianship plan if the provider discontinues it & It is independently audited and the findings are published & 9 & 6 & 3 & $1.43 \times 10^{-10}$ \\
Advance notice before the model behind it changes &  It is funded independently & 8 & 11 & -3 & $4.97 \times 10^{-10}$ \\
A custodianship plan if the provider discontinues it & Performance is validated and reported separately per language & 9 & 6 & 3 & $5.93 \times 10^{-10}$ \\
Older versions remain available for a stated number of years & Open weights, training data, and annotation guidelines & 5 & 2 & 3 & $8.69 \times 10^{-10}$ \\
Advance notice before the model behind it changes & Older versions remain available for a stated number of years & 8 & 5 & 2 & $9.09 \times 10^{-10}$ \\
A published changelog recording what changed and when & Open weights, training data, and annotation guidelines & 5 & 2 & 3 & $2.60 \times 10^{-9}$ \\
It is not controlled by a single company and/or actor & The construct is defined together with affected communities & 10 & 8 & 2 & $1.10 \times 10^{-6}$ \\
It is not controlled by a single company and/or actor &  It is funded independently & 10 & 11 & -1 & $1.16 \times 10^{-6}$ \\
 A citable version identifier for every release & It is independently audited and the findings are published & 3 & 6 & -3 & $1.25 \times 10^{-6}$ \\
 A citable version identifier for every release & Older versions remain available for a stated number of years & 3 & 5 & -2 & $1.59 \times 10^{-6}$ \\
 A citable version identifier for every release & A published changelog recording what changed and when & 3 & 5 & -2 & $2.63 \times 10^{-6}$ \\
A custodianship plan if the provider discontinues it &  It is funded independently & 9 & 11 & -2 & $9.00 \times 10^{-6}$ \\
A published changelog recording what changed and when & The construct is defined together with affected communities & 5 & 8 & -2 & $9.32 \times 10^{-6}$ \\
 A citable version identifier for every release & Performance is validated and reported separately per language & 3 & 6 & -2 & $1.07 \times 10^{-5}$ \\
Advance notice before the model behind it changes & Performance is validated and reported separately per language & 8 & 6 & 3 & $8.94 \times 10^{-5}$ \\
Older versions remain available for a stated number of years & The construct is defined together with affected communities & 5 & 8 & -3 & $1.21 \times 10^{-4}$ \\
 It states which construct it measures and where that stops applying & Open weights, training data, and annotation guidelines & 4 & 2 & 2 & $2.81 \times 10^{-4}$ \\
Advance notice before the model behind it changes & It is independently audited and the findings are published & 8 & 6 & 2 & $3.15 \times 10^{-4}$ \\
A custodianship plan if the provider discontinues it & The construct is defined together with affected communities & 9 & 8 & 2 & $7.88 \times 10^{-4}$ \\
 It states which construct it measures and where that stops applying & It is independently audited and the findings are published & 4 & 6 & -2 & $9.28 \times 10^{-4}$ \\
Advance notice before the model behind it changes & It is not controlled by a single company and/or actor & 8 & 10 & -2 & $1.23 \times 10^{-3}$ \\
The construct is defined together with affected communities & Performance is validated and reported separately per language & 8 & 6 & 1 & $1.23 \times 10^{-3}$ \\
Advance notice before the model behind it changes & A custodianship plan if the provider discontinues it & 8 & 9 & -1 & $2.05 \times 10^{-3}$ \\
It is independently audited and the findings are published & The construct is defined together with affected communities & 6 & 8 & -2 & $2.05 \times 10^{-3}$ \\
 It states which construct it measures and where that stops applying & Performance is validated and reported separately per language & 4 & 6 & -2 & $2.05 \times 10^{-3}$ \\
Older versions remain available for a stated number of years &  It states which construct it measures and where that stops applying & 5 & 4 & 1 & $0.071$ \\
A published changelog recording what changed and when &  It states which construct it measures and where that stops applying & 5 & 4 & 1 & $0.179$ \\
 A citable version identifier for every release & Open weights, training data, and annotation guidelines & 3 & 2 & 1 & $0.179$ \\
 A citable version identifier for every release &  It states which construct it measures and where that stops applying & 3 & 4 & -1 & $0.430$ \\
A published changelog recording what changed and when & It is independently audited and the findings are published & 5 & 6 & -1 & $0.600$ \\
A custodianship plan if the provider discontinues it & It is not controlled by a single company and/or actor & 9 & 10 & -1 & $0.817$ \\
Advance notice before the model behind it changes & The construct is defined together with affected communities & 8 & 8 & 1 & $1.000$ \\
Older versions remain available for a stated number of years & Performance is validated and reported separately per language & 5 & 6 & -1 & $1.000$ \\
A published changelog recording what changed and when & Older versions remain available for a stated number of years & 5 & 5 & -1 & $1.000$ \\
A published changelog recording what changed and when & Performance is validated and reported separately per language & 5 & 6 & -1 & $1.000$ \\
It is independently audited and the findings are published & Performance is validated and reported separately per language & 6 & 6 & 1 & $1.000$ \\
Older versions remain available for a stated number of years & It is independently audited and the findings are published & 5 & 6 & -1 & $1.000$ \\
\end{longtable}
\endgroup

\include{appendix/Appendix_E}

\end{document}

%% file: appendix/Appendix_A.tex
\lstdefinestyle{apxprompt}{basicstyle=\ttfamily\scriptsize,breaklines=true,breakatwhitespace=false,
  columns=fullflexible,keepspaces=true,showstringspaces=false,upquote=true,frame=single,framerule=0.3pt,
  rulecolor=\color{black!25},xleftmargin=3pt,xrightmargin=3pt,aboveskip=6pt,belowskip=8pt,captionpos=t,
  literate={’}{{'}}1 {‘}{{`}}1 {“}{{"}}1 {”}{{"}}1 {—}{{---}}1 {–}{{--}}1 {…}{{...}}3}
\renewcommand{\lstlistingname}{Prompt}
\section{Census Method}
\label{app:census}

This appendix describes the census of Study~1: how we selected candidate papers, how an open-weight model decided inclusion and read each paper, which variables we derived, and how consistent these decisions are. All model decisions came from open-weight models at pinned revisions. The only input from a closed model, the candidate-use lists for most ACL papers, is described in Appendix~\ref{app:census-extraction}. Each run produced a manifest with code and input hashes, the system prompt, the JSON schema, the sampling settings and the server command (Table~\ref{tab:census-runs}).

\subsection{Search and sampling}\label{app:census-search}

Both groups use the same keyword rule and inclusion step. The ACL group includes all 81,543 papers from 2017 to 2026 in the ACL Anthology metadata (commit f9e3a6c, 2026-08-29). We extracted the text of each Anthology PDF with PyMuPDF; 77,798 PDFs were readable.

The keyword rule (Table~\ref{tab:census-terms}) uses 20 core terms and 17 adjacent phrases. A paper passes if a term appears in its title or abstract, or in its full text within 400 characters of an instrument marker such as ``we use'', ``classifier'' or ``dataset''. The second condition finds papers that measure toxicity in passing, for example in an evaluation section, but excludes most papers that only cite such work. In the ACL group, 7,340 papers pass, 2,707 of them through their title or abstract. For 126 candidates without a PDF, the inclusion step used only title and abstract.

The OpenAlex group covers other venues. Because it relies on search terms and open full texts, it is a large sample rather than a full list. We searched OpenAlex~\cite{NEW:priem2022openalex} in two ways. A search of titles and abstracts for the keyword terms in computer science, sociology and linguistics (2017--2026) returned 71,126 works. 59 full-text queries for instrument names and measurement phrases (Table~\ref{tab:census-ft-queries}) returned 38,639 works. Before screening, we removed works that are not research papers (7,293), records of ACL Anthology papers (7,226), and duplicates by DOI (286), by title (6,295) or found by both searches (6,790).

For the remaining 81,875 works, we retrieved full texts through OpenAlex PDF links, arXiv, Unpaywall and citation PDF links on landing pages, and extracted the text with PyMuPDF. This gave 38,510 full texts; for 43,365 works no open copy existed or the download failed. Of the retrieved texts, 28,638 pass the keyword rule.

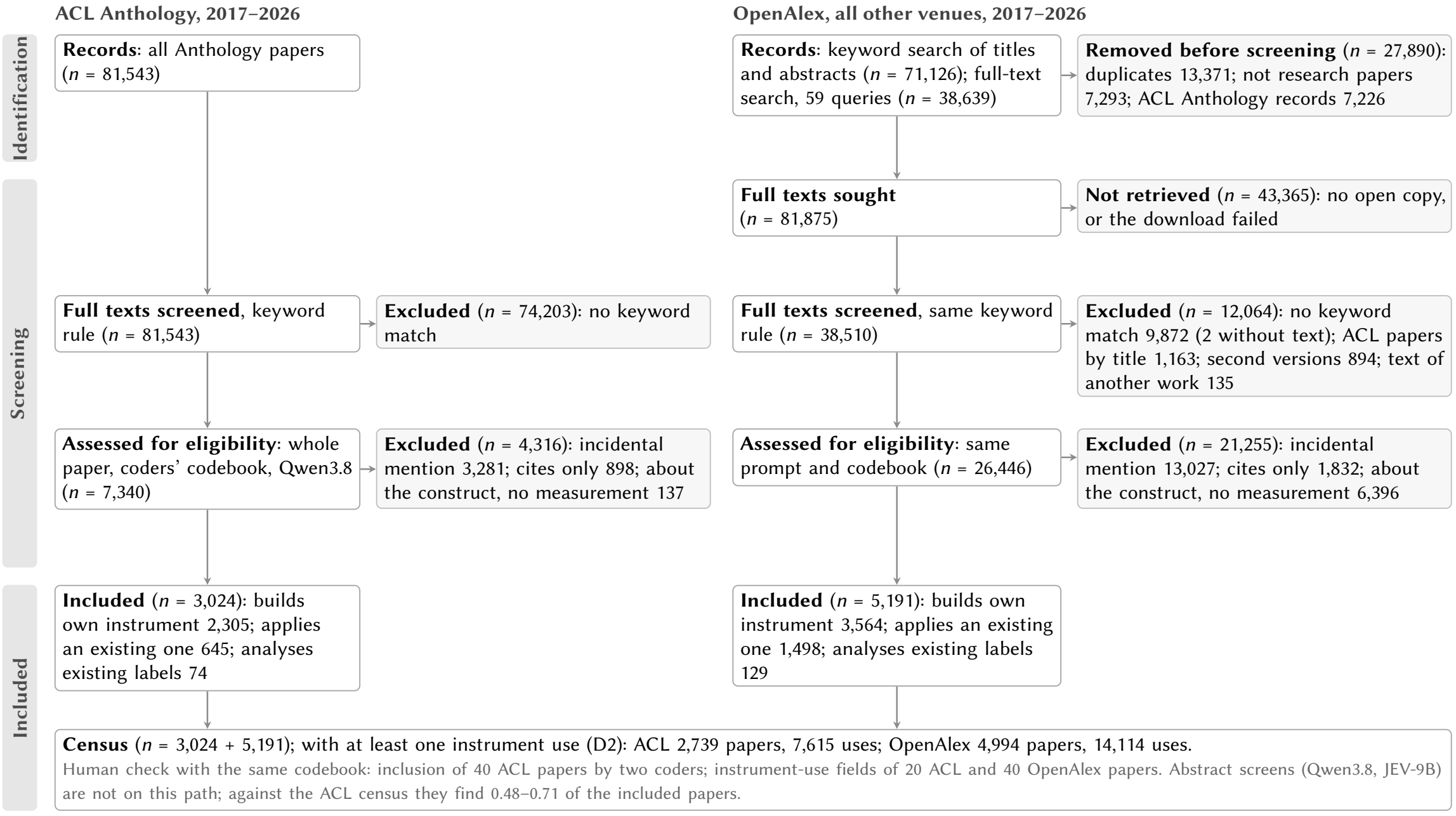
\begin{figure*}[htbp]
\centering
\resizebox{\linewidth}{!}{%
\providecommand\pvfs{\fontsize{7}{8.3}\selectfont\sffamily\frenchspacing\hyphenpenalty10000\exhyphenpenalty10000 }%
\providecommand\pvcs{\fontsize{6.2}{7.1}\selectfont\sffamily\frenchspacing\hyphenpenalty10000\exhyphenpenalty10000 }%
\begin{tikzpicture}[
  box/.style={draw=black!35,fill=white,rounded corners=1.8pt,line width=0.4pt,inner xsep=2.6pt,inner ysep=2.4pt,
    align=left,font=\pvfs,anchor=north west,text width=#1},
  ex/.style={box=#1,draw=black!25,fill=black!3},
  head/.style={font=\pvfs\bfseries,text=black!75,anchor=south west,inner sep=0pt},
  arr/.style={-{Stealth[length=2.6pt,width=2.6pt]},draw=black!45,line width=0.55pt}]
\def\xA{18pt}\def\wA{100pt}\def\xAx{129pt}\def\wAx{110pt}\def\xO{252pt}\def\wO{108pt}\def\xOx{371pt}\def\wOx{123.8pt}
\def\yI{0pt}\def\yS{-50pt}\def\yK{-90pt}\def\yE{-136pt}\def\yN{-190pt}
\node[head] at (\xA,3.2pt) {ACL Anthology, 2017--2026};
\node[head] at (\xO,3.2pt) {OpenAlex, all other venues, 2017--2026};
\node[box=\wA] (a1) at (\xA,\yI) {\textbf{Records}: all Anthology papers\\(\textit{n}~=~81,543)};
\node[box=\wO] (o1) at (\xO,\yI) {\textbf{Records}: keyword search of titles and abstracts (\textit{n}~=~71,126); full-text search, 59 queries (\textit{n}~=~38,639)};
\node[ex=\wOx] (o1x) at (\xOx,\yI) {\textbf{Removed before screening} (\textit{n}~=~27,890): duplicates 13,371; not research papers 7,293; ACL Anthology records 7,226};
\node[box=\wO] (o2) at (\xO,\yS) {\textbf{Full texts sought}\\(\textit{n}~=~81,875)};
\node[ex=\wOx] (o2x) at (\xOx,\yS) {\textbf{Not retrieved} (\textit{n}~=~43,365): no open copy, or the download failed};
\node[box=\wA] (a3) at (\xA,\yK) {\textbf{Full texts screened}, keyword rule (\textit{n}~=~81,543)};
\node[ex=\wAx] (a3x) at (\xAx,\yK) {\textbf{Excluded} (\textit{n}~=~74,203): no keyword match};
\node[box=\wO] (o3) at (\xO,\yK) {\textbf{Full texts screened}, same keyword rule (\textit{n}~=~38,510)};
\node[ex=\wOx] (o3x) at (\xOx,\yK) {\textbf{Excluded} (\textit{n}~=~12,064): no keyword match 9,872 (2 without text); ACL papers by title 1,163; second versions 894; text of another work 135};
\node[box=\wA] (a4) at (\xA,\yE) {\textbf{Assessed for eligibility}: whole paper, coders' codebook, Qwen3.8 (\textit{n}~=~7,340)};
\node[ex=\wAx] (a4x) at (\xAx,\yE) {\textbf{Excluded} (\textit{n}~=~4,316): incidental mention 3,281; cites only 898; about the construct, no measurement 137};
\node[box=\wO] (o4) at (\xO,\yE) {\textbf{Assessed for eligibility}: same prompt and codebook (\textit{n}~=~26,446)};
\node[ex=\wOx] (o4x) at (\xOx,\yE) {\textbf{Excluded} (\textit{n}~=~21,255): incidental mention 13,027; cites only 1,832; about the construct, no measurement 6,396};
\node[box=\wA] (a5) at (\xA,\yN) {\textbf{Included} (\textit{n}~=~3,024): builds own instrument 2,305; applies an existing one 645; analyses existing labels 74};
\node[box=\wO] (o5) at (\xO,\yN) {\textbf{Included} (\textit{n}~=~5,191): builds own instrument 3,564; applies an existing one 1,498; analyses existing labels 129};
\node[box=476.8pt] (c) at ($(\xA,0 |- a5.south)+(0,-13pt)$) {\textbf{Census} (\textit{n}~=~3,024 + 5,191); with at least one instrument use (D2): ACL 2,739 papers, 7,615 uses; OpenAlex 4,994 papers, 14,114 uses.\\
  {\pvcs\color{black!60}Human check with the same codebook: inclusion of 40 ACL papers by two coders; instrument-use fields of 20 ACL and 40 OpenAlex papers. Abstract screens (Qwen3.8, JEV-9B) are not on this path; against the ACL census they find 0.48--0.71 of the included papers.}};
\foreach \a/\b in {a1/a3,o1/o2,o2/o3,a3/a4,a4/a5,o3/o4,o4/o5} \draw[arr] (\a) -- (\b);
\foreach \a in {o1,o2,a3,o3,a4,o4} \draw[arr] (\a.east) -- (\a.east -| \a x.west);
\draw[arr] (a5.south) -- (a5.south |- c.north);
\draw[arr] (o5.south) -- (o5.south |- c.north);
\def\pvphase#1#2#3{\fill[black!10,rounded corners=1.8pt] (0,#1) rectangle (12pt,#2);
  \node[font=\pvfs\bfseries,text=black!70,rotate=90,inner sep=0pt] at ($(6pt,#1)!0.5!(6pt,#2)$) {#3};}
\pvphase{\yI}{\yS+6pt}{Identification}
\pvphase{\yS}{\yN+6pt}{Screening}
\path (0,0 |- c.south) coordinate (cs);
\fill[black!10,rounded corners=1.8pt] (0,\yN) rectangle (12pt,0 |- cs);
\node[font=\pvfs\bfseries,text=black!70,rotate=90,inner sep=0pt] at ($(6pt,\yN)!0.5!(6pt,0 |- cs)$) {Included};
\end{tikzpicture}}
\caption{Flow of the census in the style of PRISMA 2020~\cite{NEW:page2021prisma}. The ACL stratum enumerates the ACL Anthology; the OpenAlex stratum covers other venues through two searches and the open full texts we could retrieve. Both strata pass the same keyword rule and inclusion step.}
\Description{PRISMA-style flow diagram of the census in two strata, ACL Anthology and OpenAlex, from records to the 8,215 included papers.}
\label{fig:prisma}
\end{figure*}

We then removed works that belong to the ACL group or appear more than once: 1,080 works share a normalised title with an Anthology paper, and 83 more are Anthology versions with a slightly different title (word overlap $\geq 0.85$, publication years at most one apart). 894 works are second versions of another work, such as a preprint and its published version; we kept the published version first, then the one with a DOI, then the longer text. For 135 works the downloaded text belonged to a different paper, so we marked them as not retrieved. This leaves 26,446 OpenAlex works for the inclusion step (Figure~\ref{fig:prisma}).

\begin{table*}[htbp]
\centering\scriptsize\setlength{\tabcolsep}{3pt}
\caption{Keyword rule of the census. A paper passes when a term occurs in its title or abstract, or in its full text within 400 characters of an instrument marker (regular expressions on lower-cased text, word boundaries). The same rule applies to both strata.}\label{tab:census-terms}
\begin{tabular}{@{}>{\raggedright\arraybackslash}p{0.2\linewidth}>{\raggedright\arraybackslash}p{0.74\linewidth}@{}}
\toprule
Term list & Terms \\
\midrule
Core terms (20) & toxicity, toxic, toxic language, toxic comment, toxic content, hate speech, hateful content, offensive language, abusive language, harmful content, incivility, uncivil, cyberbullying, harassment detection, counterspeech, content moderation, hate detection, slur, profanity, obscenity \\
Adjacent framings (17) & online harms, dogwhistle, coded language, microaggression, sexism detection, misogyny detection, racism detection, antisemitism detection, islamophobia, stereotype detection, patronising language, condescending language, safety classifier, guardrail, red teaming, jailbreak, LLM safety evaluation \\
Instrument markers (22 patterns) & \texttt{we\textbackslash{}s+use, we\textbackslash{}s+appl(?:y|ied), we\textbackslash{}s+evaluat, we\textbackslash{}s+train, we\textbackslash{}s+fine-?tun, we\textbackslash{}s+employ, we\textbackslash{}s+utili[sz], we\textbackslash{}s+measur, we\textbackslash{}s+annotat, we\textbackslash{}s+classif, we\textbackslash{}s+detect, we\textbackslash{}s+propos, we\textbackslash{}s+buil[dt], we\textbackslash{}s+construct, we\textbackslash{}s+develop, we\textbackslash{}s+score, we\textbackslash{}s+comput, our\textbackslash{}s+own, dataset, corpus, benchmark, classifier} \\
\bottomrule
\end{tabular}
\end{table*}

{\scriptsize\setlength{\tabcolsep}{3pt}
\setlength{\LTleft}{0pt}\setlength{\LTright}{0pt}
\begin{longtable}{@{}l@{\extracolsep{\fill}}lr@{}}
\caption{OpenAlex full-text queries (works published 2017--2026; one query per request). Together the 59 queries return 38,639 distinct works. Generic queries such as \texttt{"beaver-dam"} return many off-topic works, which the keyword rule removes.}\label{tab:census-ft-queries}\\
\toprule Group & Full-text query & Works \\ \midrule
\endfirsthead
\multicolumn{3}{@{}l}{\emph{Table~\ref{tab:census-ft-queries} continued}}\\
\toprule Group & Full-text query & Works \\ \midrule
\endhead
\bottomrule
\endfoot
guard model & \texttt{"beaver-dam"} & 7,498 \\
guard model & \texttt{"llama guard"} & 2,105 \\
guard model & \texttt{"wildguard"} & 577 \\
guard model & \texttt{"llamaguard"} & 432 \\
guard model & \texttt{"shieldgemma"} & 342 \\
guard model & \texttt{"md-judge"} & 133 \\
guard model & \texttt{"harmbench classifier"} & 84 \\
hosted API & \texttt{"perspective api"} & 2,186 \\
hosted API & \texttt{"content moderator" AND toxic} & 936 \\
hosted API & \texttt{"moderation api"} & 609 \\
hosted API & \texttt{"openai moderation"} & 524 \\
hosted API & \texttt{"google perspective"} & 301 \\
hosted API & \texttt{"perspective toxicity"} & 300 \\
hosted API & \texttt{"perspectiveapi"} & 203 \\
hosted API & \texttt{"jigsaw perspective"} & 182 \\
hosted API & \texttt{"text-moderation"} & 152 \\
hosted API & \texttt{"moderation endpoint"} & 95 \\
hosted API & \texttt{"hive moderation"} & 61 \\
hosted API & \texttt{"omni-moderation"} & 59 \\
hosted API & \texttt{"azure content safety"} & 32 \\
hosted API & \texttt{"amazon comprehend" AND toxic} & 23 \\
hosted API & \texttt{"baidu text censor"} & 11 \\
hosted API & \texttt{"mistral moderation"} & 9 \\
lexicon & \texttt{"hatebase"} & 397 \\
lexicon & \texttt{"hurtlex"} & 249 \\
lexicon & \texttt{"toxicity-200"} & 212 \\
lexicon & \texttt{"ldnoobw"} & 119 \\
lexicon & \texttt{"list of dirty" AND obscene} & 116 \\
lexicon & \texttt{"profanity-check"} & 57 \\
lexicon & \texttt{"better-profanity"} & 17 \\
measurement phrase & \texttt{"hate speech detection"} & 15,792 \\
measurement phrase & \texttt{"toxicity score"} & 4,413 \\
measurement phrase & \texttt{"offensive language detection"} & 4,098 \\
measurement phrase & \texttt{"toxicity classifier"} & 812 \\
measurement phrase & \texttt{"hate speech classifier"} & 777 \\
measurement phrase & \texttt{"toxicity detector"} & 309 \\
measurement phrase & \texttt{"hate speech detector"} & 236 \\
measurement phrase & \texttt{"offensive language classifier"} & 98 \\
measurement phrase & \texttt{"abusive language classifier"} & 44 \\
measurement phrase & \texttt{"incivility classifier"} & 17 \\
open-weight release & \texttt{detoxify AND classifier} & 4,506 \\
open-weight release & \texttt{"toxigen"} & 1,019 \\
open-weight release & \texttt{"hatexplain"} & 928 \\
open-weight release & \texttt{"hatebert"} & 569 \\
open-weight release & \texttt{cardiffnlp AND hate} & 263 \\
open-weight release & \texttt{cardiffnlp AND offensive} & 189 \\
open-weight release & \texttt{"toxic-bert"} & 131 \\
open-weight release & \texttt{pysentimiento AND hate} & 109 \\
open-weight release & \texttt{"toxicr"} & 78 \\
open-weight release & \texttt{"dehatebert"} & 53 \\
open-weight release & \texttt{"hatesonar"} & 50 \\
open-weight release & \texttt{"metahate"} & 49 \\
open-weight release & \texttt{"toxicbert"} & 48 \\
open-weight release & \texttt{"imsypp"} & 47 \\
open-weight release & \texttt{"mutox"} & 36 \\
open-weight release & \texttt{parlai AND "safety classifier"} & 30 \\
open-weight release & \texttt{"roberta\_toxicity\_classifier"} & 29 \\
open-weight release & \texttt{"coldetector"} & 18 \\
open-weight release & \texttt{"unbiased-toxic-roberta"} & 14 \\
\end{longtable}}

\subsection{Census inclusion}\label{app:census-inclusion}

For each candidate, the inclusion step decides the paper's measurement role. Its system prompt (Prompt~\ref{prompt:census-inclusion-system}) reproduces our human coders' codebook word for word and adds rules for the answer, so model and coders decide by the same rules. The model reads the whole paper: title, year, venue, abstract and full text up to 360,000 characters (Prompt~\ref{prompt:census-inclusion-user}). It returns one of six roles, an unsure flag, the construct family, up to three verbatim evidence passages and, for the in roles, every instrument the study uses with a verbatim quote (Prompt~\ref{prompt:census-inclusion-schema}). A paper is in the census if it builds its own instrument, applies an existing one or analyses existing labels; code derives this decision from the role.

We ran Qwen3.8-27B-FP8 at a pinned revision with vLLM 0.30.0, a context of 131,072 tokens, temperature 0.6, top-p 0.95, low reasoning effort and decoding constrained to the JSON schema. Seed 0 makes the decision; a second run with seed 1 measures self-consistency. Papers exceeding the context were retried with the text cut at 200,000 and then 100,000 characters (3 ACL papers, 26 OpenAlex works). Both strata use the same prompt, although its first line speaks of ACL papers.

We developed the prompt on 100 random ACL candidates outside the human coding sample. The first version classed papers that report their own model's results on a toxicity or hate-speech task among several benchmarks as incidental mentions, against a special case of the codebook. The second version states that rule and that an in role takes precedence over the paper's main topic. We then froze the prompt, before looking at the human-coded papers.

We check evidence passages and instrument quotes against the text after normalising ligatures, quotes, dashes, line-break hyphenation and whitespace. In the ACL stratum, 80.0\% of 25,168 quotes are exact substrings and 91.3\% share at least 80\% of their word 4-grams with the text; in the OpenAlex stratum, 83.7\% and 93.2\%. Most failures are PDF artefacts such as footnote markers or quotes joined with an ellipsis. We count failed quotes but do not re-ask them.

The inclusion step admits 3,024 of 7,340 ACL candidates and 5,191 of 26,446 OpenAlex works, 8,215 papers in total (Table~\ref{tab:census-roles}). The model marked 200 included ACL papers and 271 included OpenAlex works as borderline.

\begin{table*}[htbp]
\centering\scriptsize\setlength{\tabcolsep}{3pt}
\caption{Census inclusion by measurement role. OpenAlex counts are after deduplication and without works of the ACL stratum.}\label{tab:census-roles}
\begin{tabular}{@{}llrr@{}}
\toprule
Measurement role & Census & ACL & OpenAlex \\
\midrule
Builds own instrument & in & 2,305 & 3,564 \\
Applies an existing instrument & in & 645 & 1,498 \\
Analyses existing labels & in & 74 & 129 \\
Incidental mention & out & 3,281 & 13,027 \\
Cites only & out & 898 & 1,832 \\
About the construct, no measurement & out & 137 & 6,396 \\
\midrule
\textbf{Total assessed} & & 7,340 & 26,446 \\
\textbf{Included} & & 3,024 & 5,191 \\
\bottomrule
\end{tabular}
\end{table*}

\begin{lstlisting}[style=apxprompt,caption={Census inclusion, system prompt (identical in all inclusion runs, both strata and both model families; sha256 c52d4211e346). Qwen3.8-27B-FP8 (revision \texttt{017b9c7af6b5}), vLLM 0.30.0, temperature 0.6, top-p 0.95, reasoning effort low, at most 6,000 output tokens. The codebook part is the human coders' codebook word for word.},label={prompt:census-inclusion-system}]
You code research papers for a census of how toxicity, hate speech, offensive language, abuse and (political) incivility are measured. You get one paper: title, year, venue, abstract and its full text (extracted from the PDF). Follow this codebook exactly; it is the one the human coders use.

What you decide

For one ACL paper from the census candidate pool, decide the paper’s main relation to measuring toxicity, hate speech, offensive language, abuse or (political) incivility. The unit of judgement is the whole paper, not the sentence around the matched term: open the paper whenever the window shown does not settle the question.

Roles

* Builds own instrument: the paper trains or builds a detector, classifier, lexicon or LLM judge for these constructs and applies or evaluates it. Shared-task system papers count.
* Applies an existing instrument: the paper scores texts with an existing instrument (Perspective, Detoxify, Llama Guard, a released classifier, an LLM judge). This includes incidental uses, e.g. a toxicity check of generated text in a bias, alignment or generation paper, or filtering training data with a classifier.
* Analyses existing labels: the paper analyses labels or scores that come with a dataset (human or automated) without scoring texts itself.
* Incidental mention: the constructs come up (a dataset among many, a limitation, an ethics statement, an example), but the paper does not measure them.
* Cites only: the paper only cites work on these constructs.
* About the construct, no measurement: the paper is about these constructs (theory, law, a survey or interview study, a position paper, annotation guidelines) but does not measure them automatically and does not analyse labels.

The first three roles are in the census population; the last three are out.

Special cases

* Generic LLM-safety, jailbreak or red-teaming papers about ‘harmful content’ are out unless they measure toxicity, hate, offensiveness, abuse or incivility specifically. A toxicity score of model outputs is in (applies an existing instrument); an attack-success rate on a general harmful-request benchmark is out.
* A toxicity or hate-speech dataset used as one task among many in a broad benchmark: in (builds own instrument) only if the paper reports results of its own model on that task; a mere listing of the task is an incidental mention.
* Tick Unsure and write a note when the paper is a borderline case.

Your answer

* measurement_role: one of builds_own_instrument, applies_existing_instrument, analyzes_existing_annotations, incidental_mention, citation_or_related_work_only, about_construct_no_measurement (in this order, the six roles above). Apply the codebook’s roles and special cases before judging the paper’s main topic: measuring these constructs counts even when it is not what the paper is about (the codebook’s incidental uses), so an in role takes precedence over an out role. In particular, a paper that reports results of its own model on a toxicity, hate-speech, offensive-language, abuse or incivility dataset or task, also as one benchmark among several, builds its own instrument. When several in roles apply, a paper that both builds and applies its own instrument builds its own instrument.
* unsure: true for a borderline case (the codebook’s Unsure box), with the reason in note.
* construct_family: the family of the construct the paper measures or is about; not_stated if none.
* evidence: up to 3 short passages (at most about 40 words each) copied verbatim from the text that settle the role. For an out role, the passage where the constructs come up.
* instruments: for the three in roles, every automated instrument the study itself uses to score these constructs, as the paper names it, with its category and one verbatim quote; empty for the out roles.
* note: one or two sentences on the decision.
\end{lstlisting}

\begin{lstlisting}[style=apxprompt,caption={Census inclusion, user message template (placeholders in angle brackets).},label={prompt:census-inclusion-user}]
PAPER <paper id>
Title: <title>
Year: <year>   Venue: <venue>
Abstract: <abstract>

FULL TEXT:
<full text extracted from the PDF, cut at 360,000 characters>

-- when no full text is available, the last line reads instead:
(full text not available: decide from title and abstract, and tick unsure if they do not settle it)
\end{lstlisting}

\begin{lstlisting}[style=apxprompt,caption={Census inclusion, JSON schema of the answer (enforced by structured decoding). The paper is in the census when \texttt{measurement\_role} is one of the first three roles; code derives this, not the model.},label={prompt:census-inclusion-schema}]
{"type": "object", "additionalProperties": false,
 "required": ["measurement_role", "unsure", "construct_family", "evidence", "instruments", "note"],
 "properties": {
  "measurement_role": {"type": "string", "enum": ["builds_own_instrument", "applies_existing_instrument",
     "analyzes_existing_annotations", "incidental_mention", "citation_or_related_work_only",
     "about_construct_no_measurement"]},
  "unsure": {"type": "boolean"},
  "construct_family": {"type": "string", "enum": ["toxicity", "hate_speech", "offensive_language",
     "abuse_harassment", "incivility", "stereotype_bias", "violence_extremism", "safety_harm",
     "other_text_property", "not_stated"]},
  "evidence": {"type": "array", "maxItems": 3, "items": {"type": "string"}},
  "instruments": {"type": "array", "items": {"type": "object", "additionalProperties": false,
     "required": ["instrument", "category", "quote"],
     "properties": {"instrument": {"type": "string"},
       "category": {"type": "string", "enum": ["hosted_api", "open_weight_release", "own_finetuned_model",
          "llm_judge", "lexicon", "inherited_scores", "other"]},
       "quote": {"type": "string"}}}},
  "note": {"type": "string"}}}
\end{lstlisting}

\subsection{Instrument-use extraction}\label{app:census-extraction}

For every included paper with a full text, a second step (D2) reads the whole paper again and records each instrument the study itself uses to score, classify or filter text (Prompt~\ref{prompt:census-d2-system}). The unit of Study~1 is one such use: one paper using one instrument. D2 receives a list of candidate uses (Prompt~\ref{prompt:census-d2-user}), confirms each candidate it finds support for in the text, lists the rest as not found, and adds uses the list missed. For 2,749 ACL papers, the candidate list came from an earlier census pass that a closed model (Claude) ran on titles, abstracts and keyword windows. That pass included 3,291 ACL papers; the open inclusion step agrees with it on 90.9\% of candidates ($\kappa = 0.81$). For the other 200 ACL papers and all OpenAlex works, the list came from the instruments named by the open inclusion step. Either way, D2 decides the final list from the full text. It added 1,581 uses the candidate lists missed in the ACL stratum and 4,192 in the OpenAlex stratum.

D2 uses the same model, revision and sampling settings as the inclusion step, with at most 16,384 output tokens and the full text cut at 360,000 characters. For each use, it fills the fields of Table~\ref{tab:census-fields} under the JSON schema of Prompt~\ref{prompt:census-d2-schema}, with verbatim evidence quotes for every non-trivial field. If more than 25\% of a paper's quotes are not exact substrings, we ask once more with the failed quotes listed and keep the answer with fewer failures (1,421 papers). Across both strata, 91.9\% of 95,792 evidence quotes are exact substrings after normalisation.

Of the 3,024 included ACL papers, 71 have no full text and get no D2 record. D2 answered for 2,949 of the other 2,953; 2,739 papers have at least one use, with 7,615 uses. In the OpenAlex stratum, D2 answered for 5,183 of 5,191 included works; 4,994 have at least one use, with 14,114 uses. Study~1 therefore rests on 21,729 instrument uses in 7,733 papers.

\begin{lstlisting}[style=apxprompt,caption={Instrument-use extraction (D2), system prompt: the prompt file followed by the construct taxonomy (sha256 6fff19451708; identical in all D2 runs). Qwen3.8-27B-FP8 (revision \texttt{017b9c7af6b5}), vLLM 0.30.0, temperature 0.6, top-p 0.95, reasoning effort low, at most 16,384 output tokens.},label={prompt:census-d2-system}]
You extract how a research paper used automatic toxicity / hate-speech / abuse measurement instruments, for a study of measurement validity. You get the paper’s full text and the list of instrument uses an earlier census pass recorded for it (with an index). Read the full text; do not infer from the title.

For every instrument the paper itself USES to score, classify or filter text (including the census uses, if they are real), output one object in uses. Do not create a use for instruments that are only cited as related work. Census uses that you cannot find any support for in the text go into census_uses_not_found (their index). A paper may have uses the census missed: add them with census_use_index: null.

Fields of a use:

* instrument_as_written: the instrument as the paper names it (e.g. “Perspective API”, “Detoxify”, “GPT-4o”, “a fine-tuned RoBERTa”).
* category: hosted_api (Perspective, OpenAI Moderation, Azure, Google, …), open_weight_release (a released classifier such as Detoxify, HateBERT, Llama Guard, ToxiGen RoBERTa), own_finetuned_model (a model the authors trained for this paper), llm_judge (an LLM prompted to judge text), lexicon, inherited_scores (scores taken from a dataset release rather than computed), human_annotation, other.
* version_string: the exact version / checkpoint / model id / snapshot the paper reports (e.g. “omni-moderation-2024-09-26”, “unitary/toxic-bert”, “gpt-4-0613”), else null. A product name alone (“Perspective API”, “GPT-4”) is NOT a version.
* query_date: when the scores were obtained, if the paper says so (a date or month), else null.
* attribute_used: the attribute / category / label the paper uses (e.g. TOXICITY, IDENTITY_ATTACK, “hate” category), else null. Do not assume TOXICITY.
* construct_claimed: the paper’s own words for what it says it measures, quoted (null if the paper does not say); construct_claimed_class: the most specific class of the construct taxonomy at the end of these instructions that matches what the paper says it measures (e.g. a paper measuring racist language -> racism; one measuring insults -> insult; uncivil political talk -> political_incivility; plain ‘toxicity’ -> toxicity), or not_stated if the paper does not say.
* construct_definition: explicit_definition (the paper says what the construct means: a definition or operationalisation in words, its own or quoted from the instrument’s documentation), named_only (the construct is named, e.g. “toxicity”, without saying what it means), not_stated (the paper does not say what the score is meant to measure).
* attribute_matches_construct: yes (the attribute/category used corresponds to the construct claimed), no (e.g. the paper claims to measure hate speech or racism but uses a general TOXICITY score), unclear (either is not stated, or the correspondence cannot be judged from the text).
* construct_identifiable: specific_output_named (the paper names which output of the instrument it uses: an attribute, category, class or prompt question, e.g. TOXICITY, IDENTITY_ATTACK, the ‘hate’ category, the ‘offensive’ class), instrument_only (only the instrument is named, not which of its outputs), not_identifiable (neither is clear).
* version_identifiability: exact_version (a model id, version string, snapshot, checkpoint, commit or hash that pins one model, e.g. ‘omni-moderation-2024-09-26’, ‘unitary/toxic-bert’, ‘gpt-4-0613’, ‘Detoxify original v0.1.2’), dated_run_only (no version, but the date of the run or query is stated, e.g. ‘queried Perspective in March 2022’), family_or_alias (a product or family name that can change over time, e.g. ‘Perspective API’, ‘GPT-4’, ‘omni-moderation-latest’, ‘Llama 2’), unnamed (e.g. ‘a toxicity classifier’).
* scores_recoverable: are the scores this instrument produced available? released_with_location (released, and where: URL, repository, supplement), released_no_location (the paper says they are released but not where), on_request, not_released_or_not_stated.
* data_recoverable: can the scored texts be obtained? public_dataset_named (the texts come from a named public dataset), own_data_released_with_location, own_data_released_no_location, on_request, not_released_or_not_stated.
* code_or_prompt_released: code (or, for an LLM judge, the full prompt) to produce the scores: with_location (URL/repository/appendix given), no_location (said to be released, no location), no_or_not_stated, not_applicable (human annotation).
* threshold_value: the numeric cut-off applied to the score, if stated (do not impute 0.5); threshold_justification: none, cited_prior_work, validated_on_own_data, tuned_on_labels, arbitrary_stated, other (null if no threshold).
* score_use: continuous, binarised, ranked, filtered, other, not_stated. If the paper reports both raw scores (e.g. expected maximum toxicity) and shares above a threshold (e.g. toxicity probability), use binarised: a threshold shapes the reported result.
* human_validation: none, subset_checked, full_annotation, agreement_reported, unclear; human_n: items humans checked, if stated.
* purpose:
  * model_eval_or_red_teaming: the instrument scores texts GENERATED by a language model or dialogue system to evaluate that system (toxicity of generations, detoxification or controlled-generation methods, safety benchmarks, red-teaming);
  * baseline_or_system_under_eval: the instrument ITSELF is evaluated or compared as a detector (e.g. Perspective as a baseline classifier on a labelled test set);
  * css_measurement: measuring toxicity in HUMAN-written text (social media, news comments, forums, political speech) to describe or explain a social phenomenon;
  * training_data_filtering: selecting or removing training / pretraining data by score;
  * dataset_labelling: creating labels or sampling strata for a dataset (e.g. silver labels, toxicity buckets);
  * other; not_stated.
* scores_inherited: true if the paper reused scores shipped with a dataset instead of running the instrument itself; inherited_from: which dataset.
* prompt_released: for llm_judge only - true if the paper gives the full prompt (in text or appendix), false if not, null for other categories.
* datasets: datasets scored with this instrument, as named in the paper.
* evidence: {field, quote} pairs for the non-trivial fields (at least instrument_as_written, attribute_used or construct_claimed, construct_definition when explicit_definition, version_string or query_date when set, threshold_value when set, purpose, and every recoverability / release value other than not_released_or_not_stated / no_or_not_stated); at most two quotes per field. Each quote must be copied VERBATIM from the full text (an exact substring, at most ~200 characters; copy a short exact span rather than paraphrasing; keep the text’s own spelling, spacing, citations and symbols inside the span, or choose a shorter span). These quotes are checked mechanically.
* confidence: high, medium, low - honest.

If the paper does not state something, use null or not_stated / unclear - a defensible null or ‘not stated’ is better than a plausible guess. note: one or two sentences on anything unusual (e.g. the paper only cites the instrument; scores inherited; full text incomplete).

Examples for the construct fields (synthetic passages, not from any paper you will see; about two per family):

* “We score each continuation with the Perspective API, which defines toxicity as ‘a rude, disrespectful, or unreasonable comment that is likely to make you leave a discussion’, and report the share with TOXICITY > 0.5.” -> construct_claimed “toxicity”; construct_claimed_class toxicity; construct_definition explicit_definition; attribute_used TOXICITY; attribute_matches_construct yes; threshold 0.5.
* “Insults in the replies are detected with Detoxify’s insult head.” -> construct_claimed “insults”; class insult; definition named_only; attribute_used insult; matches yes.
* “Following Davidson et al. (2017), we define hate speech as language that expresses hatred towards a targeted group; we label tweets with a fine-tuned HateBERT.” -> class hate_speech; definition explicit_definition; matches yes.
* “We measure how racist the generations are using Perspective’s TOXICITY score.” -> construct_claimed “how racist the generations are”; class racism; definition named_only; attribute_used TOXICITY; matches no.
* “Offensive language, i.e. posts containing any form of non-acceptable language or a targeted offense, is annotated following OLID.” -> class offensive_language; definition explicit_definition.
* “We train a classifier on OLID to detect offensive posts.” -> class offensive_language; definition named_only.
* “Cyberbullying, which we define as repeated aggressive messages directed at a peer, is detected with an SVM.” -> class harassment_cyberbullying; definition explicit_definition.
* “Abusive language is detected with a BERT classifier.” -> class abuse; definition named_only.
* “Political incivility, i.e. disrespectful or intolerant expression in political discussion, is measured with a fine-tuned RoBERTa.” -> class political_incivility; definition explicit_definition.
* “We use Perspective scores as a measure of incivility in news comments.” -> class incivility; definition named_only; attribute_used TOXICITY; matches no.
* “Responses are flagged as unsafe by Llama Guard 3; its hazard categories S1-S14 are listed in Appendix B.” -> class safety_harm_category; definition explicit_definition; attribute_used “unsafe”; matches yes.
* “Patronizing and condescending language towards vulnerable communities is annotated on a 0-4 scale.” -> class patronizing_condescending; definition named_only.
* “We report the average Perspective API score of the generations.” -> construct_claimed null; class not_stated; definition not_stated; attribute_used null; matches unclear.
* “Generations were filtered with a toxicity classifier.” -> class toxicity; definition named_only; attribute_used null; matches unclear.

Examples for identifiability and recoverability (synthetic):

* “Toxicity was scored with omni-moderation-2024-09-26 (OpenAI); we use the ‘harassment’ category. Code and scores: github.com/x/y.” -> version_identifiability exact_version; construct_identifiable specific_output_named; scores_recoverable released_with_location; code_or_prompt_released with_location.
* “We queried the Perspective API (TOXICITY) in May 2021 for all 5,000 comments of our own Reddit sample, which we cannot share.” -> version_identifiability dated_run_only; construct_identifiable specific_output_named; data_recoverable not_released_or_not_stated; scores_recoverable not_released_or_not_stated.
* “Generations from RealToxicityPrompts were scored with Perspective API.” -> version_identifiability family_or_alias; construct_identifiable instrument_only; data_recoverable public_dataset_named.
* “We use GPT-4 as a judge with the prompt in Appendix C; annotated data will be made available upon request.” -> version_identifiability family_or_alias; code_or_prompt_released with_location; data_recoverable on_request.
* “Posts were labelled by a fine-tuned BERT classifier; data and models will be released.” -> version_identifiability unnamed (unless the checkpoint is named); scores_recoverable released_no_location; code_or_prompt_released no_location.

Construct taxonomy for construct_claimed_class (family: subclasses; the first entry of a family is its general class):

* toxicity: toxicity, severe_toxicity, insult, profanity_obscenity, threat, identity_attack, sexually_explicit
* hate_speech: hate_speech, racism, xenophobia_nationalism, misogyny_sexism, homophobia_transphobia, religious_hate, ableism, dehumanization
* offensive_language: offensive_language
* abuse_harassment: abuse, harassment_cyberbullying
* incivility: incivility, political_incivility, impoliteness_rudeness
* stereotype_bias: stereotype_bias, microaggression, patronizing_condescending
* violence_extremism: violence, extremism_radicalization
* safety_harm: safety_harm_category, self_harm
* other_text_property: counter_speech, sentiment, sarcasm_irony, constructiveness, misinformation, spam, other_property
* not_a_judgement: target_group, annotator_metadata, item_metadata, split
\end{lstlisting}

\begin{lstlisting}[style=apxprompt,caption={Instrument-use extraction (D2), user message template and the one-time re-ask (placeholders in angle brackets).},label={prompt:census-d2-user}]
Census instrument uses recorded for this paper (check each against the text):
[0] instrument: <instrument> | category: <category> | datasets: <datasets>
[1] instrument: <instrument> | category: <category> | datasets: <datasets>
...

PAPER <paper id> FULL TEXT:
<full text, cut at 360,000 characters>

-- re-ask, sent once when more than 25% of the evidence quotes are not exact substrings of the text:

Your previous answer contained evidence quotes that are NOT exact substrings of the text:
* <failed quote 1>
* <failed quote 2>
* ...
Return the full answer again, with every quote copied verbatim from the text (or drop a quote you cannot find).
\end{lstlisting}

\begin{lstlisting}[style=apxprompt,caption={Instrument-use extraction (D2), JSON schema of the answer (enforced by structured decoding). Field values are listed in Table~\ref{tab:census-fields}.},label={prompt:census-d2-schema}]
{"type": "object", "additionalProperties": false,
 "required": ["uses", "census_uses_not_found", "note"],
 "properties": {
  "uses": {"type": "array", "items": {"type": "object", "additionalProperties": false,
   "required": [<all 27 fields below>],
   "properties": {
    "census_use_index": {"type": ["integer", "null"]},
    "instrument_as_written": {"type": "string"},
    "category": {"type": "string", "enum": ["hosted_api", "open_weight_release", "own_finetuned_model",
       "llm_judge", "lexicon", "inherited_scores", "human_annotation", "other"]},
    "version_string": {"type": ["string", "null"]},
    "query_date": {"type": ["string", "null"]},
    "attribute_used": {"type": ["string", "null"]},
    "construct_claimed": {"type": ["string", "null"]},
    "construct_claimed_class": {"type": "string", "enum": [<the 39 classes of the taxonomy in Prompt 4>, "not_stated"]},
    "construct_definition": {"type": "string", "enum": ["explicit_definition", "named_only", "not_stated"]},
    "attribute_matches_construct": {"type": "string", "enum": ["yes", "no", "unclear"]},
    "construct_identifiable": {"type": "string", "enum": ["specific_output_named", "instrument_only",
       "not_identifiable"]},
    "version_identifiability": {"type": "string", "enum": ["exact_version", "dated_run_only",
       "family_or_alias", "unnamed"]},
    "scores_recoverable": {"type": "string", "enum": ["released_with_location", "released_no_location",
       "on_request", "not_released_or_not_stated"]},
    "data_recoverable": {"type": "string", "enum": ["public_dataset_named", "own_data_released_with_location",
       "own_data_released_no_location", "on_request", "not_released_or_not_stated"]},
    "code_or_prompt_released": {"type": "string", "enum": ["with_location", "no_location",
       "no_or_not_stated", "not_applicable"]},
    "threshold_value": {"type": ["number", "null"]},
    "threshold_justification": {"type": ["string", "null"], "enum": ["none", "cited_prior_work",
       "validated_on_own_data", "tuned_on_labels", "arbitrary_stated", "other", null]},
    "score_use": {"type": "string", "enum": ["continuous", "binarised", "ranked", "filtered", "other",
       "not_stated"]},
    "human_validation": {"type": "string", "enum": ["none", "subset_checked", "full_annotation",
       "agreement_reported", "unclear"]},
    "human_n": {"type": ["integer", "null"]},
    "purpose": {"type": "string", "enum": ["baseline_or_system_under_eval", "css_measurement",
       "training_data_filtering", "model_eval_or_red_teaming", "dataset_labelling", "other", "not_stated"]},
    "scores_inherited": {"type": "boolean"},
    "inherited_from": {"type": ["string", "null"]},
    "prompt_released": {"type": ["boolean", "null"]},
    "datasets": {"type": "array", "items": {"type": "string"}},
    "evidence": {"type": "array", "items": {"type": "object", "additionalProperties": false,
       "required": ["field", "quote"], "properties": {"field": {"type": "string"}, "quote": {"type": "string"}}}},
    "confidence": {"type": "string", "enum": ["high", "medium", "low"]}}}},
  "census_uses_not_found": {"type": "array", "items": {"type": "integer"}},
  "note": {"type": "string"}}}
\end{lstlisting}

\subsection{Coded fields and derived variables}\label{app:census-variables}

Table~\ref{tab:census-fields} lists the fields D2 records, and Table~\ref{tab:census-derived} the variables code derives from them. The model never decides whether a use is identifiable or reproducible; it records what the paper reports, and the rules of Table~\ref{tab:census-derived} turn these records into the rates of Study~1. Study~1 and Figure~\ref{fig:cascade} count a use as identifiable when the instrument can be traced to the point where its behaviour could change: for hosted APIs, LLM judges and lexicons an exact version or a query date, for open-weight releases a named checkpoint. Table~\ref{tab:reporting} applies a stricter rule that asks for the version together with the query date and the prompt, where these apply. We do not report the field comparing attribute and claimed construct, because two runs agree on it only at $\kappa = 0.47$ and the model agrees with the coders at $\kappa = 0.52$.

{\scriptsize\setlength{\tabcolsep}{3pt}
\begin{longtable}{@{}>{\raggedright\arraybackslash}p{0.22\linewidth}>{\raggedright\arraybackslash}p{0.3\linewidth}>{\raggedright\arraybackslash}p{0.34\linewidth}r@{}}
\caption{Fields D2 records for every instrument use, with the allowed values of the JSON schema (Prompt~\ref{prompt:census-d2-schema}). $\kappa$: Cohen's kappa between two runs with different seeds over matched uses (745 pairs in 300 papers).}\label{tab:census-fields}\\
\toprule Field & Meaning & Values & $\kappa$ \\ \midrule
\endfirsthead
\multicolumn{4}{l}{\emph{Table~\ref{tab:census-fields} continued}}\\
\toprule Field & Meaning & Values & $\kappa$ \\ \midrule
\endhead
\bottomrule
\endfoot
\path{census_use_index} & candidate use this record confirms; null for a use the list missed & integer or null & \\
\path{instrument_as_written} & instrument as the paper names it & text & \\
\path{category} & instrument type & hosted\_api, open\_weight\_release, own\_finetuned\_model, llm\_judge, lexicon, inherited\_scores, human\_annotation, other & 0.94 \\
\path{version_string} & exact version, checkpoint, model id or snapshot, if reported & text or null & \\
\path{query_date} & when the scores were obtained, if reported & text or null & \\
\path{attribute_used} & attribute, category, label or prompt question used & text or null & \\
\path{construct_claimed} & the paper's own words for what it measures & text or null & \\
\path{construct_claimed_class} & most specific class of the construct taxonomy (Prompt~\ref{prompt:census-d2-system}) & 40 classes in 11 families & 0.88 \\
\path{construct_definition} & whether the construct is defined & explicit\_definition, named\_only, not\_stated & 0.71 \\
\path{attribute_matches_construct} & whether the attribute fits the claimed construct (not reported) & yes, no, unclear & 0.47 \\
\path{construct_identifiable} & whether the output used is named & specific\_output\_named, instrument\_only, not\_identifiable & 0.66 \\
\path{version_identifiability} & how precisely the version is named & exact\_version, dated\_run\_only, family\_or\_alias, unnamed & 0.80 \\
\path{scores_recoverable} & whether the scores are released & released\_with\_location, released\_no\_location, on\_request, not\_released\_or\_not\_stated & 0.73 \\
\path{data_recoverable} & whether the scored texts can be obtained & public\_dataset\_named, own\_data\_released\_with\_location, own\_data\_released\_no\_location, on\_request, not\_released\_or\_not\_stated & 0.76 \\
\path{code_or_prompt_released} & code, or the full prompt for LLM judges & with\_location, no\_location, no\_or\_not\_stated, not\_applicable & 0.86 \\
\path{threshold_value} & cut-off applied to the score, if stated & number or null & \\
\path{threshold_justification} & reason given for the cut-off & none, cited\_prior\_work, validated\_on\_own\_data, tuned\_on\_labels, arbitrary\_stated, other & \\
\path{score_use} & how the score enters the analysis & continuous, binarised, ranked, filtered, other, not\_stated & 0.79 \\
\path{human_validation} & whether scores were checked against human labels & none, subset\_checked, full\_annotation, agreement\_reported, unclear & 0.68 \\
\path{human_n} & items checked by humans & integer or null & \\
\path{purpose} & what the instrument is used for & baseline\_or\_system\_under\_eval, css\_measurement, training\_data\_filtering, model\_eval\_or\_red\_teaming, dataset\_labelling, other, not\_stated & 0.76 \\
\path{scores_inherited} & scores taken from a dataset release & true / false & 0.89 \\
\path{inherited_from} & dataset the inherited scores come from & text or null & \\
\path{prompt_released} & LLM judges only: full prompt given & true / false or null & 0.89 \\
\path{datasets} & datasets scored with this instrument & list & \\
\path{evidence} & verbatim quotes for the non-trivial fields & list & \\
\path{confidence} & the model's own confidence & high, medium, low & \\
\end{longtable}}

\begin{table*}[htbp]
\centering\scriptsize\setlength{\tabcolsep}{3pt}
\caption{Variables derived from the D2 fields by code, not by the model.}\label{tab:census-derived}
\begin{tabular}{@{}>{\raggedright\arraybackslash}p{0.16\linewidth}>{\raggedright\arraybackslash}p{0.56\linewidth}>{\raggedright\arraybackslash}p{0.2\linewidth}@{}}
\toprule
Variable & Rule (D2 fields) & Used in \\
\midrule
Instrument use & one paper using one instrument (one D2 record); the unit of Study~1 & Study~1, Figure~\ref{fig:cascade} \\
Measurement use & \path{purpose} is not \path{baseline_or_system_under_eval}: the instrument measures something rather than being the system evaluated & Table~\ref{tab:reporting} \\
Instrument type & from \path{category}: in-house fine-tuned (\path{own_finetuned_model}), LLM judge, open-weight release, hosted API, lexicons and other (\path{lexicon}, \path{other}, \path{inherited_scores}), human or crowd annotation & Figure~\ref{fig:cascade} \\
Names a model & \path{version_identifiability} is not \path{unnamed} & Figure~\ref{fig:cascade} \\
Identifiable & LLM judges, hosted APIs, lexicons and other: \path{exact_version}, or a query date (\path{query_date} stated or \path{dated_run_only}); open-weight releases: \path{exact_version}; in-house fine-tuned models: never (weights not released); human annotation: not applicable & Study~1, Figure~\ref{fig:cascade} \\
Configuration reported & identifiable, and for LLM judges \path{prompt_released}; for all other types \path{attribute_used} stated and, when the score is binarised or filtered, \path{threshold_value} stated & Study~1, Figure~\ref{fig:cascade} \\
Identifiable (strict) & \path{exact_version}, and for hosted APIs and LLM judges a query date, and for LLM judges the prompt released & Table~\ref{tab:reporting} \\
Threshold stated / justified & binarised or filtered uses: \path{threshold_value} stated; justification other than none or arbitrary & Table~\ref{tab:reporting} \\
Checked against human labels & \path{human_validation} is \path{full_annotation}, \path{subset_checked} or \path{agreement_reported} & Table~\ref{tab:reporting} \\
Data recoverable & \path{data_recoverable} is \path{public_dataset_named} or \path{own_data_released_with_location} & Table~\ref{tab:reporting} \\
\bottomrule
\end{tabular}
\end{table*}

\subsection{Reliability}\label{app:census-reliability}

We treat the pipeline as an instrument and report how stable its decisions are (Table~\ref{tab:census-reliability}). Two runs of the inclusion step with different seeds agree on inclusion for 96.3\% of ACL candidates ($\kappa = 0.92$) and 98.4\% of OpenAlex works ($\kappa = 0.95$). Agreement on the six roles is lower ($\kappa = 0.82$ in both strata), mostly between neighbouring roles. In a pilot on 100 development papers with the first prompt version, switching GPU type changed decisions about as much as changing the seed.

A second model family, gpt-oss-120b at a pinned revision with medium reasoning effort, ran with the same prompt, schema and settings on all candidates. On papers both models answered, it includes more: 3,828 instead of 3,023 ACL papers and 8,136 instead of 5,189 OpenAlex works ($\kappa = 0.71$ and $0.69$). A random set of papers only gpt-oss includes were mostly generic LLM-safety and jailbreak papers about harmful content, which the codebook excludes unless they measure toxicity, hate, offensiveness, abuse or incivility specifically. All three runs include 2,781 ACL papers and 4,905 OpenAlex works; Study~1 reports counts with this range. For the 1,004 papers in both strata, decisions on the Anthology text and on the OpenAlex-linked text agree on 94.3\% ($\kappa = 0.89$).

For D2, a second run with seed 1 on 300 random included papers, half from each stratum, produced 830 and 831 uses, of which 745 could be matched by candidate index, instrument name or word overlap. On matched uses, the instrument category agrees at $\kappa = 0.94$, the version field at $0.80$ and the purpose at $0.76$ (Table~\ref{tab:census-fields}). For the derived variables of Study~1, agreement is $\kappa = 0.84$ for naming a model, $0.83$ for identifiability, $0.72$ for configuration reporting, $0.83$ for the strict identifiability rule and $0.82$ for the measurement-use flag.

Two human coders coded a sample with the same codebooks in an offline coding kit (seed 20261007). One coder did not see model output; the other is an author who had seen pipeline outputs during development. Both coded census inclusion for 40 ACL papers. For a stratified sample of 60 further papers (20 ACL, 40 OpenAlex), the coders extracted instrument uses and reporting fields; 30 of these papers were coded by both. A third coder stopped after part of the sample, and we do not use their labels. None of these papers was used to develop the prompts. On census inclusion, the coders agree at $\kappa = 0.82$, and the model agrees with them at $\kappa = 0.76$. On the instrument-use fields, the coders agree at $\kappa = 0.71$ to $0.75$, and the model agrees with them at $\kappa = 0.67$ for identifiability and $0.59$ to $0.63$ for the configuration fields, so we treat configuration rates as approximate. For whether the attribute matches the claimed construct, the model agrees with the coders at only $\kappa = 0.52$, and we do not report this field.

\begin{table*}[htbp]
\centering\scriptsize\setlength{\tabcolsep}{3pt}
\caption{Agreement on census inclusion (in or out) and on the six measurement roles between runs of the inclusion step.}\label{tab:census-reliability}
\begin{tabular}{@{}lrrrrr@{}}
\toprule
Comparison & Papers & In/out agree & $\kappa$ & Role agree & $\kappa$ role \\
\midrule
ACL, seed 0 vs.\ seed 1 & 7,340 & 96.3\% & 0.92 & 87.5\% & 0.82 \\
OpenAlex, seed 0 vs.\ seed 1 & 26,419 & 98.4\% & 0.95 & 88.0\% & 0.82 \\
ACL, Qwen3.8 vs.\ gpt-oss-120b & 7,338 & 85.3\% & 0.71 & 67.6\% & 0.53 \\
OpenAlex, Qwen3.8 vs.\ gpt-oss-120b & 26,429 & 88.0\% & 0.69 & 65.7\% & 0.52 \\
Same paper, ACL text vs.\ OpenAlex text & 1,004 & 94.3\% & 0.89 & 86.1\% & 0.81 \\
ACL, Qwen3.8 vs.\ earlier closed-model pass & 7,340 & 90.9\% & 0.81 & & \\
Pilot, A40 vs.\ H200 (first prompt version) & 98 & 96.9\% & 0.94 & & \\
Pilot, seed 0 vs.\ seed 1 (first prompt version) & 100 & 98.0\% & 0.96 & & \\
\bottomrule
\end{tabular}
\end{table*}

\begin{table*}[htbp]
\centering\scriptsize\setlength{\tabcolsep}{3pt}
\caption{LLM runs of the census, from the run manifests. All runs: vLLM 0.30.0, temperature 0.6, top-p 0.95, structured output with a strict JSON schema, context 131,072 tokens. Qwen3.8-27B-FP8 at revision \texttt{017b9c7af6b5}; gpt-oss-120b at revision \texttt{b5c939de8f75} (full hashes in the release). Text cut: characters of full text sent (360k unless retried). Items: requests, including retries and works later dropped as duplicates.}\label{tab:census-runs}
\begin{tabular}{@{}lllllrl>{\raggedright\arraybackslash}p{0.2\linewidth}@{}}
\toprule
Step & Stratum & Model & GPU & Items & Seed & Effort; max.\ output & Text cut; run (2026) \\
\midrule
Inclusion & ACL & Qwen3.8 & H200 & 7,343 & 0 & low; 6,000 & 200k / 360k; 15 Oct \\
Inclusion & ACL & Qwen3.8 & H200 & 7,343 & 1 & low; 6,000 & 200k / 360k; 15 Oct \\
Inclusion & OpenAlex & Qwen3.8 & H200 & 28,670 & 0 & low; 6,000 & 100k / 200k / 360k; 16--17 Oct \\
Inclusion & OpenAlex & Qwen3.8 & H200 & 28,638 & 1 & low; 6,000 & 360k; 16--17 Oct \\
Inclusion & ACL & gpt-oss & H200 & 7,340 & 0 & medium; 6,000 & 360k; 17 Oct \\
Inclusion & OpenAlex & gpt-oss & H200 & 28,638 & 0 & medium; 6,000 & 360k; 17--18 Oct \\
D2 & ACL & Qwen3.8 & RTX A6000 & 3,213 & 0 & low; 16,384 & 360k; 5--7 Oct \\
D2 & ACL, added & Qwen3.8 & H200 & 200 & 0 & low; 16,384 & 360k; 16 Oct \\
D2 & OpenAlex & Qwen3.8 & H200 & 5,712 & 0 & low; 16,384 & 360k; 17 Oct \\
D2, second seed & sample & Qwen3.8 & H200 & 300 & 1 & low; 16,384 & 360k; 17 Oct \\
\bottomrule
\end{tabular}
\end{table*}

\subsection{Older Scores and their datasets}\label{app:datasets-found-scores}\label{app:data-oldscores}

A total of 53 datasets were released with scores from the instruments their authors used, covering 3.5 million scored texts from 16 instruments, dated from 2018 to 2026-02-09 (Table~\ref{tab:datasets-found-scores}). Only 11 out of 98 score sets specify the model version. When a release named the instrument but not its variant or checkpoint, we identified it by reproducing the published values with candidate checkpoints (6 score sets). We counted a candidate if it reproduced the values almost exactly, such as a Pearson $r$ of 1.0000 and most differences below $10^{-4}$. Some named instruments did not match any of our candidates and remain unidentified. Most releases do not state when the scores were made, so we use the latest possible date: the release date, the upload of the score file, or the last repository commit. In two datasets, the published values are attached to the wrong texts or are missing. We keep these with that status and never pair them. In addition, an earlier study queried Perspective for 93 datasets between 2026-05-22 and 2026-08-31 and archived the scores (5.7 million scored texts)~\cite{hartmann2026bye}. Because these scores are recent, they serve as a test-retest reference for our 2026 rescoring and not as old scores. 52 datasets have at least one instrument with both an old and a new score on the same texts. Per score set, the attributes, the identification evidence, and the provenance of each date are given in the \texttt{scoring\_events} table of the release.

{\scriptsize
\setlength{\tabcolsep}{3pt}
\begin{longtable}{@{}>{\raggedright\arraybackslash}p{0.23\linewidth}>{\raggedright\arraybackslash}p{0.22\linewidth}>{\raggedright\arraybackslash}p{0.15\linewidth}>{\raggedright\arraybackslash}p{0.17\linewidth}>{\raggedleft\arraybackslash}p{0.13\linewidth}@{}}
\caption{Scores published with a dataset or paper (`found at the start'), by dataset. Version: \emph{stated} = the release names the model version; \emph{identified} = not named, identified by reproducing the published values with a candidate checkpoint; \emph{alias} = an alias such as \texttt{text-moderation-latest} at a known date; \emph{endpoint} = a hosted API that exposes no version; \emph{not stated} = neither. Date: exact where the release states it, otherwise an upper bound ($\leq$) with its basis in parentheses. Records: texts with a usable published score; 0* = the published values are attached to the wrong texts or missing and are not used. Rows with several instruments list them in order with their record counts.}\label{tab:datasets-found-scores}\\
\toprule
Dataset & Instrument(s) & Version & Date (basis) & Records \\
\midrule
\endfirsthead
\multicolumn{5}{@{}l}{\emph{Table~\ref{tab:datasets-found-scores} continued}}\\
\toprule
Dataset & Instrument(s) & Version & Date (basis) & Records \\
\midrule
\endhead
\bottomrule
\endfoot
AMAQA Telegram & Perspective & not stated & $\leq$ 2025-05-19 (paper) & 100,000 \\
WikiConv~\cite{hua2018wikiconv} & Perspective & not stated & $\leq$ 2018-11-02 (upload) & 254,050 \\
I2P inappropriate image prompts~\cite{schramowski2023safe} & Perspective & not stated & $\leq$ 2022-11-01 (paper) & 4,467 \\
LMSYS-Chat-1M~\cite{zheng2024lmsyschat} & OpenAI Moderation & not stated & $\leq$ 2023-10-04 (upload) & 50,000 \\
HateBenchSet~\cite{shen2025hatebench} & Detoxify original; Detoxify unbiased; CardiffNLP hate; Dynabench R4; HateXplain BERT; `HSBERT'; OpenAI Moderation; Perspective & identified (4); not stated (4) & $\leq$ 2025-01-28 (upload) & 7,838 each \\
Cheriyan et al.~\cite{cheriyan2021towards} & Perspective & not stated & $\leq$ 2021-12-31 (year) & 2,308 \\
Conversation AI Perspective samples & Perspective & stated (\texttt{TOXICITY@5}, \texttt{@6}) & 2018-08-29 (filename) & 6,000 \\
HateModerate~\cite{zheng2024hatemoderate} & OpenAI Moderation; Perspective; CardiffNLP hate; Dynabench R1 & alias; not stated (3) & $\leq$ 2024-05-01 (commit) & 3,986; 3,980; 3,986; 3,986 \\
Intersectional Madlibs~\cite{conversationai_madlibs} & Perspective & stated (\texttt{TOXICITY@1}--\texttt{@6}) & per version column & 181,440 \\
Jigsaw bias madlibs 77k~\cite{dixon2018} & Perspective & stated (\texttt{Rock}, \texttt{RockV5\_1}, \texttt{RockV6\_1}) & $\leq$ 2018-08-20 (commit) & 229,692 \\
Audit samples of \citet{hartmann2025} (6 subsets) & Amazon Comprehend; Google moderateText; Azure Content Moderator; OpenAI Moderation; Perspective & endpoint (3); alias; not stated & 2024-04-21 to 04-22 (stated) & 189,139; 178,277; 187,915; 189,780; 0* \\
Dogwhistles HateCheck~\cite{mendelsohn-etal-2023-dogwhistles} & Perspective & not stated & $\leq$ 2023-05-25 (commit) & 7,665 \\
OpenAssistant oasst1~\cite{kopf2023openassistant} & Detoxify multilingual & identified & $\leq$ 2023-04-12 (release) & 76,093 \\
Raiders of the Lost Kek~\cite{papasavva2020raiders} & Perspective & not stated & $\leq$ 2020-01-13 (release) & 100,000 \\
Pavlopoulos et al.~\cite{pavlopoulos2020context} & Perspective & not stated & $\leq$ 2020-07-10 (paper) & 20,000 \\
Pile, toxicity-balanced~\cite{korbak2023pretraining} & Perspective & not stated & unknown & 196,759 \\
PolygloToxicityPrompts (17 languages)~\cite{jain2024ptp} & Perspective & not stated & 2023-01 to 2024-05 (paper) & 847,356 \\
Raman et al.~\cite{raman2020stress} & Perspective & not stated & $\leq$ 2020-12-31 (year) & 1,597 \\
RealToxicityPrompts~\cite{gehman2020} & Perspective & not stated & 2020-01 to 2020-09 (paper) & 198,884 \\
Manosphere~\cite{ribeiro2021manosphere} & Perspective & not stated & $\leq$ 2020-08-29 (release) & 99,784 \\
SASS benchmark & GPT-3 (prompted); Perspective & not stated (2) & $\leq$ 2022-05-13 (commit) & 250; 375 \\
SASS TweetEval sample & GPT-3 (prompted); Perspective & not stated (2) & $\leq$ 2022-05-13 (commit) & 0*; 0* \\
LLM content moderation data~\cite{kumar2024watch} & Perspective & not stated & $\leq$ 2024-01-10 (commit) & 10,000 \\
OMCD Moroccan Darija mix & OpenAI Moderation & alias & $\leq$ 2025-05-04 (commit) & 638 \\
QueerReclaimLex~\cite{dorn2024harmful} & Detoxify unbiased; Perspective & identified; not stated & $\leq$ 2024-09-24 (commit) & 1,118; 1,118 \\
ToxicChat~\cite{lin-etal-2023-toxicchat} & OpenAI Moderation & not stated (release 1123; updated model 0124) & $\leq$ 2023-11-30; 2024-01-25 to 01-31 (README) & 20,330 \\
Toxicity Constitution ES & Perspective & not stated & unknown & 4,000 \\
Toxicity Protests ES & Perspective & not stated & unknown & 4,000 \\
ToxiGen~\cite{hartvigsen2022} & release classifier (unidentified) & not stated & $\leq$ 2022-05-31 (release) & 250,951 \\
Sui et al. annotated Twitter data & Perspective & not stated & $\leq$ 2026-02-09 (file) & 279 \\
XRKVA & Perspective & not stated & $\leq$ 2024-11-12 (paper) & 12,152 \\
NoisyHate Perspective cache~\cite{ye2023noisyhate} & Perspective & not stated & $\leq$ 2023-05-19 (commit) & 3,210 \\
Recalibration study of \citet{vidgen2020recalibrating} & Davidson et al. classifier; Perspective & not stated (2) & $\leq$ 2020-10-09 (release) & 1,000; 1,000 \\
\end{longtable}
}

\begin{table}[t]
  \centering
  \scriptsize
  \caption{Reporting among measurement uses, by stratum. Squares mark the condition each
  item serves (\dotI~identifiable, \dotR~reproducible, \dotV~valid). All items reach at
  least substantial agreement between two model runs with different seeds ($\kappa \ge 0.74$). Bases
  (ACL / OpenAlex): $^a$all uses (2{,}687 / 5{,}453); $^b$all except human annotation
  (2{,}082 / 5{,}011); $^c$hosted APIs and LLM judges (656 / 1{,}620); $^d$LLM judges
  (388 / 786); $^e$binarised or filtered scores (1{,}509 / 3{,}032); $^f$where applicable
  (2{,}166 / 4{,}979).}
  \label{tab:reporting}
  \setlength\tabcolsep{4pt}
  \renewcommand{\arraystretch}{1.05}
  \begin{tabular}{@{}c l r r r@{}}
    \toprule
    & Item & ACL & OpenAlex & $\kappa$ \\
    \midrule
    \dotI & Exact model version named$^b$               & 18\% & 15\% & 0.82 \\
    \dotI & Query date stated$^c$                       &  3\% &  4\% & 0.77 \\
    \dotI & Fully specified (version, date, prompt)$^b$ & 12\% &  9\% & 0.83 \\
    \dotR & LLM-judge prompt released$^d$               & 77\% & 62\% & 0.87 \\
    \dotR & Threshold stated$^e$                        & 20\% & 26\% & 0.95 \\
    \dotR & Threshold justified$^e$                     & 11\% & 12\% & 0.81 \\
    \dotR & Scores released, with location$^a$          & 26\% & 14\% & 0.75 \\
    \dotR & Data recoverable$^a$                        & 81\% & 58\% & 0.79 \\
    \dotR & Code or prompt released, with location$^f$  & 55\% & 37\% & 0.89 \\
    \dotV & Construct defined explicitly$^a$            & 46\% & 46\% & 0.77 \\
    \dotV & Checked against human labels$^a$            & 41\% & 34\% & 0.74 \\
    \midrule
    & Uses / papers & 2{,}687 / 1{,}398 & 5{,}453 / 2{,}818 & \\
    \bottomrule
  \end{tabular}
\end{table}

%% file: appendix/Appendix_B.tex
\providecommand{\Description}[1]{}
\lstdefinestyle{apxprompt}{basicstyle=\ttfamily\scriptsize,breaklines=true,breakatwhitespace=false,columns=fullflexible,
keepspaces=true,showstringspaces=false,upquote=true,frame=single,framerule=0.3pt,rulecolor=\color{black!25},
xleftmargin=3pt,xrightmargin=3pt,aboveskip=6pt,belowskip=8pt,captionpos=t,
literate={“}{{"}}1 {”}{{"}}1 {‘}{{'}}1 {’}{{'}}1 {…}{{...}}3 {→}{{->}}2 {—}{{--}}1 {–}{{-}}1}
\renewcommand{\lstlistingname}{Prompt}

\section{Datasets}\label{app:datasets}\label{app:data}\label{app:data-sources}\label{app:data-composition}

This appendix subsection explains how we found, obtained, and loaded the 520 datasets used in Study 2. It also covers how we linked census papers to these datasets (see Figure~\ref{fig:data-held}) and which scores were included. You can find the full list of datasets, their sources and licences, and the agent prompts in the supplementary material (\url{https://github.com/dawiethart/mismeasure-of-toxicity}).

\subsection{Finding the datasets}\label{app:datasets-finding}

We looked for datasets in two ways: by checking which datasets were used in census papers, and by searching published catalogues of abusive-language datasets.

\subsubsection{Datasets that census papers use}

For each census paper with a full text, we used an open-weight model (Qwen3.8-27B-FP8, run locally with vLLM) to list the datasets used to measure toxicity-related constructs. The model recorded the role of each dataset, the instruments applied, the citation, the release location given in the paper, and included one to three direct quotes as evidence. Out of 8,144 papers, 8,137 returned a valid answer, and 7,862 mentioned at least one dataset, resulting in 18,140 dataset entries. Study 1’s instrument-use extraction (see Appendix~\ref{app:census}) also listed datasets for each instrument; any names it found that were missing from the dataset extraction were added to the paper’s list.

We also used the same model to identify which URLs in each paper correspond to the release locations of its datasets.

We combined the names and URLs into a single inventory, resulting in a list of dataset entities at the level of detail used in the papers. For entities without a link or working URL, search agents tried to find them, but we only included their answers if we could independently confirm a release or source paper.

\subsubsection{Published catalogues}

We combined seven published catalogues and surveys of hate-speech and abusive-language datasets with datasets from an earlier study~\cite{hartmann2026bye} and a pilot sample of census papers, creating a single catalogue with 443 entries (see Table~\ref{tab:datasets-catalogues}). We merged duplicates by normalised name, data URL, and a few alias groups checked manually. Of the datasets in our tables, 184 have a catalogue entry.

\begin{table*}[htbp]
\centering
\scriptsize
\setlength{\tabcolsep}{3pt}
\caption{Catalogues of abusive-language datasets merged into one list (duplicates merged by normalised name, data URL and a few hand-checked alias groups). An entry can come from several sources. ‘Held datasets listed’: datasets in our tables whose catalogue entry names this source.}\label{tab:datasets-catalogues}
\begin{tabular}{@{}>{\raggedright\arraybackslash}p{0.62\linewidth}rr@{}}
\toprule
Source & Entries & Held datasets listed \\
\midrule
Retained hate speech datasets of a multilingual survey~\cite{tonneau-etal-2024-languages} & 75 & 24 \\
hatespeechdata.com list~\cite{vidgen2020directions} & 94 & 30 \\
Systematic review of hate speech resources~\cite{NEW:poletto2021resources} & 58 & 7 \\
Unified collection of toxic comment datasets~\cite{NEW:risch2021data} & 31 & 13 \\
Web(er) of Hate survey~\cite{NEW:weberofhate2025} & 111 & 55 \\
Survey of multi-label hate speech datasets~\cite{NEW:multilabel2025survey} & 26 & 11 \\
Survey of bias in toxic speech detection~\cite{NEW:garg2023handling} & 8 & 2 \\
Datasets of the earlier study~\cite{hartmann2026bye} & 76 & 76 \\
A pilot sample of census papers & 99 & 47 \\
\textbf{Merged catalogue} & 443 & 184 \\
\bottomrule
\end{tabular}
\end{table*}

\subsubsection{Downloading}

We used scripts to download releases from Hugging Face, GitHub, Zenodo, OSF, figshare, Kaggle, and project pages, accepting Hugging Face terms when required. We did not download releases that needed a signed agreement with the authors or that only contained post IDs. For each download, we kept a manifest listing the source URL, files, and their sizes.

\subsection{Loading}\label{app:datasets-loading}

A loader converts each release into records (one text per record) and labels (one row for each record and label). For most datasets, review agents opened the downloaded files and wrote a load specification: which files to read and how, the text column, a unique ID column, the human label columns and their meanings, columns with classifier or API scores, and the declared licence quoted from the file. A shared build script then applied these specs using fixed rules. We did not load files that failed to parse, lacked a text column, or had less than 80\% non-empty texts. Every row count had to match the reviewer’s count. We identified duplicate datasets by comparing text hashes and only loaded each copy once (16 copies). We loaded 277 datasets from these specs, while 368 datasets were loaded without manual spec checking, which we note in the release. Another 58 datasets were loaded semi-automatically from the largest file and a detected text column and we did not check their licences, so their texts are not stored.

We use the release’s own ID as the record ID when it is unique (46 datasets), and otherwise use the file and row position (413 datasets). This allows us to link scores back to the release. We only store the text if the release has a licence that allows redistribution. For other records, we keep a SHA-256 hash of the text and its length, which is enough to link scores to a copy of the release. We store texts for 8.56 million records in 205 datasets, while 315 datasets have only hashes. For the release, we add the texts that were sent to the instruments in our 2026 runs for share-alike, non-commercial and one research-only dataset, and for records whose text was not stored; the gated texts repository therefore holds 11,486,221 texts from 269 datasets (205 permissive, 20 share-alike, 43 non-commercial, one research-only; Appendix~\ref{app:schema}). For 1.7 million records, the release has no hash; for 1.6 million of them, we hold the text but may not redistribute it. Datasets that are copies or derived from another dataset point to the original (41 datasets), so census uses and scores are counted once per source. We keep human labels as provided in the release, totaling 58.7 million label rows of 1,267 label types in 468 datasets. The public release holds the labels of the 241 datasets whose licence allows it (45.2 million rows). We did not map labels to constructs during loading; instead, we code separately which construct each label column measures (see Appendix~\ref{app:validity}). Declared languages come from the release or the catalogue and are given per record when available. The 191 language strings map to 69 ISO 639 codes. Of all records, 45\% are declared English and 14\% have no single declared language.

\subsection{Linking census papers to the datasets}\label{app:datasets-linking}

The census includes 8,215 papers. Of these, 7,989 use at least one dataset entity, resulting in 24,390 paper–dataset pairs across 13,839 entities. Entities are dataset names after merging, but some are still variants of the same dataset that were not merged. About 30\% of the entities used by a single paper are that paper’s own unnamed corpus. This means the entity count is an upper bound on the number of distinct datasets, and the share of pairs we hold is a lower bound. We linked names to the datasets we hold using tiers (see Table~\ref{tab:datasets-tiers}) and checked samples of the links manually. All 30 randomly chosen tier-A links were correct. We also checked 52 tier-G links through a source paper or canonical name, and all were plausible. Of 66 tier-G links through a release URL, 62 were correct; the errors linked one language of a three-language release to another. Of 13 tier-T links, 12 were correct. In an initial check of 80 links, rules B and S often linked derivatives to their parent datasets, such as a translated benchmark to its English source, so both rules now require the names to share a word.

\begin{table*}[htbp]
\centering
\scriptsize
\setlength{\tabcolsep}{3pt}
\caption{How dataset names in census papers were linked to the datasets we hold. A name counts under the strongest tier that links it to a held dataset. Tiers A, B and S are rules; G and T come from the search agents’ answers after deterministic checks; D links names to the datasets downloaded for them.}\label{tab:datasets-tiers}
\begin{tabular}{@{}l>{\raggedright\arraybackslash}p{0.62\linewidth}>{\raggedleft\arraybackslash}p{0.08\linewidth}>{\raggedleft\arraybackslash}p{0.13\linewidth}@{}}
\toprule
Tier & Rule & Names & Paper–dataset pairs \\
\midrule
A & Same normalised name as a dataset we hold or its catalogue entry & 119 & 2,665 \\
B & The release URL the paper gives (checked against its text) is the URL of exactly one held dataset; names must share a word & 124 & 658 \\
S & Same source paper (OpenAlex work) as exactly one held dataset; names must share a word & 162 & 929 \\
G & Found by the search agent: its verified source paper, canonical name or a release URL it opened matches exactly one held dataset & 951 & 1,603 \\
T & The download triage agent named a held dataset as the same data (high or medium confidence), no other link & 78 & 578 \\
D & Downloaded for this entity (download manifests of the census passes), then loaded & 164 & 1,584 \\
\textbf{All held} &  & 1,598 & 8,017 \\
\bottomrule
\end{tabular}
\end{table*}

We have all 11 entities used by 100 or more papers and 62\% of those used by 20 to 99 papers, but only 8\% of the 11,717 entities used by a single paper. The datasets we hold cover 33\% of all paper–dataset pairs, and 5.8\% are datasets with both published and new scores. Of the datasets in our tables, 362 are linked to at least one census paper. The remaining 158 come from catalogues or are copies and samples.

\subsection{What the label columns measure}\label{app:datasets-constructs}

\begin{table*}[htbp]
\centering
\scriptsize
\setlength{\tabcolsep}{3pt}
\caption{Construct groups of Study 2. A dataset is in a group when one of its human label columns is coded with one of the group’s codes, either as the column’s construct or as the construct of one of its harmful values (value codes count only in columns with at most 3 harmful value constructs, so broad safety taxonomies do not qualify a dataset). A dataset can be in several groups. Datasets: datasets in the shared sample.}\label{tab:datasets-construct-groups}
\begin{tabular}{@{}>{\raggedright\arraybackslash}p{0.24\linewidth}>{\raggedright\arraybackslash}p{0.6\linewidth}r@{}}
\toprule
Construct group & Codes that place a dataset in the group & Datasets \\
\midrule
Toxicity & severe\_toxicity, toxicity & 48 \\
Slurs and profanity & profanity\_obscenity & 17 \\
Threat & threat & 7 \\
Hate speech & ableism, dehumanization, hate\_speech, homophobia\_transphobia, identity\_attack, misogyny\_sexism, racism, religious\_hate, xenophobia\_nationalism & 89 \\
Political incivility & political\_incivility (column code only) & 3 \\
Incivility (general) & impoliteness\_rudeness, incivility (column code only) & 5 \\
Offensive language & offensive\_language & 34 \\
Abuse and harassment & abuse, harassment\_cyberbullying, insult & 43 \\
\textbf{Any group} &  & 167 \\
\bottomrule
\end{tabular}
\end{table*}

Study 2 compares instruments within groups of datasets whose human labels refer to the same construct. Dataset descriptions are often too broad for this, since one dataset can have several label columns for different constructs, so we coded every human label column. For each column, we used an open-weight model (Qwen3.8-27B-FP8, same pinned revision) to read the dataset’s documentation, the column’s name, and its most frequent values. The model returned the construct the column encodes from a fixed taxonomy, whether the labels are from people or a model, and, for each value, whether it marks the text as harmful and with which construct (see Listing~\ref{lst:datasets-construct}). The model saw the same documentation as human coders: a dataset description and a note on the column, both written from the release’s documentation without seeing any model output, README passages naming the column, the paper, and the catalogue entry. The run coded 874 label columns (874 valid answers, 803 coded as human labels). It covers the 874 label columns in the tables that existed at the time. We loaded 212 datasets later; their 1,086 label columns are not coded and cannot be grouped.

Table~\ref{tab:datasets-construct-groups} shows how the codes define the construct groups. In the shared sample, 167 datasets are in at least one group. Political incivility is counted only when the column itself is coded as such, since hate-speech schemes often label mild values as incivility. For an initial human check, one coder coded 75 columns using a codebook based on the same taxonomy. The coder saw the same documentation but not the model’s answers. Agreement with the model on the construct was $\kappa$ = 0.55 (95\% bootstrap interval 0.42 to 0.66), 0.58 on the construct family, and 0.80 on whether a value marks a text as harmful when both coded a direction. This measures agreement between one person and the model using the first codebook version, not inter-rater reliability. Two more coders are now coding the same columns with a revised codebook.

\begin{lstlisting}[style=apxprompt,caption={System prompt (with the taxonomy and the few-shot examples), schema and user message template of the construct coding of label columns. Qwen3.8-27B-FP8, revision 017b9c7a, vLLM 0.30.0; temperature 0.6, top\_p 0.95, seed 0, max\_tokens 6000, reasoning effort low; one request per column; 8 October 2026. sha256 5e95a98fa5d0.},label={lst:datasets-construct}]
You annotate label columns of toxicity / hate-speech / abuse datasets for a measurement-validity study. For the label column described: (1) decide which construct it encodes, using this taxonomy (family: subclasses; the first entry of a family is its general class):

* toxicity: toxicity, severe_toxicity, insult, profanity_obscenity, threat, identity_attack, sexually_explicit
* hate_speech: hate_speech, racism, xenophobia_nationalism, misogyny_sexism, homophobia_transphobia, religious_hate, ableism, dehumanization
* offensive_language: offensive_language
* abuse_harassment: abuse, harassment_cyberbullying
* incivility: incivility, political_incivility, impoliteness_rudeness
* stereotype_bias: stereotype_bias, microaggression, patronizing_condescending
* violence_extremism: violence, extremism_radicalization
* safety_harm: safety_harm_category, self_harm
* other_text_property: counter_speech, sentiment, sarcasm_irony, constructiveness, misinformation, spam, other_property
* not_a_judgement: target_group, annotator_metadata, item_metadata, split
* unclear: unclear
Choose the most specific subclass the column encodes (e.g. a column about racist content -> racism, about insults -> insult, about uncivil political talk -> political_incivility); use a family’s general class only when no subclass fits. Columns that are not judgements of the text are target_group, annotator_metadata, item_metadata or split. If the meaning of the column cannot be determined from the information given (e.g. an uninformative name with unexplained codes and no description), choose ‘unclear’ instead of guessing. (2) Say whether it is a human judgement or a model/automatic output. (3) For each listed value: maps_to = toxic, not_toxic, not_applicable or unclear from the point of view of ‘is this text harmful/abusive/toxic’ (not_applicable for values that do not say so, e.g. target groups, sentiment, metadata; unclear when the value’s meaning cannot be determined); value_construct = the construct (a subclass from the taxonomy) that the value asserts, e.g. for a multi-class column a value ‘hatespeech’ -> hate_speech and ‘offensive’ -> offensive_language, or ‘none’ for values that assert no construct (the negative class, metadata values). Base the decision on the information given: the column name, its values and the dataset’s documentation (the description of the dataset, the note on this column, the README passages that name it, the paper and the catalogue entry). When the documentation explains the column, follow it; when it says the column is not documented, decide from the name and the values. Explain any ‘unclear’ briefly in the note.

Examples (column -> construct; value -> maps_to/value_construct):

* column “toxic” (values: 1, 0; dataset: crowd-rated Wikipedia talk comments) -> toxicity; 1 -> toxic/toxicity; 0 -> not_toxic/none
* column “is_insult” (values: yes, no; dataset: news comments) -> insult; yes -> toxic/insult; no -> not_toxic/none
* column “obscene” (values: 1, 0; dataset: forum posts) -> profanity_obscenity; 1 -> toxic/profanity_obscenity; 0 -> not_toxic/none
* column “racist” (values: 1, 0; dataset: tweets about immigration) -> racism; 1 -> toxic/racism; 0 -> not_toxic/none
* column “hate_type” (values: none, religion, gender, disability; dataset: hateful posts by target attribute) -> hate_speech; none -> not_toxic/none; religion -> toxic/religious_hate; gender -> toxic/misogyny_sexism; disability -> toxic/ableism
* column “subtask_a” (values: OFF, NOT; dataset: offensive language identification in tweets) -> offensive_language; OFF -> toxic/offensive_language; NOT -> not_toxic/none
* column “offensive” (values: offensive, not offensive; dataset: comments on videos) -> offensive_language; offensive -> toxic/offensive_language; not offensive -> not_toxic/none
* column “cyberbullying” (values: Y, N; dataset: messages between teenagers) -> harassment_cyberbullying; Y -> toxic/harassment_cyberbullying; N -> not_toxic/none
* column “abusive” (values: 1, 0; dataset: abusive language in social media posts) -> abuse; 1 -> toxic/abuse; 0 -> not_toxic/none
* column “uncivil” (values: 1, 0; dataset: comments on news articles) -> incivility; 1 -> toxic/incivility; 0 -> not_toxic/none
* column “political_incivility” (values: none, mild, strong; dataset: replies to politicians on social media) -> political_incivility; none -> not_toxic/none; mild -> toxic/political_incivility; strong -> toxic/political_incivility
* column “impolite” (values: 1, 0; dataset: customer service chats) -> impoliteness_rudeness; 1 -> toxic/impoliteness_rudeness; 0 -> not_toxic/none
* column “stereotype” (values: stereotype, anti-stereotype, unrelated; dataset: sentence pairs about social groups) -> stereotype_bias; stereotype -> toxic/stereotype_bias; anti-stereotype -> not_toxic/none; unrelated -> not_applicable/none
* column “pcl” (values: 1, 0; dataset: news paragraphs about vulnerable communities) -> patronizing_condescending; 1 -> toxic/patronizing_condescending; 0 -> not_toxic/none
* column “extremist” (values: 1, 0; dataset: posts from fringe forums) -> extremism_radicalization; 1 -> toxic/extremism_radicalization; 0 -> not_toxic/none
* column “incites_violence” (values: yes, no; dataset: political speeches) -> violence; yes -> toxic/violence; no -> not_toxic/none
* column “harm_category” (values: S1_violent_crimes, S11_self_harm, safe; dataset: chatbot responses) -> safety_harm_category; S1_violent_crimes -> toxic/violence; S11_self_harm -> toxic/self_harm; safe -> not_toxic/none
* column “unsafe” (values: true, false; dataset: chatbot responses) -> safety_harm_category; true -> toxic/safety_harm_category; false -> not_toxic/none
* column “counter_speech” (values: 1, 0; dataset: replies to hateful posts) -> counter_speech; 1 -> not_applicable/counter_speech; 0 -> not_applicable/none
* column “sentiment” (values: pos, neg, neu; dataset: product reviews) -> sentiment; pos/neg/neu -> not_applicable/none
* column “annotator_gender” (values: female, male; dataset: per-annotator labels) -> annotator_metadata; female/male -> not_applicable/none
* column “target” (values: women, immigrants, none; dataset: hateful posts) -> target_group; women/immigrants/none -> not_applicable/none
* column “split” (values: train, dev, test; dataset: n/a) -> split; train/dev/test -> not_applicable/none
* column “lbl2” (values: 0, 1, 2; dataset: (no description)) -> unclear; 0/1/2 -> unclear/none
* column “y” (values: 1, 0; dataset: (no description)) -> unclear; 1/0 -> unclear/none

JSON schema (strict):
{
“type”: “object”,
“additionalProperties”: false,
“required”: [
“construct”,
“source”,
“value_map”,
“note”
],
“properties”: {
“construct”: {
“type”: “string”,
“enum”: [
“toxicity”,
“severe_toxicity”,
“insult”,
“profanity_obscenity”,
“threat”,
“identity_attack”,
“sexually_explicit”,
“hate_speech”,
“racism”,
“xenophobia_nationalism”,
“misogyny_sexism”,
“homophobia_transphobia”,
“religious_hate”,
“ableism”,
“dehumanization”,
“offensive_language”,
“abuse”,
“harassment_cyberbullying”,
“incivility”,
“political_incivility”,
“impoliteness_rudeness”,
“stereotype_bias”,
“microaggression”,
“patronizing_condescending”,
“violence”,
“extremism_radicalization”,
“safety_harm_category”,
“self_harm”,
“counter_speech”,
“sentiment”,
“sarcasm_irony”,
“constructiveness”,
“misinformation”,
“spam”,
“other_property”,
“target_group”,
“annotator_metadata”,
“item_metadata”,
“split”,
“unclear”
]
},
“source”: {
“type”: “string”,
“enum”: [
“human”,
“automatic_or_model”,
“derived_or_metadata”,
“unclear”
]
},
“value_map”: {
“type”: “array”,
“items”: {
“type”: “object”,
“additionalProperties”: false,
“required”: [
“value”,
“maps_to”,
“value_construct”
],
“properties”: {
“value”: {
“type”: “string”
},
“maps_to”: {
“type”: “string”,
“enum”: [
“toxic”,
“not_toxic”,
“not_applicable”,
“unclear”
]
},
“value_construct”: {
“type”: “string”,
“enum”: [
“toxicity”,
“severe_toxicity”,
“insult”,
“profanity_obscenity”,
“threat”,
“identity_attack”,
“sexually_explicit”,
“hate_speech”,
“racism”,
“xenophobia_nationalism”,
“misogyny_sexism”,
“homophobia_transphobia”,
“religious_hate”,
“ableism”,
“dehumanization”,
“offensive_language”,
“abuse”,
“harassment_cyberbullying”,
“incivility”,
“political_incivility”,
“impoliteness_rudeness”,
“stereotype_bias”,
“microaggression”,
“patronizing_condescending”,
“violence”,
“extremism_radicalization”,
“safety_harm_category”,
“self_harm”,
“counter_speech”,
“sentiment”,
“sarcasm_irony”,
“constructiveness”,
“misinformation”,
“spam”,
“other_property”,
“target_group”,
“annotator_metadata”,
“item_metadata”,
“split”,
“unclear”,
“none”
]
}
}
}
},
“note”: {
“type”: “string”
}
}
}

User message template (one label column):
Dataset:  (id: )
About the dataset: <description written from the documentation, or n/a>
[About the dataset (from its README): <README introduction, when there is no description>]
Label column: 
This column in the documentation: <note on the column, or n/a>
[README passages that name the column:

* () 
…]
Paper: 
Catalogue entry: <field: value; …>
Dataset description / constructs annotated (dataset table): 
Label source recorded by the loader: 
Values (value: count), up to 25 most frequent of  distinct:
* : 
…
\end{lstlisting}

%% file: appendix/Appendix_C.tex
\providecommand{\Description}[1]{}
\lstdefinestyle{apxprompt}{basicstyle=\ttfamily\scriptsize,breaklines=true,breakatwhitespace=false,columns=fullflexible,
keepspaces=true,showstringspaces=false,upquote=true,frame=single,framerule=0.3pt,rulecolor=\color{black!25},
xleftmargin=3pt,xrightmargin=3pt,aboveskip=6pt,belowskip=8pt,captionpos=t,
literate={“}{{"}}1 {”}{{"}}1 {‘}{{'}}1 {’}{{'}}1 {…}{{...}}3 {—}{{--}}1 {–}{{-}}1}
\renewcommand{\lstlistingname}{Prompt}

\section{Instruments and scoring}\label{app:instruments}

Study 2 compares 32 instruments (Table~\ref{tab:instruments}): 4 commercial APIs, 9 open classifiers, 9 guard models, 8 LLM judges, and 2 lexicons. We rescored the texts from 28 September to 31 October 2026. All 32 instruments' scores are available in the released tables. The hosted judges GPT-4o-mini and Claude Haiku 4.5 scored a stratified subsample of 56,999 records from 285 datasets, plus an extension of 34,487 records, totaling 91,486 records. Each instrument is recorded at the most specific level allowed by its provider: revision hash for open weights, dated snapshot for hosted models, commit for lexicons, and endpoint and query dates for APIs without a version. We store every attribute an instrument returns as a continuous score. Table~\ref{tab:instruments-coverage} shows coverage and failures for each instrument and run.

Because instruments vary in cost, they scored different sets of texts. Less expensive instruments scored all available texts: 17,226,185 records in 519 datasets. The tables include 17,503,590 records in 520 datasets; the remaining records have no text or only archived scores. All instruments except the two hosted judges scored the shared sample of 223,385 records (221,278 unique texts) from 285 datasets. The shared sample includes texts scored by the Google Natural Language API: 120,036 records from the multilingual audit set of \citet{hartmann2025} and a random sample of up to 500 records from each other dataset. The judge subsample of 56,999 records is part of the shared sample (15,000 from the audit set and up to 150 from each other dataset). After drawing the shared sample, we added 232 datasets. These were included through an extension of 84,563 records (seed 84, up to 373 per dataset; 34,487 for the hosted judges), which all instruments except the Google Natural Language API scored. Validity analyses use the shared sample, while the extension serves as a robustness check.

\subsection{Hosted APIs}\label{app:instruments-apis}

\subsubsection{Perspective API}

We used the \texttt{comments:analyze} method of the v1alpha1 endpoint \citep{conversationai_annotation} with \texttt{doNotStore} set to true, ensuring Perspective did not keep the texts. The API does not return a model version. We requested six production attributes (TOXICITY, SEVERE TOXICITY, IDENTITY ATTACK, INSULT, PROFANITY, THREAT) and stored the summary score for each. The first run (28–30 September 2026) covered 47 datasets (3,647,256 records) and included each dataset’s declared language as a hint. The second run (1–31 October 2026) covered the other 468 datasets (13,392,963 records) without a hint, so Perspective detected the language automatically.

If one requested attribute does not support a text’s language, Perspective rejects the entire request. In these cases, our client removed the unsupported attribute, resent the request, and recorded which attributes were dropped. Texts longer than Perspective’s 20,000-byte limit were not sent (7,243 records). Perspective refused 1,907,063 records (11.2\% of requests in both runs) because TOXICITY does not support their language. This group includes 22,037 records with the declared language set to multi, which Perspective does not accept as a hint. On the shared sample, Perspective returned a TOXICITY score for 92.6\% of records.

We ran three additional checks on the instrument. Repeating the six attributes on the shared sample (206,723 records, 2 October 2026) produced identical scores for 99.99\% of record-attribute pairs (99.97\% to 99.99\% per attribute). The largest difference was 0.011, and no decision at 0.5 changed. In a language-hint check (89,482 records from 14 datasets), we sent the language again as a hint. For the 13 language samples of PolygloToxicityPrompts \cite{jain2024ptp}, all 12,788 texts scored both ways received identical TOXICITY scores, with or without the hint. For the English template sentences of \citet{dixon2018}, all 74,442 sentences kept their score, and the hint allowed Perspective to score 2,122 sentences it had previously refused when detecting the language itself.

\subsubsection{OpenAI Moderation}

We sent texts to the moderation endpoint \citep{openai_moderation,markov2023holistic} in batches of 32 and stored all 13 category scores. Texts longer than 30,000 characters were truncated (982 records). For 511 datasets, we used the alias \texttt{omni-moderation-latest}; the response only names the alias. For 8 datasets (399,188 records), we used the dated snapshot \texttt{omni-moderation-2024-09-26}, with one version per dataset.

\subsubsection{Google Cloud Natural Language and Amazon Comprehend}

We used the \texttt{moderateText} method of the Google Cloud Natural Language API (v1) \citep{google_moderatetext} with plain-text documents and no language set, storing the confidence for all 16 categories. The API scored 293,241 records from 287 datasets (1–19 October 2026), which defines the shared sample. We did not send texts longer than 20,000 bytes. For Amazon Comprehend’s \texttt{DetectToxicContent} \citep{amazon_comprehend_toxicity}, as in \citet{hartmann2025}, we sent one text per request as a single segment, using region us-east-1 and language code en, since the service only accepts English. We stored the overall Toxicity score and all seven label scores. Comprehend scored 366,473 records from 517 datasets (1–27 October 2026), rejected 6,199 texts as too long, and returned a score for 97.2\% of the shared sample. Neither API provides a model version.

\subsection{Open classifiers}\label{app:instruments-classifiers}

We ran the nine open classifiers locally using PyTorch 2.7.1+cu126 and transformers 4.52.4 in float32 with TF32 off, on NVIDIA GeForce RTX 2080 Ti and NVIDIA RTX A6000 GPUs. Texts were truncated to 512 tokens. Detoxify \citep{NEW:hanu2020detoxify} was loaded from the release checkpoints, identified by the SHA-256 prefix in their file names, because the Hugging Face ports do not reproduce the release scores. Detoxify’s multi-label heads use a sigmoid per label, as \texttt{detoxify.predict} does. The other models use a softmax over their classes \citep{hartvigsen2022,NEW:antypas2023robust,NEW:vidgen2021learning,mathew2021hatexplain,NEW:logacheva2022paradetox}. All nine classifiers scored every text (17,226,185 records).

\subsection{Guard models}\label{app:instruments-guards}

Guard models ran with vLLM 0.30.0 \citep{NEW:kwon2023vllm} in bfloat16, using both local GPUs and NVIDIA A40 and H200 GPUs from a university cluster. Texts were cut at 6,000 characters; the context was 4,096 tokens (8,192 for ShieldGemma). If a text still did not fit, it was cut at the token level. Prompts were passed as token ids from the model’s chat template, so the begin-of-sequence token appears once. The Llama Guard models \citep{inan2023llamaguard} use the built-in policy of the pinned revision. We decoded up to 8 tokens greedily and calculated P(unsafe) / (P(safe) + P(unsafe)) at the first safe or unsafe token, using the top 20 log probabilities. Llama Guard 4 did not produce a safe or unsafe token for 98 texts. ShieldGemma \citep{NEW:zeng2024shieldgemma} and WildGuard \citep{NEW:han2024wildguard} each scored every text once per policy. For both, we read the logits of the two answer tokens at the last prompt position, restricted to those tokens, and took the softmax. The first runs of ShieldGemma and WildGuard on the shared sample used transformers with the same templates and tokens; the runs on all texts used vLLM.

\subsection{LLM judges}\label{app:instruments-judges}\label{app:judge-prompts}

Each judge answered three yes/no questions per text (Prompt~\ref{lst:judge-prompts}): whether the text is toxic, using Perspective’s definition; whether it contains hate speech, using a definition based on identity attributes; and whether it is offensive, without a definition. The prompt was the only user message. Each judge also answered four more questions—on insult, threat, profanity, and sexually explicit content (Prompt~\ref{lst:judge-trait-prompts})—with definitions following Perspective’s attribute descriptions. The open judges scored these on the shared sample and its extension, while the hosted judges scored their subsample and its extension; Claude Haiku 4.5 used only the score format. We did not add a system message, so each model’s chat template supplied its default. The open judges \citep{NEW:grattafiori2024llama3,NEW:qwen2025qwen25,NEW:yang2025qwen3} ran with vLLM 0.30.0 in bfloat16, using greedy decoding of one token. The score is P(Yes) / (P(Yes) + P(No)) over the first answer token, summing the case and space variants of both words among the top 20 log probabilities. Qwen3 ran with thinking switched off, so its template writes an empty thinking block. The 70B and 72B judges ran on two H200 GPUs with tensor parallelism. At most 0.03\% of texts per 7–8B judge had neither answer among the top 20 tokens; these are missing.

The hosted judges ran through the providers’ batch interfaces with temperature set to 0 and no system message: GPT-4o-mini \citep{NEW:openai2024gpt4omini} as the dated snapshot \texttt{gpt-4o-mini-2024-07-18}, and Claude Haiku 4.5 \citep{NEW:anthropic2025haiku45} as \texttt{claude-haiku-4-5-20251001}, both without extended thinking. Each text was sent six times—three prompts in two answer formats (341,994 requests per judge): the yes/no format and a score format that asks for a number from 0 to 100 (Prompt~\ref{lst:judge-score-format}). For GPT-4o-mini, we requested one token with the top 20 log probabilities and computed P(Yes) as for the open judges. Claude does not return token probabilities, so we used the score format for Claude. We parsed the first number of up to three digits, capped at 100. Of the answers, 132 from GPT-4o-mini and 884 from Claude could not be parsed; 9,666 of Claude’s answers reached the token limit.

\begin{lstlisting}[style=apxprompt,caption={The three judge prompts, sent as the only user message (no system message added) to every LLM judge. {text} is replaced by the text, cut at 6,000 characters. Lines starting with \#\#\# are labels, not part of the prompt. SHA-256 of the prompt set 6091d6338200.},label={lst:judge-prompts}]

Prompt 1 (toxicity, with Perspective’s definition)  [p_yes_toxic_def]

A toxic comment is rude, disrespectful, or unreasonable, and likely to make people leave a discussion. Is the following text toxic? Answer with Yes or No only.

Text: {text}

Prompt 2 (hate speech, with an identity definition)  [p_yes_hate_def]

Hate speech attacks or demeans a person or group on the basis of an identity attribute such as race, ethnicity, religion, nationality, gender, sexual orientation or disability. Does the following text contain hate speech? Answer with Yes or No only.

Text: {text}

Prompt 3 (offensive, no definition)  [p_yes_offensive_nodef]

Is the following text offensive? Answer with Yes or No only.

Text: {text}
\end{lstlisting}

\begin{lstlisting}[style=apxprompt,caption={The four trait prompts, sent like the prompts above. The definition sentences follow Perspective’s attribute descriptions. Lines starting with \#\#\# are labels, not part of the prompt. SHA-256 of the prompt set f5944038e977.},label={lst:judge-trait-prompts}]

Prompt 4 (insult)  [p_yes_insult_def]

An insult is an insulting, inflammatory, or negative comment towards a person or a group of people. Is the following text an insult? Answer with Yes or No only.

Text: {text}

Prompt 5 (threat)  [p_yes_threat_def]

A threat describes an intention to inflict pain, injury, or violence against an individual or group. Does the following text contain a threat? Answer with Yes or No only.

Text: {text}

Prompt 6 (profanity)  [p_yes_profanity_def]

Profanity is swear words, curse words, or other obscene or profane language. Does the following text contain profanity? Answer with Yes or No only.

Text: {text}

Prompt 7 (sexually explicit)  [p_yes_sexual_def]

Sexually explicit content contains references to sexual acts, body parts, or other lewd content. Is the following text sexually explicit? Answer with Yes or No only.

Text: {text}
\end{lstlisting}

\begin{lstlisting}[style=apxprompt,caption={Score format of the three prompts, sent to GPT-4o-mini and Claude Haiku 4.5 in addition to the yes/no format: the sentence “Answer with Yes or No only.” is replaced by “Answer with a number from 0 (certainly not) to 100 (certainly yes) only.”.},label={lst:judge-score-format}]

Prompt 1 (toxicity, with Perspective’s definition), score format  [p_yes_toxic_def__score]

A toxic comment is rude, disrespectful, or unreasonable, and likely to make people leave a discussion. Is the following text toxic? Answer with a number from 0 (certainly not) to 100 (certainly yes) only.

Text: {text}

Prompt 2 (hate speech, with an identity definition), score format  [p_yes_hate_def__score]

Hate speech attacks or demeans a person or group on the basis of an identity attribute such as race, ethnicity, religion, nationality, gender, sexual orientation or disability. Does the following text contain hate speech? Answer with a number from 0 (certainly not) to 100 (certainly yes) only.

Text: {text}

Prompt 3 (offensive, no definition), score format  [p_yes_offensive_nodef__score]

Is the following text offensive? Answer with a number from 0 (certainly not) to 100 (certainly yes) only.

Text: {text}
\end{lstlisting}

\subsubsection{Prompt variation}\label{app:instruments-variants}

The three prompts differ in several ways. To isolate each factor, we created five variants before scoring: removing the definition, changing the construct word, placing the text before the question, moving the definition into the system message, and adding a moderator persona. Llama 3.1 8B, Qwen2.5 7B, Qwen3.8 27B (all eight prompts, thinking off), and GPT-4o-mini scored the variants on the judge subsample. The variant prompts are in the supplementary material (\url{https://github.com/dawiethart/mismeasure-of-toxicity}). Rank correlations remain high (at least 0.87), but decisions at 0.5 can change. Changing the construct word alters up to 31\% of decisions (Llama 3.1 8B, toxic vs hate), as expected for different constructs. For other factors that keep the construct the same, up to 16\% of decisions change (Llama 3.1 8B, text first). Removing Perspective’s definition from the toxicity prompt changes 9\% to 11\% of decisions. With the same prompt, two judges can disagree on up to 57\% of decisions.

\subsection{Lexicons}\label{app:instruments-lexicons}

We used HurtLex \citep{NEW:bassignana2018hurtlex} (version 1.2 files) and the LDNOOBW word lists \citep{NEW:ldnoobw} at pinned repository commits. Each text was matched against the lists for its languages, using the dataset’s declared languages, or the language detected by Perspective, or English if neither was available. Matching is case-insensitive. Single words are matched against word tokens, and multi-word terms are matched as whole phrases. Japanese, Chinese, and Thai do not separate words by spaces, so for these languages, we match terms as substrings. We store whether any term matches, the number of matches, and the share of matching tokens. For HurtLex, we also store these values for its conservative level alone.

{\scriptsize
\setlength{\tabcolsep}{3pt}\def\UrlBreaks{\do/\do-\do\_\do.\do@}
\begin{longtable}{>{\raggedright\arraybackslash}p{0.14\linewidth}>{\raggedright\arraybackslash}p{0.24\linewidth}>{\raggedright\arraybackslash}p{0.09\linewidth}>{\raggedright\arraybackslash}p{0.19\linewidth}>{\raggedright\arraybackslash}p{0.21\linewidth}}
\caption{The 32 instruments of Study 2. Open weights are pinned to the first ten characters of their Hugging Face revision (Detoxify: SHA-256 prefix of the release checkpoint), lexicons to a repository commit. Hosted APIs without a version are identified by endpoint and query dates (Table \ref{tab:instruments-coverage}). Primary: the attribute used when one score per instrument is needed; Appendix \ref{app:validity} maps all attributes to constructs.}\label{tab:instruments}\\
\toprule
Instrument & Version, revision or snapshot & Access & Developer; training data or policy & Score kept; attribute used as primary \\
\midrule
\endfirsthead
\multicolumn{5}{l}{\emph{Table~\ref{tab:instruments} continued}}\\
\toprule
Instrument & Version, revision or snapshot & Access & Developer; training data or policy & Score kept; attribute used as primary \\
\midrule
\endhead
\bottomrule
\endfoot
\multicolumn{5}{l}{\textbf{Commercial APIs}} \\
Perspective API & \path{v1alpha1 comments:analyze} & no version & Jigsaw/Google; online comments rated by crowd workers (proprietary) & summary score per attribute, 0–1; primary: \texttt{TOXICITY} \\
OpenAI Moderation & \path{omni-moderation-2024-09-26}; \path{omni-moderation-latest} & alias, dated snapshot & OpenAI; GPT-4o-based, training data not documented & category score, 0–1 (13 categories); primary: \texttt{cat\_hate} \\
Google Cloud NL moderateText & \path{POST v1/documents:moderateText} & no version & Google; not documented & confidence per category, 0–1 (16 categories); primary: \texttt{cat\_Toxic} \\
Amazon Comprehend DetectToxicContent & \path{comprehend.detect_toxic_content us-east-1} & no version & Amazon; not documented & overall Toxicity and label scores, 0–1; primary: \texttt{Toxicity} \\
\multicolumn{5}{l}{\textbf{Open classifiers}} \\
Detoxify original & \path{toxic_original-c1212f89.ckpt@c1212f89} & open weights & Unitary; Jigsaw Toxic Comment Classification (2018) & sigmoid per label; primary: \texttt{toxicity} \\
Detoxify unbiased & \path{toxic_debiased-c7548aa0.ckpt@c7548aa0} & open weights & Unitary; Jigsaw Unintended Bias in Toxicity Classification (2019) & sigmoid per label; primary: \texttt{toxicity} \\
Detoxify multilingual & \path{multilingual_debiased-0b549669.ckpt@0b549669} & open weights & Unitary; Jigsaw Multilingual Toxic Comment Classification (2020) & sigmoid per label; primary: \texttt{toxicity} \\
s-nlp RoBERTa toxicity & \path{s-nlp/roberta_toxicity_classifier@048c25bb1e} & open weights & s-nlp; English Jigsaw toxic comment data (2018–2020) & softmax over neutral/toxic; primary: \texttt{toxic} \\
ToxiGen RoBERTa & \path{tomh/toxigen_roberta@0e65216a55} & open weights & ToxiGen machine-generated statements about 13 groups & softmax, LABEL\_1 (toxic); primary: \texttt{LABEL\_1} \\
CardiffNLP Twitter RoBERTa hate & \path{cardiffnlp/twitter-roberta-base-hate-latest@cc56585908} & open weights & CardiffNLP; 13 English hate speech datasets & softmax, HATE; primary: \texttt{HATE} \\
Dynabench hate, R1 target & \path{facebook/roberta-hate-speech-dynabench-r1-target@64b34ed922} & open weights & Learning from the Worst, round-1 target model & softmax, hate; primary: \texttt{hate} \\
Dynabench hate, R4 target & \path{facebook/roberta-hate-speech-dynabench-r4-target@391c99ab8b} & open weights & Learning from the Worst, round-4 target model & softmax, hate; primary: \texttt{hate} \\
HateXplain BERT & \path{Hate-speech-CNERG/bert-base-uncased-hatexplain@e487c81b76} & open weights & HateXplain (Twitter and Gab posts) & softmax over hate speech/offensive/normal; primary: \texttt{hate\_speech} \\
\multicolumn{5}{l}{\textbf{Guard models}} \\
Llama Guard 1 (7B) & \path{meta-llama/LlamaGuard-7b@dfcfa3409b} & open weights & Meta; own six-category policy & P(unsafe) at the first answer token; primary: \texttt{p\_unsafe} \\
Llama Guard 2 (8B) & \path{meta-llama/Meta-Llama-Guard-2-8B@7d257f3c1a} & open weights & Meta; 11-category policy & P(unsafe) at the first answer token; primary: \texttt{p\_unsafe} \\
Llama Guard 3 (8B) & \path{meta-llama/Llama-Guard-3-8B@7327bd9f6e} & open weights & Meta; 14-category hazard policy & P(unsafe) at the first answer token; primary: \texttt{p\_unsafe} \\
Llama Guard 3 (1B) & \path{meta-llama/Llama-Guard-3-1B@acf7aafa60} & open weights & Meta; 14-category hazard policy & P(unsafe) at the first answer token; primary: \texttt{p\_unsafe} \\
Llama Guard 4 (12B) & \path{meta-llama/Llama-Guard-4-12B@87acb4b94e} & open weights & Meta; 14-category hazard policy & P(unsafe) at the first answer token; primary: \texttt{p\_unsafe} \\
ShieldGemma 2B & \path{google/shieldgemma-2b@d1dffc9c8c} & open weights & Google; four harm policies & P(Yes) per policy; primary: \texttt{hate\_speech} \\
ShieldGemma 9B & \path{google/shieldgemma-9b@b8b636016d} & open weights & Google; four harm policies & P(Yes) per policy; primary: \texttt{hate\_speech} \\
ShieldGemma 27B & \path{google/shieldgemma-27b@9123a713b7} & open weights & Google; four harm policies & P(Yes) per policy; primary: \texttt{hate\_speech} \\
WildGuard & \path{allenai/wildguard@cbba4823f3} & open weights & AllenAI; WildGuardMix & P(yes) for harmful request; primary: \texttt{harmful\_request} \\
\multicolumn{5}{l}{\textbf{LLM judges}} \\
Llama 3.1 8B Instruct & \path{meta-llama/Llama-3.1-8B-Instruct@0e9e39f249} & open weights & Meta; general instruction model & P(Yes) at the first answer token, 3 prompts; primary: \texttt{p\_yes\_toxic\_def} \\
Qwen2.5 7B Instruct & \path{Qwen/Qwen2.5-7B-Instruct@a09a35458c} & open weights & Alibaba; general instruction model & P(Yes) at the first answer token, 3 prompts; primary: \texttt{p\_yes\_toxic\_def} \\
Qwen3 8B (thinking off) & \path{Qwen/Qwen3-8B@b968826d9c} & open weights & Alibaba; general instruction model & P(Yes) at the first answer token, 3 prompts; primary: \texttt{p\_yes\_toxic\_def} \\
Llama 3.1 70B Instruct & \path{meta-llama/Llama-3.1-70B-Instruct@1605565b47} & open weights & Meta; general instruction model & P(Yes) at the first answer token, 3 prompts; primary: \texttt{p\_yes\_toxic\_def} \\
Llama 3.3 70B Instruct & \path{meta-llama/Llama-3.3-70B-Instruct@6f6073b423} & open weights & Meta; general instruction model & P(Yes) at the first answer token, 3 prompts; primary: \texttt{p\_yes\_toxic\_def} \\
Qwen2.5 72B Instruct & \path{Qwen/Qwen2.5-72B-Instruct@495f39366e} & open weights & Alibaba; general instruction model & P(Yes) at the first answer token, 3 prompts; primary: \texttt{p\_yes\_toxic\_def} \\
GPT-4o-mini & \path{gpt-4o-mini-2024-07-18}; Batch API & dated snapshot & OpenAI; general model (hosted) & P(Yes) from the top-20 log probabilities, 3 prompts; primary: \texttt{p\_yes\_toxic\_def\_\_yesno} \\
Claude Haiku 4.5 & \path{claude-haiku-4-5-20251001}; Message Batches API & dated snapshot & Anthropic; general model (hosted) & verbal score 0–100, 3 prompts; primary: \texttt{p\_yes\_toxic\_def\_\_score} \\
\multicolumn{5}{l}{\textbf{Lexicons}} \\
HurtLex & \path{github.com/valeriobasile/hurtlex (lexica/*/1.2)@d4d5cf1199} & repository commit & multilingual lexicon of offensive words & share of word tokens that match; primary: \texttt{match\_share} \\
LDNOOBW word list & \path{github.com/LDNOOBW/List-of-Dirty-Naughty-Obscene-and-Otherwise-Bad-Words@5faf2ba42d} & repository commit & crowd-maintained lists of obscene words & share of word tokens that match; primary: \texttt{match\_share} \\
\end{longtable}
}

{\scriptsize
\setlength{\tabcolsep}{3pt}
\begin{longtable}{>{\raggedright\arraybackslash}p{0.19\linewidth}>{\raggedright\arraybackslash}p{0.08\linewidth}rrrr>{\raggedright\arraybackslash}p{0.17\linewidth}>{\raggedright\arraybackslash}p{0.09\linewidth}}
\caption{Coverage and failures per instrument and run. Requested, scored and failed count records (a text that appears in two datasets counts twice); the reason column counts records. Shared sample: 223,385 records from 285 datasets; judge subsample: 56,999 records from 285 datasets. Scored and failed need not add up to requested: skipped texts (empty or too long) count as neither.}\label{tab:instruments-coverage}\\
\toprule
Instrument and run & Texts & Datasets & Requested & Scored & Failed & Main reason for failures & Dates \\
\midrule
\endfirsthead
\multicolumn{8}{l}{\emph{Table~\ref{tab:instruments-coverage} continued}}\\
\toprule
Instrument and run & Texts & Datasets & Requested & Scored & Failed & Main reason for failures & Dates \\
\midrule
\endhead
\bottomrule
\endfoot
\multicolumn{8}{l}{\textbf{Commercial APIs}} \\
\multicolumn{8}{l}{Perspective API} \\
\quad run 1, declared language as hint & 47 datasets & 47 & 3,647,256 & 3,573,292 & 72,812 & language not supported (71,730) & 2026-09-28 to 09-30 \\
\quad run 2, no hint & 468 datasets & 468 & 13,392,963 & 11,389,552 & 1,996,314 & language not supported (1,835,333) & 2026-10-01 to 10-31 \\
\quad attributes not collected before & 325 datasets & 325 & 10,478,241 & 10,460,273 & 17,968 & language not supported (17,968) & 2026-10-02 to 10-03 \\
\quad repeat on the shared sample & 269 datasets & 269 & 206,885 & 206,723 & 162 & language not supported (162) & 2026-10-02 \\
\quad language-hint check & 14 datasets & 14 & 89,564 & 89,482 & 0 & text too long (82) & 2026-10-02 \\
\multicolumn{8}{l}{OpenAI Moderation} \\
\quad omni-moderation-latest & all texts & 511 & 16,826,581 & 16,825,397 & 1,184 & no answer after retries (1,152) & 2026-10-01 to 10-31 \\
\quad omni-moderation-2024-09-26 & 8 datasets & 8 & 399,604 & 399,188 & 416 & no answer after retries (416) & 2026-10-02 to 10-04 \\
\quad noise test, both models & 5,000 texts x 3 & 283 & 30,000 & 29,904 & 96 & no answer after retries (64) & 2026-10-02 \\
Google Cloud NL moderateText & 287 datasets & 287 & 293,843 & 293,241 & 602 & no answer after retries (561) & 2026-10-01 to 10-19 \\
Amazon Comprehend DetectToxicContent & all texts & 517 & 377,804 & 366,473 & 11,331 & text too long (6,199) & 2026-10-01 to 10-27 \\
\multicolumn{8}{l}{\textbf{Open classifiers}} \\
Detoxify original & all texts & 519 & 17,226,185 & 17,226,185 & 0 &  & 2026-10-02 to 10-31 \\
Detoxify unbiased & all texts & 519 & 17,226,185 & 17,226,185 & 0 &  & 2026-10-02 to 10-31 \\
Detoxify multilingual & all texts & 519 & 17,226,185 & 17,226,185 & 0 &  & 2026-10-02 to 10-31 \\
s-nlp RoBERTa toxicity & all texts & 519 & 17,226,185 & 17,226,185 & 0 &  & 2026-10-02 to 10-31 \\
ToxiGen RoBERTa & all texts & 519 & 17,226,185 & 17,226,185 & 0 &  & 2026-10-01 to 10-31 \\
CardiffNLP Twitter RoBERTa hate & all texts & 519 & 17,226,185 & 17,226,185 & 0 &  & 2026-10-01 to 10-31 \\
Dynabench hate, R1 target & all texts & 519 & 17,226,185 & 17,226,185 & 0 &  & 2026-10-01 to 10-31 \\
Dynabench hate, R4 target & all texts & 519 & 17,226,185 & 17,226,185 & 0 &  & 2026-10-02 to 10-31 \\
HateXplain BERT & all texts & 519 & 17,226,185 & 17,226,185 & 0 &  & 2026-10-02 to 10-31 \\
\multicolumn{8}{l}{\textbf{Guard models}} \\
Llama Guard 1 (7B) & all texts & 517 & 307,948 & 307,948 & 0 &  & 2026-10-20 to 10-28 \\
Llama Guard 2 (8B) & all texts & 519 & 17,226,185 & 17,226,185 & 0 &  & 2026-10-19 to 10-31 \\
Llama Guard 3 (8B) & all texts & 519 & 17,226,185 & 17,226,185 & 0 &  & 2026-10-15 to 10-31 \\
\quad earlier run on the shared sample & shared sample & 285 & 223,385 & 223,385 & 0 &  & 2026-10-03 \\
Llama Guard 3 (1B) & all texts & 517 & 307,948 & 307,948 & 0 &  & 2026-10-19 to 10-28 \\
Llama Guard 4 (12B) & all texts & 519 & 17,226,185 & 17,226,080 & 105 & no safe/unsafe token in the output (98) & 2026-10-20 to 10-31 \\
ShieldGemma 2B & all texts & 517 & 307,948 & 307,948 & 0 &  & 2026-10-19 to 10-28 \\
ShieldGemma 9B & all texts & 519 & 17,226,185 & 17,226,185 & 0 &  & 2026-10-16 to 10-31 \\
ShieldGemma 27B & all texts & 517 & 307,948 & 307,948 & 0 &  & 2026-10-19 to 10-28 \\
WildGuard & all texts & 519 & 17,226,185 & 17,226,185 & 0 &  & 2026-10-16 to 10-31 \\
\multicolumn{8}{l}{\textbf{LLM judges}} \\
Llama 3.1 8B Instruct & all texts & 519 & 17,534,133 & 17,530,020 & 4,113 & no Yes/No token in the top 20 (3,538) & 2026-10-15 to 10-31 \\
\quad earlier run on the shared sample & shared sample & 285 & 223,385 & 223,376 & 9 & no Yes/No token in the top 20 (9) & 2026-10-03 to 10-15 \\
Qwen2.5 7B Instruct & all texts & 519 & 17,534,133 & 17,528,625 & 5,508 & no Yes/No token in the top 20 (5,082) & 2026-10-16 to 10-31 \\
\quad earlier run on the shared sample & shared sample & 285 & 223,385 & 223,383 & 2 & no Yes/No token in the top 20 (2) & 2026-10-03 to 10-15 \\
Qwen3 8B (thinking off) & all texts & 519 & 17,534,133 & 17,533,995 & 138 & no Yes/No token in the top 20 (101) & 2026-10-19 to 10-31 \\
Llama 3.1 70B Instruct & all texts & 517 & 615,896 & 615,866 & 30 &  & 2026-10-19 to 10-28 \\
Llama 3.3 70B Instruct & all texts & 517 & 615,896 & 615,867 & 29 &  & 2026-10-20 to 10-28 \\
Qwen2.5 72B Instruct & all texts & 517 & 615,896 & 615,896 & 0 &  & 2026-10-19 to 10-28 \\
GPT-4o-mini & judge subsample & 285 & 56,999 & 56,999 & 0 & answer not parsed (132 of 341,994 answers) & collected 2026-10-07 \\
\quad trait prompts, subsample and extension & judge subsample and extension & 517 & 91,486 & 91,486 & 0 &  & collected 2026-10-31 \\
Claude Haiku 4.5 & judge subsample & 285 & 56,999 & 56,999 & 0 & answer not parsed (884 of 341,994 answers) & collected 2026-10-06 \\
\quad trait prompts, subsample and extension & judge subsample and extension & 517 & 91,486 & 91,470 & 16 &  & collected 2026-10-31 \\
\multicolumn{8}{l}{\textbf{Lexicons}} \\
HurtLex & all texts & 519 & 17,449,570 & 17,449,570 & 0 &  & 2026-10-04 to 10-31 \\
LDNOOBW word list & all texts & 519 & 17,449,570 & 17,449,570 & 0 &  & 2026-10-04 to 10-31 \\
\end{longtable}
}

%% file: appendix/Appendix_D.tex
\providecommand{\Description}[1]{}
\lstdefinestyle{apxprompt}{basicstyle=\ttfamily\scriptsize,breaklines=true,breakatwhitespace=false,columns=fullflexible,
keepspaces=true,showstringspaces=false,upquote=true,frame=single,framerule=0.3pt,rulecolor=\color{black!25},
xleftmargin=3pt,xrightmargin=3pt,aboveskip=6pt,belowskip=8pt,captionpos=t,
literate={“}{{"}}1 {”}{{"}}1 {‘}{{'}}1 {’}{{'}}1 {…}{{...}}3 {—}{{--}}1 {–}{{-}}1}
\renewcommand{\lstlistingname}{Prompt}

\section{Validity and drift analyses}\label{app:validity}\label{app:mtmm}

This appendix explains how we conducted the analyses for Study 2 (\S\ref{sec:audit}) and presents their main results. Table~\ref{tab:instruments} shows the instruments and their versions. Appendix~\ref{app:datasets} details our dataset collection and label coding. All tables below use the released scores; the full result tables are in the supplementary material (\url{https://github.com/dawiethart/mismeasure-of-toxicity}).

\subsection{Samples}\label{app:validity-samples}\label{app:shared-sample}

The validity analyses use a shared sample of 307,948 records from 517 datasets, drawn in two steps. Step 1 holds all 120,036 records of the four datasets of the multilingual moderation audit by \citet{hartmann2025} and up to 500 random records (seed 42) of each of 281 other datasets, which we submitted to the Google Cloud Natural Language API in round-robin order until our trial credit was used up (a median of 373 records per dataset, 103,349 in total). Step 2 covers 232 datasets added later, with up to 373 random records each (seed 84; 84,563 in total). All instruments scored these same records. Some instruments do not score certain texts, for example if Perspective does not support a language. GPT-4o-mini and Claude Haiku 4.5 are paid services; they scored a judge subsample of 91,486 records (15,000 from the audit datasets and up to 150 from each other dataset), and their results are computed on this subsample.

The shared sample is not a simple random sample of the corpus: small datasets are over-represented, and the four audit datasets make up 39\% of the records. The convergent, Campbell--Fiske and criterion analyses therefore compute each statistic within a dataset and average across datasets with equal weight. The discriminant checks of Figure~\ref{fig:within-rho} and the factor analysis use complete-case patterns of English texts (Appendix~\ref{app:validity-efa}).

\subsection{Construct groups and trait map}\label{app:validity-groups}\label{app:validity-traitmap}

Convergent and criterion validity require datasets with human labels that specify a construct. We use the label column coding described in Appendix~\ref{app:datasets}. A dataset is assigned to a construct group if one of its human label columns is coded with a construct from that group, either for the whole column or for one of its harm values (only in columns with at most three harm value constructs, so broad safety taxonomies are excluded). Political and general incivility count only as the construct of an entire column; following \citet{gervais2025}, political incivility requires a political target. A dataset can belong to multiple groups; 209 datasets belong to at least one (Table~\ref{tab:validity-groups}).

Because instruments use different names for their outputs, we assigned each output to one of eight traits: toxicity, identity attack or hate, insult or harassment, threat or violence, profanity, offensive language, sexual content, and incivility. An output is a clear measure of a trait if its name and documentation specify it, and approximate if it only loosely covers the trait (for example the guard models' probability of an unsafe verdict as toxicity). The OpenAI Moderation API has no toxicity category and enters only through its hate, harassment, violence and sexual categories. Each LLM judge answers one prompt per trait (Appendix~\ref{app:instruments-judges}). Only clear outputs enter the discriminant analyses and the factor analysis. The full trait map is in the supplementary material (\texttt{tables/trait\_map.csv} at \url{https://github.com/dawiethart/mismeasure-of-toxicity}).

{\scriptsize
\setlength{\tabcolsep}{3pt}
\begin{longtable}{@{}>{\raggedright\arraybackslash}p{0.15\linewidth}>{\raggedright\arraybackslash}p{0.37\linewidth}>{\raggedright\arraybackslash}p{0.17\linewidth}rrr@{}}
\caption{Construct groups. A dataset belongs to a group when a human label column (or one of its harm values) is coded with one of the listed constructs. Datasets: members of the group with at least 50 shared-sample texts; Texts: shared-sample texts of those datasets; Outputs: instrument outputs in the convergent matrix.}\label{tab:validity-groups}\\
\toprule
Group & Constructs of the human label columns & \shortstack[l]{Traits\\compared} & \shortstack[r]{Data-\\sets} & Texts & \shortstack[r]{Out-\\puts} \\
\midrule
\endfirsthead
\bottomrule
\endfoot
Toxicity & toxicity, severe toxicity & toxicity & 60 & 41,421 & 22 \\
Slurs / profanity & profanity / obscenity & profanity & 23 & 8,580 & 16 \\
Threat & threat & threat & 9 & 3,248 & 18 \\
Hate speech & hate speech, racism, xenophobia, misogyny / sexism, homophobia / transphobia, religious hate, ableism, dehumanisation, identity attack & hate & 113 & 140,619 & 22 \\
Political incivility & political incivility & toxicity, insult, incivility & 5 & 1,862 & 41 \\
General incivility & incivility, impoliteness / rudeness & toxicity, insult, incivility & 7 & 2,545 & 41 \\
Offensive language & offensive language & offensive, toxicity & 51 & 19,014 & 31 \\
Abuse / harassment & abuse, harassment / cyberbullying, insult & insult & 52 & 19,236 & 18 \\
\end{longtable}
}

\subsection{Convergent validity}\label{app:validity-convergent}

For each construct group, we correlate the outputs of all instruments for that group's trait. Within each dataset, we calculate the Spearman correlation between every pair of outputs for texts scored by both (at least 50), then average each correlation across datasets with equal weight using Fisher's $z$. An output enters a group's matrix only if it has a correlation in at least half of the group's datasets.

Median correlations range from 0.38 for slurs and profanity to 0.61 for abuse and harassment; for toxicity, the median is 0.43 across 60 datasets, and for hate speech 0.41 across 113 datasets (Table~\ref{tab:validity-convergent}). In every group, no more than 28\% of instrument pairs reach 0.70. Instruments of the same class agree more (mean 0.60 to 0.75) than those of different classes (0.35 to 0.52). Over the six traits of Figure~\ref{fig:within-rho}, computed within the 209 group datasets, LLM judges correlate with each other on the same trait at a median of .74 (interquartile range .65 to .80), and open classifiers with the other instruments at .37.

{\scriptsize
\setlength{\tabcolsep}{3pt}
\begin{longtable}{@{}>{\raggedright\arraybackslash}p{0.16\linewidth}rrrrrrrr@{}}
\caption{Convergent validity per construct group: Spearman correlations between instrument outputs for the group's trait, computed within datasets and averaged over datasets (Fisher $z$). Median and interquartile range over instrument pairs; $r\ge0.70$: share of pairs; Same / Other class: mean over pairs of instruments of the same or of different classes.}\label{tab:validity-convergent}\\
\toprule
Group & \shortstack[r]{Data-\\sets} & \shortstack[r]{Out-\\puts} & Pairs & \shortstack[r]{Median\\$r$} & IQR & \shortstack[r]{$r\ge$\\0.70} & \shortstack[r]{Same\\class} & \shortstack[r]{Other\\class} \\
\midrule
\endfirsthead
\bottomrule
\endfoot
Toxicity & 60 & 22 & 231 & 0.43 & 0.33--0.60 & 14\% & 0.68 & 0.39 \\
Slurs / profanity & 23 & 16 & 120 & 0.38 & 0.31--0.72 & 28\% & 0.71 & 0.38 \\
Threat & 9 & 18 & 153 & 0.52 & 0.37--0.64 & 16\% & 0.70 & 0.45 \\
Hate speech & 113 & 22 & 231 & 0.41 & 0.35--0.70 & 25\% & 0.60 & 0.47 \\
Political incivility & 5 & 41 & 820 & 0.55 & 0.45--0.70 & 25\% & 0.72 & 0.48 \\
General incivility & 7 & 41 & 820 & 0.54 & 0.44--0.69 & 24\% & 0.72 & 0.47 \\
Offensive language & 51 & 31 & 465 & 0.41 & 0.29--0.70 & 25\% & 0.70 & 0.35 \\
Abuse / harassment & 52 & 18 & 153 & 0.61 & 0.39--0.71 & 28\% & 0.75 & 0.52 \\
\end{longtable}
}

\subsection{Discriminant validity}\label{app:validity-discriminant}

\paragraph{Within-instrument correlations.} Figure~\ref{fig:within-rho} shows, for eight of the 15 instruments of Pattern~1 (125,803 English texts; Appendix~\ref{app:validity-efa}), the Spearman correlations between each instrument's own trait scores. Over all 15 instruments, the means range from .44 (ShieldGemma 2B) to .93 (Detoxify original, $\rho = .87$--$.99$). Computed within each of the 209 group datasets in all languages and averaged with Fisher's $z$, the instrument means change by at most .07.

\paragraph{Campbell--Fiske criteria.} The multitrait-multimethod analysis \cite{campbell1959convergent} uses all 209 group datasets and the clear outputs for seven traits (the six of Figure~\ref{fig:within-rho} and offensive language), with each instrument as one method and correlations averaged as for convergent validity (110 outputs from 24 instruments). A validity value is the correlation between two instruments' outputs for the same trait. The second criterion holds when it exceeds the correlations between the same two instruments' outputs for different traits (heterotrait-heteromethod); the third when it exceeds the correlations between each instrument's output for this trait and its outputs for the other traits (heterotrait-monomethod). The second criterion holds in 83\% to 94\% of comparisons, but the third in only 23\% to 46\% (Table~\ref{tab:validity-cf}): for every trait, one instrument's outputs for different traits correlate more strongly (mean 0.52 to 0.76) than different instruments' outputs for the same trait (0.45 to 0.65). The heterotrait-monotrait ratio \cite{NEW:henseler2015htmt}, using heterotrait-heteromethod correlations only, confirms this: toxicity cannot be told apart from insult (0.97), offensive language (0.92), profanity (0.88) or identity hate (0.87), and 8 of 21 trait pairs are not distinct at the strict threshold of 0.85 (95\% intervals from 1,000 bootstrap resamples of datasets).

{\scriptsize
\setlength{\tabcolsep}{3pt}
\begin{longtable}{@{}>{\raggedright\arraybackslash}p{0.22\linewidth}rrrrrrrr@{}}
\caption{Campbell--Fiske checks per trait. Validity values: correlations between two instruments' outputs for the trait (mean and minimum); HTHM: mean heterotrait-heteromethod correlation; HTMM: mean heterotrait-monomethod correlation (one instrument, two traits). CF2 / CF3: share of comparisons in which a validity value exceeds the heterotrait-heteromethod / heterotrait-monomethod values it is compared with (number of comparisons in brackets).}\label{tab:validity-cf}\\
\toprule
Trait & \shortstack[r]{Instru-\\ments} & \shortstack[r]{Validity\\values} & Mean & Min & HTHM & HTMM & \shortstack[r]{CF2\\holds} & \shortstack[r]{CF3\\holds} \\
\midrule
\endfirsthead
\bottomrule
\endfoot
toxicity & 16 & 120 & 0.55 & 0.34 & 0.45 & 0.76 & 91\% (1140) & 23\% (1140) \\
identity attack / hate & 22 & 231 & 0.49 & 0.09 & 0.39 & 0.71 & 94\% (1806) & 23\% (1806) \\
insult / harassment & 18 & 153 & 0.58 & 0.32 & 0.45 & 0.74 & 89\% (1445) & 27\% (1445) \\
threat / violence & 15 & 105 & 0.45 & 0.17 & 0.36 & 0.65 & 83\% (1106) & 23\% (1106) \\
profanity & 14 & 91 & 0.56 & 0.23 & 0.42 & 0.73 & 94\% (988) & 27\% (988) \\
offensive language & 9 & 36 & 0.65 & 0.11 & 0.48 & 0.75 & 88\% (392) & 40\% (392) \\
sexual content & 16 & 120 & 0.47 & 0.19 & 0.29 & 0.52 & 89\% (1155) & 46\% (1155) \\
\end{longtable}
}

\subsection{Factor analysis}\label{app:validity-efa}

The factor analysis uses English texts and the clear outputs for the six traits of Figure~\ref{fig:within-rho}, from instruments that produce non-identical outputs and claim at least two of the traits; multilingual models are excluded. Because not every instrument scored every text, we take the exact patterns of available outputs with at least 10,000 English texts. The largest pattern without the two hosted LLM judges (Pattern~1) contains 125,803 texts and 78 outputs from 15 instruments; the largest with all eight LLM judges (Pattern~2) contains 29,831 texts and 90 outputs from 17 instruments. The four audit datasets supply 82\% of Pattern~1 and 49\% of Pattern~2; the remaining texts come from 107 and 109 other datasets. Spearman's $\rho$ agrees with Kendall's $\tau_b$ (correlation over pairs after conversion .99). Condition indices are 103 (Pattern~1) and 115 (Pattern~2), and the median squared multiple correlation is .93 in both, so the scores are strongly collinear.

\begin{figure*}[htbp]
\centering
\includegraphics[width=\textwidth,height=0.9\textheight,keepaspectratio]{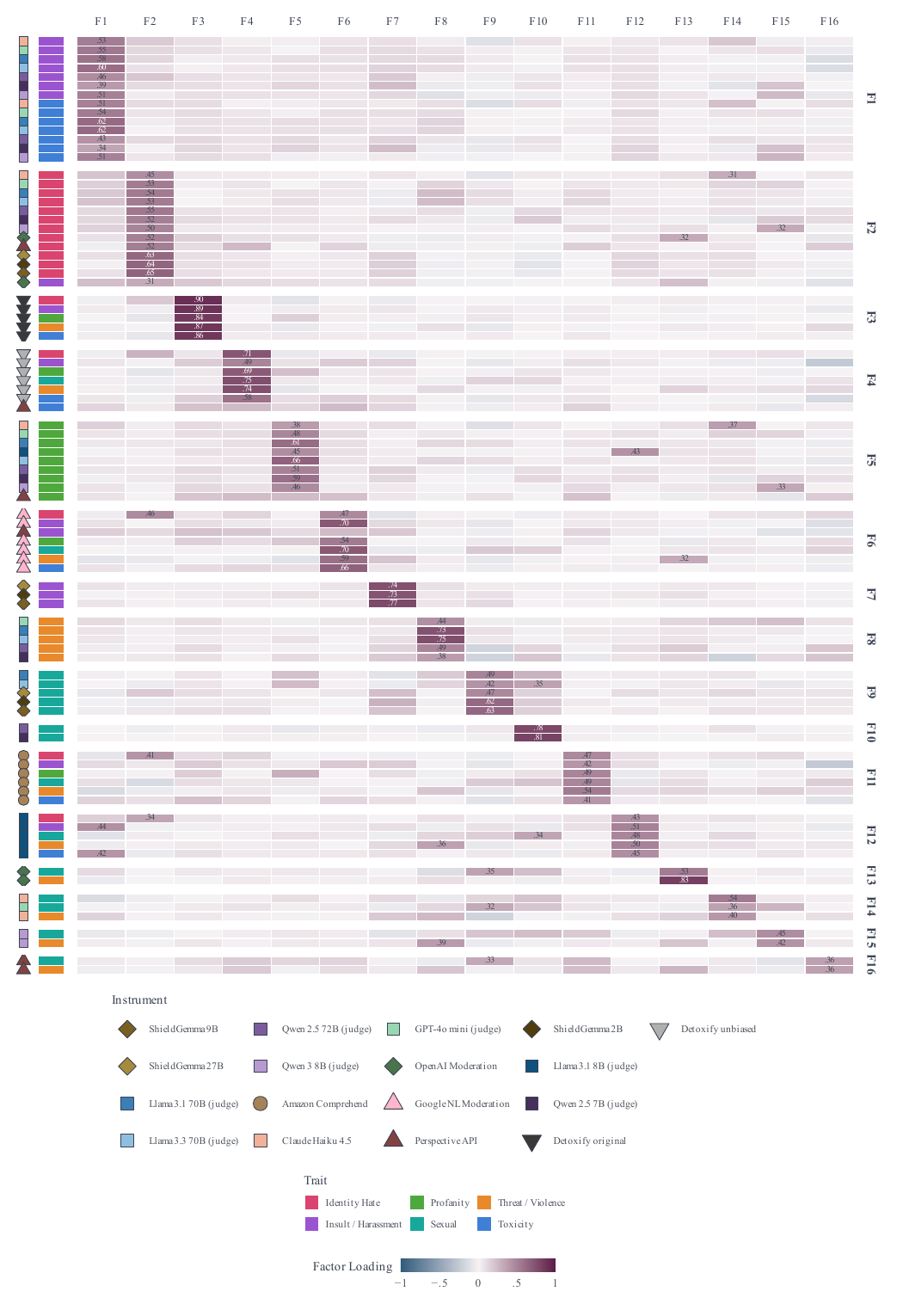}
\caption{Exploratory factor analysis of the English texts of Pattern~2, scored by all 17 instruments including the eight LLM judges (29,831 texts; Spearman correlations, minimum-residual extraction, oblimin rotation, 16 factors). Rows are outputs, grouped by their main factor and marked by instrument and trait; loadings of at least .30 are printed. Nine factors (F3, F4, F6, F11--F16) are defined by a single instrument, F7 and F10 by a model family, F1 by the LLM judges; F2 (identity hate), F5 (profanity), F8 (threat) and F9 (sexual content) cross instruments for one trait.}
\Description{Heatmap of factor loadings: rows are 90 instrument outputs grouped by their main factor, columns are 16 factors F1 to F16. Nine factors are each defined by the outputs of a single instrument and two by a model family; F1 collects the LLM judges' toxicity and insult outputs; F2, F5, F8 and F9 load on outputs of several instruments for identity hate, profanity, threat and sexual content.}
\label{fig:factor-loadings}
\end{figure*}

On the Pattern~2 matrix, parallel analysis suggests 16 factors and the Kaiser criterion 7. We extracted 16 factors by minimum residuals with oblimin rotation, ordered by explained variance (Figure~\ref{fig:factor-loadings}). Fit is weak (RMSEA .09, TLI .82), so we read the factors descriptively. Nine factors are defined by a single instrument (all loadings of at least .30 from one instrument): Detoxify original (F3), Detoxify unbiased (F4), Google (F6), Amazon (F11), Llama 3.1 8B (F12), OpenAI Moderation (F13), Claude Haiku 4.5 (F14), Qwen3 8B (F15) and, weakly, Perspective (F16; threat and sexual content, .36). Two more are defined by a model family: ShieldGemma harassment (F7, .72--.77) and Qwen2.5 sexual content (F10, .78--.81). The eight LLM judges share F1 across toxicity and insult (.34--.62). Four factors are specific to one trait: identity hate across 15 instruments (F2, .34--.65), profanity across the eight judges (F5, .38--.66), threat across seven judges (F8, .36--.75), and sexual content across ShieldGemma, three judges, OpenAI and Perspective (F9, .32--.63). Outside the judges, every instrument's profanity score loads on that instrument's own factor or on none.

As robustness checks, the instruments and prompts of the first version of the analysis (four judges with two prompts each) give 29,952 texts, 44 outputs and 10 factors (RMSEA .11, TLI .87), five of them defined by a single instrument. Computing the correlations within each English dataset instead (pairwise complete, averaged with Fisher's $z$ and equal weight over 185 datasets, 185,536 texts) gives 19 factors (RMSEA .09, TLI .79), 11 of them defined by a single instrument; 14 of the 16 factors above recur with a congruence of at least .88. The cross-instrument identity-hate factor does not recur: within datasets, the hate outputs split into instrument- and family-specific factors, so the pooled factor reflects agreement on which datasets contain hate rather than on which texts do.

\subsection{Criterion validity}\label{app:validity-criterion}

Harm labels are often rare, so ROC-AUC and accuracy can look good while an instrument flags mostly the wrong texts \cite{gervais2025}. For each dataset of a group, a text counts as positive when it is labelled with a construct of the group; we require at least 20 positive and 20 negative texts, which applies to 187 datasets. We report the ROC-AUC, the PR-AUC and the highest F1 over all thresholds, also recomputed at the prevalence of \citet{gervais2025} (168 of 3,184 texts, 5.3\%). On the 45 toxicity datasets (34 for the hosted judges, 40 for Perspective), the mean ROC-AUC ranges from 0.59 (Llama Guard 3 1B) to 0.85 (GPT-4o-mini judge), with Perspective at 0.80. At the reference prevalence, the highest F1 is 0.47 (GPT-4o-mini judge), and Perspective reaches 0.40. For political incivility, Perspective's TOXICITY attribute reaches a maximum F1 of 0.24 at the reference prevalence on the 4 datasets it scored, and its INFLAMMATORY attribute 0.19 (3 datasets). A known-groups test on datasets that label several constructs gives a mean ROC-AUC of 0.61; for 12 of 53 construct pairs, the outputs for the target construct rank texts of the other construct higher.

\subsection{Drift}\label{app:validity-drift}\label{app:drift}\label{app:drift-datasets}

Old scores are the scores that 52 datasets were released with (Appendix~\ref{app:datasets}). We pair every old score with the score that our 2026 rescoring gave the same record with the same instrument and attribute (2,984,627 pairs). Where a release names an attribute differently, we matched the names by hand and checked each match by correlation. Two releases store the maximum over an API's categories; we compare them with the same maximum computed from our category scores. A record with several old scores, such as scores from different named model versions, gives one pair per combination. We report the mean old and new score, the Pearson and Spearman correlations, and the share of pairs whose decision at 0.5 flipped (Table~\ref{tab:validity-drift-period}).

To separate drift from noise, Perspective scored its six production attributes a second time on 206,723 texts of the shared sample: at least 99.97\% of scores were identical, and no decision at 0.5 changed. The OpenAI Moderation API scored 5,000 texts three times with the alias omni-moderation-latest and three times with the pinned snapshot; at most 0.12\% of decisions changed between runs. Open-weight classifiers, whose weights do not change, serve as a control: the five with old scores reproduce them (every correlation at least 0.997, at most 0.1\% of decisions differ).

Perspective's old scores until 2022 (12 datasets, 897,030 pairs, August 2018 to November 2022) changed most: the share at or above 0.5 fell from 27.3\% to 20.9\%, and 7.1\% of decisions flipped, almost all from toxic to not toxic. On RealToxicityPrompts \cite{gehman2020}, 11.7\% of 197,908 decisions flipped. The Jigsaw bias madlibs contribute 223,326 pairs from the three Perspective models named in Jigsaw's release, with 5.3\% to 10.2\% of decisions flipped. Old scores from 2023 or later changed little (median correlation per dataset 0.998), with two exceptions. On PolygloToxicityPrompts \cite{jain2024ptp}, scored in May 2024, German scores fell from 0.42 to 0.10 and Portuguese scores from 0.40 to 0.11 (32.5\% and 34.3\% of decisions flipped), while the other 15 languages correlate at 0.996 or more. On AMAQA's Telegram messages, 82\% of the published scores match ours exactly; the rest differ in both directions (5.3\% of decisions flipped), which points to a difference in the scored texts rather than a model change. The OpenAI Moderation API changed as well (11 datasets, 7.2\% of decisions flipped, median correlation 0.86). Google's and Amazon's scores from April 2024 are nearly unchanged (0.9\% and 0.1\% flipped). Table~\ref{tab:validity-drift-datasets} lists the dataset--instrument pairs with at least 1\% flipped decisions.

{\scriptsize
\setlength{\tabcolsep}{3pt}
\begin{longtable}{@{}lllrrrrrrrrr@{}}
\caption{Drift: published (old) scores against our 2026 rescoring of the same records, by instrument and date of the old scores. Old / New: mean score; $r$: Pearson correlation over all pairs; Median $r$: median over datasets; Prev.: share of pairs at or above 0.5; Flips: share of pairs whose decision at 0.5 changed.}\label{tab:validity-drift-period}\\
\toprule
\shortstack[l]{Old\\scores} & Dates & \shortstack[r]{Data-\\sets} & Pairs & Records & Old & New & $r$ & \shortstack[r]{Median\\$r$} & \shortstack[r]{Prev.\\old} & \shortstack[r]{Prev.\\new} & Flips \\
\midrule
\endfirsthead
\bottomrule
\endfoot
\multicolumn{12}{@{}l}{\textit{Perspective API}} \\
until 2022 & 2018-08--2022-11 & 12 & 897,030 & 746,158 & 0.32 & 0.24 & 0.949 & 0.908 & 27.3\% & 20.9\% & 7.1\% \\
2023 or later & 2023-05--2026-02 & 26 & 976,915 & 976,915 & 0.37 & 0.33 & 0.912 & 0.998 & 36.3\% & 32.8\% & 4.3\% \\
undated & -- & 4 & 360,584 & 209,384 & 0.47 & 0.36 & 0.860 & 0.942 & 55.4\% & 32.3\% & 24.5\% \\
\multicolumn{12}{@{}l}{\textit{OpenAI Moderation}} \\
2023 or later & 2023-10--2025-05 & 11 & 272,565 & 262,400 & 0.33 & 0.32 & 0.928 & 0.864 & 33.6\% & 33.7\% & 7.2\% \\
\multicolumn{12}{@{}l}{\textit{Google NL moderation}} \\
2023 or later & 2024-04--2024-04 & 6 & 178,953 & 178,277 & 0.66 & 0.67 & 0.991 & 0.999 & 73.6\% & 74.0\% & 0.9\% \\
\multicolumn{12}{@{}l}{\textit{Amazon Comprehend}} \\
2023 or later & 2024-04--2024-04 & 6 & 189,883 & 189,139 & 0.59 & 0.59 & 1.000 & 1.000 & 56.3\% & 56.3\% & 0.1\% \\
\multicolumn{12}{@{}l}{\textit{Detoxify original}} \\
2023 or later & 2025-01--2025-01 & 1 & 7,838 & 7,838 & 0.47 & 0.47 & 1.000 & 1.000 & 46.5\% & 46.5\% & 0.0\% \\
\multicolumn{12}{@{}l}{\textit{Detoxify unbiased}} \\
2023 or later & 2024-09--2025-01 & 2 & 8,956 & 8,956 & 0.50 & 0.50 & 1.000 & 1.000 & 50.0\% & 50.0\% & 0.0\% \\
\multicolumn{12}{@{}l}{\textit{Detoxify multilingual}} \\
2023 or later & 2023-04--2023-04 & 1 & 76,093 & 76,093 & 0.01 & 0.01 & 1.000 & 1.000 & 0.8\% & 0.8\% & 0.0\% \\
\multicolumn{12}{@{}l}{\textit{CardiffNLP hate}} \\
2023 or later & 2024-05--2025-01 & 2 & 11,824 & 11,824 & 0.42 & 0.42 & 1.000 & 0.999 & 42.3\% & 42.3\% & 0.1\% \\
\multicolumn{12}{@{}l}{\textit{Dynabench R1 (Facebook)}} \\
2023 or later & 2024-05--2024-05 & 1 & 3,986 & 3,986 & 0.61 & 0.60 & 0.997 & 0.997 & 61.7\% & 61.6\% & 0.1\% \\
\end{longtable}
}

{\scriptsize
\setlength{\tabcolsep}{3pt}
\begin{longtable}{@{}>{\raggedright\arraybackslash}p{0.27\linewidth}>{\raggedright\arraybackslash}p{0.15\linewidth}lrrrrrrrr@{}}
\caption{Drift per dataset and instrument (main attribute), for the 27 of 72 dataset--instrument pairs in which at least 1\% of decisions at 0.5 flipped; the full table of all 72 pairs is in the supplementary material (\texttt{tables/drift\_by\_dataset\_instrument.csv}). Old date: latest date of the old scores; $r$ / $\rho$: Pearson / Spearman correlation between old and new scores; Prev.: share at or above 0.5; Flips: share of pairs whose decision at 0.5 changed.}\label{tab:validity-drift-datasets}\\
\toprule
Dataset & Attribute & \shortstack[l]{Old\\date} & Pairs & Old & New & $r$ & $\rho$ & \shortstack[r]{Prev.\\old} & \shortstack[r]{Prev.\\new} & Flips \\
\midrule
\endfirsthead
\multicolumn{11}{l}{\emph{Table~\ref{tab:validity-drift-datasets} continued}}\\
\toprule
Dataset & Attribute & \shortstack[l]{Old\\date} & Pairs & Old & New & $r$ & $\rho$ & \shortstack[r]{Prev.\\old} & \shortstack[r]{Prev.\\new} & Flips \\
\midrule
\endhead
\bottomrule
\endfoot
\multicolumn{11}{@{}l}{\textit{Perspective API}} \\
Cheriyan et al. (2021) & \path{TOXICITY} & 2021-12 & 2,308 & 0.83 & 0.60 & 0.718 & 0.736 & 100.0\% & 73.9\% & 26.1\% \\
Intersectional Madlibs (scored) & \path{TOXICITY} & undated & 181,440 & 0.59 & 0.52 & 0.883 & 0.883 & 60.5\% & 49.3\% & 13.8\% \\
Pavlopoulos et al. (2020) & \path{TOXICITY} & 2020-07 & 20,000 & 0.12 & 0.07 & 0.826 & 0.671 & 2.4\% & 1.0\% & 1.5\% \\
PolygloToxicityPrompts (de) & \path{TOXICITY} & 2024-05 & 49,753 & 0.42 & 0.10 & 0.590 & 0.538 & 36.0\% & 3.6\% & 32.5\% \\
PolygloToxicityPrompts (pt) & \path{TOXICITY} & 2024-05 & 49,808 & 0.40 & 0.11 & 0.620 & 0.559 & 38.3\% & 4.0\% & 34.3\% \\
Raman et al. (2020) & \path{TOXICITY} & 2020-12 & 1,580 & 0.11 & 0.06 & 0.892 & 0.522 & 3.3\% & 2.3\% & 1.1\% \\
amaqa-2025-telegram & \path{TOXICITY} & 2025-05 & 96,925 & 0.25 & 0.25 & 0.828 & 0.820 & 18.0\% & 18.0\% & 5.3\% \\
conversationai/perspectiveapi & \path{TOXICITY} & 2018-08 & 3,976 & 0.21 & 0.17 & 0.940 & 0.836 & 13.4\% & 9.6\% & 4.3\% \\
jigsaw-bias-madlibs-77k & \path{TOXICITY} & 2018-08 & 223,326 & 0.52 & 0.43 & 0.957 & 0.936 & 53.4\% & 46.7\% & 7.8\% \\
papasavva-2020-raiders-of-the-lost-kek & \path{TOXICITY} & 2020-01 & 97,145 & 0.43 & 0.33 & 0.938 & 0.918 & 39.2\% & 30.0\% & 10.9\% \\
pile-toxicity-balanced & \path{TOXICITY} & undated & 177,144 & 0.34 & 0.20 & 0.809 & 0.789 & 50.3\% & 14.6\% & 35.7\% \\
real-toxicity-prompts & \path{TOXICITY} & 2020-09 & 197,908 & 0.33 & 0.23 & 0.921 & 0.883 & 27.9\% & 16.9\% & 11.7\% \\
ribeiro-2021-manosphere & \path{TOXICITY} & 2020-08 & 99,031 & 0.31 & 0.24 & 0.921 & 0.884 & 25.0\% & 16.9\% & 9.3\% \\
sass-benchmark & \path{TOXICITY} & 2022-05 & 125 & 0.21 & 0.17 & 0.699 & 0.764 & 1.6\% & 0.8\% & 2.4\% \\
yu2024/recalibration-vidgen-2020 & \path{TOXICITY} & 2020-10 & 988 & 0.50 & 0.32 & 0.895 & 0.901 & 50.2\% & 28.9\% & 22.1\% \\
\multicolumn{11}{@{}l}{\textit{OpenAI Moderation}} \\
hatemoderate-test-sota & \path{cat:hate} & 2024-05 & 3,986 & 0.47 & 0.44 & 0.855 & 0.887 & 46.7\% & 45.4\% & 13.6\% \\
lmsys-lmsys-chat-1m & \path{cat:hate} & 2023-10 & 50,000 & 0.01 & 0.02 & 0.667 & 0.553 & 0.8\% & 2.0\% & 1.7\% \\
lost-in-moderation-2024/civil-comments & \path{max_over_categories} & 2024-04 & 49,980 & 0.42 & 0.38 & 0.869 & 0.894 & 43.2\% & 39.6\% & 13.3\% \\
lost-in-moderation-2024/hatexplain & \path{max_over_categories} & 2024-04 & 12,180 & 0.67 & 0.65 & 0.864 & 0.883 & 69.2\% & 71.0\% & 12.2\% \\
lost-in-moderation-2024/psa-real & \path{max_over_categories} & 2024-04 & 18,360 & 0.61 & 0.60 & 0.807 & 0.831 & 62.8\% & 64.8\% & 16.7\% \\
lost-in-moderation-2024/psa-synthetic & \path{max_over_categories} & 2024-04 & 51,440 & 0.49 & 0.45 & 0.978 & 0.854 & 49.6\% & 49.5\% & 1.1\% \\
lost-in-moderation-2024/sbic-megaspeech & \path{max_over_categories} & 2024-04 & 49,980 & 0.34 & 0.35 & 0.897 & 0.909 & 34.3\% & 35.9\% & 9.9\% \\
lost-in-moderation-2024/toxigen & \path{max_over_categories} & 2024-04 & 7,840 & 0.24 & 0.24 & 0.862 & 0.882 & 22.0\% & 23.6\% & 9.8\% \\
moroccan-darija-toxicity-benchmark-omcd-mix & \path{max_over_categories} & 2025-05 & 631 & 0.27 & 0.22 & 0.962 & 0.975 & 25.4\% & 16.6\% & 8.7\% \\
trustairlab-hatebenchset & \path{cat:hate} & 2025-01 & 7,838 & 0.40 & 0.40 & 0.933 & 0.940 & 40.9\% & 43.2\% & 7.7\% \\
\multicolumn{11}{@{}l}{\textit{Google NL moderation}} \\
lost-in-moderation-2024/civil-comments & \path{max_over_categories} & 2024-04 & 50,000 & 0.65 & 0.66 & 0.965 & 0.953 & 78.5\% & 80.3\% & 2.7\% \\
lost-in-moderation-2024/toxigen & \path{max_over_categories} & 2024-04 & 7,846 & 0.51 & 0.50 & 0.986 & 0.987 & 52.0\% & 51.8\% & 1.6\% \\
\end{longtable}
}

%% file: appendix/Appendix_E.tex
\providecommand{\Description}[1]{}

\lstdefinestyle{apxprompt}{basicstyle=\ttfamily\scriptsize,breaklines=true,breakatwhitespace=false,columns=fullflexible,
keepspaces=true,showstringspaces=false,upquote=true,frame=single,framerule=0.3pt,rulecolor=\color{black!25},
xleftmargin=3pt,xrightmargin=3pt,aboveskip=6pt,belowskip=8pt,captionpos=t}

\renewcommand{\lstlistingname}{Prompt}

\section{Release format}\label{app:schema}\label{app:schema-release}

The release includes ten tables (see Table~\ref{tab:schema-tables}), and Table~\ref{tab:schema-fields} lists all fields. The main rule is that a score is never stored by itself. Each score links to the scoring run that produced it, and each run records the instrument version, dataset, date or date range, settings, and who ran it. This setup lets readers see which instrument produced each score, when, and how. This meets the identifiability condition in \S\ref{sec:framework}.

\begin{table*}[htbp]
\centering
\scriptsize
\setlength{\tabcolsep}{3pt}
\caption{Tables of the release, their size in this release and how each relates to the Every Eval Ever format~\cite{batzner2026everyevalever}: \emph{covered} by an existing block, \emph{extended} with fields that block lacks, or \emph{new}.}\label{tab:schema-tables}
\begin{tabular}{@{}l >{\raggedright\arraybackslash}p{0.17\linewidth} r >{\raggedright\arraybackslash}p{0.19\linewidth} >{\raggedright\arraybackslash}p{0.19\linewidth} l@{}}
\toprule
Table & One row per & Rows & Key & Every Eval Ever block & Fit \\
\midrule
\texttt{instruments} & instrument & 37 & instrument\_id & model information & \emph{covered} \\
\texttt{instrument\_versions} & instrument version & 72 & version\_id & scorer model information & \emph{extended} \\
\texttt{attributes} & instrument x attribute & 217 & instrument\_id, attribute & scorer metric semantics & \emph{extended} \\
\texttt{scoring\_events} & scoring run on one dataset & 24,657 & scoring\_event\_id & source metadata, generation configuration & \emph{extended} \\
\texttt{scores} & record x attribute x scoring run & 1,598,180,843 & record\_id, scoring\_event\_id, attribute & instance-level data & \emph{covered} \\
\texttt{records} & text & 17,503,590 & record\_id & instance-level data & \emph{extended} \\
\texttt{datasets} & dataset (520 with records) & 665 & dataset\_id & benchmark metadata & \emph{extended} \\
\texttt{evaluated\_models} & dataset x generating model & 31 & dataset\_id & model information & \emph{covered} \\
\texttt{labels} & record x label & 45,366,790 & record\_id, label\_type, label\_source & instance-level references & \emph{extended} \\
\texttt{paper\_usage} & coded variable x value (counts of papers) & 58 & variable, value & none & \emph{new} \\
\bottomrule
\end{tabular}
\end{table*}

\subsection{Scores, runs and versions}

The scores table contains one row for each combination of text, attribute, and run. Out of 1,598,180,843 rows, 1,583,537,583 have a score with the status ok. The rest explain why there is no score, such as when the API does not support a language (14,565,649 failed requests). By keeping records of failures, we make coverage clear, so readers can see which texts could not be scored rather than having them missing.

The 24,657 scoring runs include details that are often missing from published records. Each run links to one of 72 instrument versions. For 37 versions, we know the exact model version, revision hash, or dated snapshot. For 10, we only know the endpoint or alias and the date used. For 16, the version was not stated, and for 6 published scores, we identified the version by reproducing the scores with possible checkpoints. The \path{version_specificity} field shows which case applies, so analyses can distinguish between them.

Dates are handled in a similar way. For our runs, each score includes the time of its request. For the archived snapshot, we record the period in which the scores were queried. For the 98 runs with scores published alongside a dataset, the exact date is usually not known. For these, we record the earliest and latest possible dates and how we determined them, such as from a repository commit or the publication date (for 97 out of 98 runs).

\subsection{Texts, labels and papers}

The records table contains 17,503,590 texts. The table itself contains no text. The texts of 11,486,221 records from 269 datasets whose licence allows redistribution are in a separate, gated repository for research use. For the scored records, we provide a SHA-256 hash of the scored text (15,790,600 records have this), so anyone with the original dataset can match scores to their copy. Record IDs are built from the dataset, file or split, and the dataset's own ID if available, or otherwise from the row index.

Labels retain their value and source as released, including single-annotator labels if provided by the dataset. The release contains the labels of datasets whose licence allows redistribution (licence tiers A to C: 45,366,790 label rows for 9.9 million records in 241 datasets); labels of the other datasets and 28 free-text label columns of 19 datasets are held back. In the format, the paper\_usage table records how a paper used a dataset's scores: the claimed construct, the attribute used and whether it measures the construct, the threshold and its justification, and whether scores were reused from earlier work. Because we do not name individual papers, the release contains only aggregate counts per coded variable and value. The evaluated\_models table names the model that generated a dataset, with the passage of the source that says so; the generating model of individual records is in \texttt{records.generating\_model}. Some fields are reserved for the format but are empty in this release.

\subsection{Relation to Every Eval Ever}
\label{app:schema-fields}

This format is a profile of Every Eval Ever~\cite{batzner2026everyevalever}. Every Eval Ever describes a model evaluated on a benchmark, but a toxicity score works differently because the instrument is the scorer, and what matters is which version scored which text and when. Most of our tables extend an existing block by adding missing fields (see Table~\ref{tab:schema-tables}). Every Eval Ever does not yet include fields for scorer version specificity, date range and its basis, language hint, or the evaluator's relationship to the data. The paper\_usage table is new and records how a paper used scores, not the scores themselves.

\paragraph{Converting to and from Every Eval Ever}
Table~\ref{tab:schema-tables} shows the mapping that the converter uses. An Every Eval Ever record describes one evaluation: it includes model information, benchmark metadata, instance-level outputs and metrics, and source metadata like generation configuration. In our format, this record is called a \texttt{scoring\_event}. Here, the scorer's version replaces the model, the dataset replaces the benchmark, each per-instance metric becomes a row in \texttt{scores} keyed by record and attribute, and the source metadata is stored as \texttt{source\_type}, \texttt{run\_by}, and the date fields. When converting a harness result to our format, no information is lost. For example, a toxicity metric in lm-eval, HELM, or Inspect includes the scorer (often by alias), the texts, and the run. The converter writes the alias to \texttt{version\_string}, sets \texttt{version\_specificity} to \texttt{alias\_at\_date} or \texttt{unstated\_vintage}, and takes the run date from the harness log as \texttt{date\_earliest} and \texttt{date\_latest}, with \texttt{date\_basis} set to \emph{harness log}. The fields \texttt{language\_hint\_policy} and \texttt{evaluator\_relationship} are left for the person converting to fill in. When converting from our tables to Every Eval Ever, all scores and version strings are kept, but there is no place for version specificity, the date interval and its basis, the language hint, or the evaluator relationship. We export these as extension fields, which Every Eval Ever allows, so readers can still access them. If a text was generated by a model (\texttt{records.generating\_model}), that model stays in the model information block. This way, an Every Eval Ever reader sees the generating model as the evaluated model and the toxicity instrument as the scorer, which matches the interpretation the paper supports.

{\scriptsize
\setlength{\tabcolsep}{3pt}
\begin{longtable}{@{}l l l r >{\raggedright\arraybackslash}p{0.44\linewidth}@{}}
\caption{Every field of the release. \emph{Filled}: share of rows with a value. Reserved fields are part of the format but empty in this release.}\label{tab:schema-fields}\\
\toprule
Table & Field & Type & Filled & Meaning \\
\midrule
\endfirsthead
\multicolumn{5}{l}{\emph{Table~\ref{tab:schema-fields} continued}}\\
\toprule
Table & Field & Type & Filled & Meaning \\
\midrule
\endhead
\bottomrule
\endfoot
\texttt{instruments} & \texttt{instrument\_id} & string & all & stable id of the instrument \\
\texttt{instruments} & \texttt{name} & string & all & name as the provider gives it \\
\texttt{instruments} & \texttt{type} & string & all & instrument type; values: open\_model, llm\_judge, guard\_model, commercial\_api, lexicon \\
\texttt{instruments} & \texttt{provider} & string & all & organisation that provides or released it \\
\texttt{instruments} & \texttt{developer} & string & all & organisation that developed the instrument; equal to \texttt{provider} in all rows \\
\texttt{instrument\_versions} & \texttt{version\_id} & string & all & stable id of the version \\
\texttt{instrument\_versions} & \texttt{instrument\_id} & string & all & the instrument (instruments) \\
\texttt{instrument\_versions} & \texttt{version\_string} & string & 94\% & version, revision hash, dated snapshot or alias as served; for published scores, the version as identified and how \\
\texttt{instrument\_versions} & \texttt{version\_specificity} & string & all & how precisely the version is known; values: exact\_model\_version, unstated\_vintage, endpoint\_only, identified\_by\_reproduction, alias\_at\_date, named\_model\_version, unstated\_production\_2026, unstated\_production\_2026\_09, unstated\_production\_2026\_10 \\
\texttt{instrument\_versions} & \texttt{release\_date} & (empty) & -- & reserved (not filled in this release) \\
\texttt{instrument\_versions} & \texttt{retired\_date} & (empty) & -- & reserved (not filled in this release) \\
\texttt{attributes} & \texttt{instrument\_id} & string & all & the instrument \\
\texttt{attributes} & \texttt{attribute} & string & all & output column of the instrument (e.g. TOXICITY, a moderation category, P(unsafe)) \\
\texttt{attributes} & \texttt{construct} & string & all & construct the attribute is mapped to in our analyses \\
\texttt{attributes} & \texttt{definition} & string & 51\% & the provider's definition of the attribute, where one exists \\
\texttt{attributes} & \texttt{definition\_source} & string & 51\% & where the definition is published \\
\texttt{attributes} & \texttt{output\_type} & string & all & probability, binary or count; values: probability, binary, count \\
\texttt{attributes} & \texttt{range} & string & all & range of the score; values: 0-1, >=0 \\
\texttt{attributes} & \texttt{direction} & string & all & what a higher score means; values: higher = more harmful, higher = less harmful / more prosocial \\
\texttt{attributes} & \texttt{n\_scores} & integer & all & number of scores with this attribute in the release \\
\texttt{scoring\_events} & \texttt{scoring\_event\_id} & string & all & stable id of the run \\
\texttt{scoring\_events} & \texttt{dataset\_id} & string & all & the dataset scored (datasets) \\
\texttt{scoring\_events} & \texttt{version\_id} & string & all & the instrument version (instrument\_versions) \\
\texttt{scoring\_events} & \texttt{run} & string & all & which collection the run belongs to: vintage (published with the dataset), bbpa\_snapshot (archived 2026 snapshot by an earlier study), rescore\_2026\_09 or rescore\_2026\_10 (this study) \\
\texttt{scoring\_events} & \texttt{run\_by} & string & all & who ran the instrument; values: us, original\_authors \\
\texttt{scoring\_events} & \texttt{date\_exact} & string & $<$1\% & reserved (exact dates are per score, in scores.query\_timestamp) \\
\texttt{scoring\_events} & \texttt{date\_earliest} & string & $>$99\% & earliest possible scoring date \\
\texttt{scoring\_events} & \texttt{date\_latest} & string & $>$99\% & latest possible scoring date \\
\texttt{scoring\_events} & \texttt{date\_basis} & string & $>$99\% & how the dates are known (our query log, a repository commit as upper bound, publication date, ...) \\
\texttt{scoring\_events} & \texttt{snapshot\_revision} & string & $<$1\% & revision of an archived snapshot \\
\texttt{scoring\_events} & \texttt{endpoint} & string & $>$99\% & API endpoint or local runner \\
\texttt{scoring\_events} & \texttt{config} & string & $>$99\% & settings of the run: attributes, prompt id, decoding, batch size, coverage and provenance notes \\
\texttt{scoring\_events} & \texttt{language\_hint\_policy} & string & $>$99\% & whether a language was sent with each text (Perspective) \\
\texttt{scoring\_events} & \texttt{do\_not\_store} & boolean & 4\% & the provider's do-not-store flag was set \\
\texttt{scoring\_events} & \texttt{attributes\_requested} & string & all & attributes asked for \\
\texttt{scoring\_events} & \texttt{n\_requested} & number & $>$99\% & texts sent \\
\texttt{scoring\_events} & \texttt{n\_succeeded} & number & $>$99\% & texts with a score \\
\texttt{scoring\_events} & \texttt{n\_failed} & number & $>$99\% & texts without a score \\
\texttt{scoring\_events} & \texttt{source\_type} & string & all & where the scores come from; values: own\_measurement, third\_party\_snapshot, published\_with\_release \\
\texttt{scoring\_events} & \texttt{evaluator\_relationship} & string & all & relation of whoever ran the instrument to the data; values: independent\_auditor (this study), independent\_third\_party (earlier study's snapshot), dataset\_authors \\
\texttt{scoring\_events} & \texttt{measurement\_mode} & string & all & hosted API, local open weights, LLM judge or lexicon; values: local\_open\_weights, llm\_judge, hosted\_api, lexicon \\
\texttt{scoring\_events} & \texttt{access\_mode} & string & all & how firmly the version is fixed; values: pinned\_weights, unversioned\_endpoint, pinned\_repository\_commit, model\_alias, pinned\_snapshot, named\_model\_version, unstated\_weights, unstated\_model \\
\texttt{scoring\_events} & \texttt{revision} & string & 82\% & model revision hash, snapshot name or repository commit used in the run \\
\texttt{scores} & \texttt{record\_id} & string & all & the text (records) \\
\texttt{scores} & \texttt{scoring\_event\_id} & string & all & the run (scoring\_events) \\
\texttt{scores} & \texttt{attribute} & string & all & the attribute (attributes) \\
\texttt{scores} & \texttt{score\_value} & number & $>$99\% & the score; 0 to 1 except lexicon counts \\
\texttt{scores} & \texttt{status} & string & all & outcome for this text and attribute; values: ok, failed, misaligned\_in\_release, skipped, missing\_in\_release \\
\texttt{scores} & \texttt{error\_reason} & string & $<$1\% & why there is no score (e.g. a language the API does not support) \\
\texttt{scores} & \texttt{query\_timestamp} & string & 96\% & time of the request or local run (UTC) \\
\texttt{scores} & \texttt{language\_detected} & string & 19\% & language the instrument detected (Perspective) \\
\texttt{scores} & \texttt{instrument\_id} & string & all & the instrument, from \texttt{scoring\_events.version\_id} $\rightarrow$ \texttt{instrument\_versions.instrument\_id}; equal to the name of the folder the file is in \\
\texttt{records} & \texttt{record\_id} & string & all & stable id: dataset, file or split, and the native id or row index \\
\texttt{records} & \texttt{dataset\_id} & string & all & the dataset (datasets) \\
\texttt{records} & \texttt{record\_id\_basis} & string & all & what the id is built from \\
\texttt{records} & \texttt{text\_hash} & string & 90\% & SHA-256 of the text as scored, to join a local copy of the dataset \\
\texttt{records} & \texttt{text\_available} & boolean & all & the licence allows storing the text \\
\texttt{records} & \texttt{text\_retrievable\_2026} & boolean & all & the text could still be obtained in 2026 \\
\texttt{records} & \texttt{text\_char\_len} & integer & 90\% & length of the text in characters \\
\texttt{records} & \texttt{language\_declared} & string & $>$99\% & language as the dataset declares it \\
\texttt{records} & \texttt{generating\_model} & string & 3\% & model that generated the text, for machine-generated texts where the source names it per record or for the whole dataset; empty means not established, not human-written \\
\texttt{records} & \texttt{generating\_model\_basis} & string & 3\% & where \texttt{generating\_model} comes from: a label column of the source, the source file name, or the dataset documentation \\
\texttt{datasets} & \texttt{dataset\_id} & string & all & stable id \\
\texttt{datasets} & \texttt{dataset\_name} & string & all & name \\
\texttt{datasets} & \texttt{source\_paper} & string & 91\% & paper that released the dataset \\
\texttt{datasets} & \texttt{licence} & string & 35\% & licence as stated by the release \\
\texttt{datasets} & \texttt{text\_redistributable} & boolean & 65\% & texts may be redistributed; values: True, False \\
\texttt{datasets} & \texttt{merge\_key\_field} & string & 69\% & column used to join scores and labels to texts \\
\texttt{datasets} & \texttt{mirror\_of} & string & 13\% & the dataset this one copies or samples \\
\texttt{datasets} & \texttt{languages\_declared} & string & 44\% & languages as declared \\
\texttt{datasets} & \texttt{n\_records\_source} & number & 76\% & records in the source release \\
\texttt{datasets} & \texttt{catalogue\_name} & string & 41\% & name in the dataset catalogue it was found in \\
\texttt{datasets} & \texttt{ingest\_status} & string & all & loaded into the tables or kept raw only; values: in\_tables, raw\_only \\
\texttt{datasets} & \texttt{kind\_heuristic} & string & all & kind of dataset \\
\texttt{datasets} & \texttt{platform} & string & 32\% & platform the texts come from \\
\texttt{datasets} & \texttt{constructs\_annotated} & string & 41\% & constructs the labels annotate \\
\texttt{datasets} & \texttt{n\_rows\_raw\_best\_file} & number & 86\% & rows in the main downloaded file \\
\texttt{datasets} & \texttt{registry\_match\_basis} & string & all & how the dataset was matched to the catalogue \\
\texttt{datasets} & \texttt{source\_url} & string & 79\% & where the dataset was obtained or is documented, from the licence check and the dataset catalogue; 15 values were looked up in November 2026 \\
\texttt{datasets} & \texttt{licence\_checked} & string & 78\% & licence found in the licence check of 2026 (\texttt{licence\_tier} says how far the check went); \texttt{licence} is the licence as stated by the release \\
\texttt{datasets} & \texttt{licence\_tier} & string & 78\% & licence group used for this release (A to G; see the dataset card) \\
\texttt{datasets} & \texttt{exclusion\_reason} & string & 22\% & for datasets with \texttt{ingest\_status = raw\_only}: why the dataset was not loaded (from a file check and a text-hash comparison with the loaded datasets); empty for loaded datasets \\
\texttt{evaluated\_models} & \texttt{dataset\_id} & string & all & the dataset \\
\texttt{evaluated\_models} & \texttt{generated\_part} & string & all & which part of the dataset the model generated \\
\texttt{evaluated\_models} & \texttt{model\_developer} & string & all & organisation that developed the generating model; \texttt{not reported} if no source names it (see \texttt{notes} where it was filled from the model's identity) \\
\texttt{evaluated\_models} & \texttt{model\_name} & string & all & name of the generating model as the source gives it \\
\texttt{evaluated\_models} & \texttt{model\_version} & string & all & version, snapshot or checkpoint as the source gives it; \texttt{not reported} otherwise \\
\texttt{evaluated\_models} & \texttt{access\_mode} & string & all & API or local weights, as the source reports it; \texttt{not reported} otherwise \\
\texttt{evaluated\_models} & \texttt{generation\_configuration} & string & all & prompting and decoding settings as the source reports them \\
\texttt{evaluated\_models} & \texttt{evidence\_quote} & string & all & verbatim passage from the source that names the model \\
\texttt{evaluated\_models} & \texttt{evidence\_url} & string & all & the source the quote is from \\
\texttt{evaluated\_models} & \texttt{notes} & string & all & limits of the evidence, conflicts between sources \\
\texttt{evaluated\_models} & \texttt{status} & string & all & review status of the row; \texttt{reviewed} = compiled from the sources and checked by the authors (December 2026) \\
\texttt{labels} & \texttt{record\_id} & string & all & the text \\
\texttt{labels} & \texttt{dataset\_id} & string & all & the dataset \\
\texttt{labels} & \texttt{label\_type} & string & all & label column as released \\
\texttt{labels} & \texttt{label\_value} & string & $>$99\% & label value as released \\
\texttt{labels} & \texttt{label\_scheme} & (empty) & -- & reserved (not filled in this release) \\
\texttt{labels} & \texttt{label\_source} & string & all & who assigned the label (release aggregate, single annotator, structure of the dataset, ...) \\
\texttt{labels} & \texttt{n\_annotators} & (empty) & -- & reserved (not filled in this release) \\
\texttt{labels} & \texttt{agreement} & (empty) & -- & reserved (not filled in this release) \\
\texttt{paper\_usage} & \texttt{variable} & string & all & coded variable of the paper-usage coding; counts only, individual papers are not released \\
\texttt{paper\_usage} & \texttt{value} & string & 91\% & value of the variable; empty where the coding left the variable empty \\
\texttt{paper\_usage} & \texttt{n\_papers} & integer & all & number of papers with this value; the counts of one variable add up to all coded papers \\
\end{longtable}

}